\documentclass[11pt]{article}
\usepackage{fix-cm}
\usepackage[letterpaper,margin=1in]{geometry}
\usepackage[T1]{fontenc}
\usepackage{newpxtext}
\usepackage{amsmath,amssymb,amsfonts,amsthm,mathtools,bm}
\usepackage{newpxmath}
\usepackage{aliascnt}
\usepackage{graphicx,booktabs,placeins,array}
\usepackage{enumitem}
\usepackage{microtype}
\usepackage[authoryear,round]{natbib}
\usepackage[hyphens]{url}
\usepackage{xcolor}
\usepackage{pgfplots}
\pgfplotsset{compat=1.18}
\usepackage{algorithm}
\usepackage{algpseudocode}
\algrenewcommand\algorithmicrequire{\textbf{Input:}}
\algrenewcommand\algorithmicensure{\textbf{Output:}}
\definecolor{linkblue}{RGB}{0,92,153}
\definecolor{plotblue}{HTML}{0072B2}
\definecolor{plotred}{HTML}{D55E00}
\usepackage[colorlinks=true,linkcolor=linkblue,citecolor=linkblue,urlcolor=linkblue]{hyperref}
\usepackage[nameinlink,capitalize,noabbrev]{cleveref}
\allowdisplaybreaks

\numberwithin{equation}{section}
\newtheorem{theorem}{Theorem}[section]
\newaliascnt{proposition}{theorem}
\newtheorem{proposition}[proposition]{Proposition}
\aliascntresetthe{proposition}
\newaliascnt{lemma}{theorem}
\newtheorem{lemma}[lemma]{Lemma}
\aliascntresetthe{lemma}
\newaliascnt{corollary}{theorem}
\newtheorem{corollary}[corollary]{Corollary}
\aliascntresetthe{corollary}
\theoremstyle{definition}
\newaliascnt{definition}{theorem}
\newtheorem{definition}[definition]{Definition}
\aliascntresetthe{definition}
\newaliascnt{assumption}{theorem}
\newtheorem{assumption}[assumption]{Assumption}
\aliascntresetthe{assumption}
\newaliascnt{remark}{theorem}
\newtheorem{remark}[remark]{Remark}
\aliascntresetthe{remark}
\newtheorem{example}{Example}
\crefname{theorem}{Theorem}{Theorems}
\crefname{proposition}{Proposition}{Propositions}
\crefname{lemma}{Lemma}{Lemmas}
\crefname{corollary}{Corollary}{Corollaries}
\crefname{definition}{Definition}{Definitions}
\crefname{assumption}{Assumption}{Assumptions}
\crefname{remark}{Remark}{Remarks}
\crefname{example}{Example}{Examples}
\crefname{algorithm}{Algorithm}{Algorithms}

\newcommand{\PP}{\mathbb P}                  
\newcommand{\E}{\mathbb E}                   
\newcommand{\ee}{\mathrm e}                  
\newcommand{\ii}{\mathrm i}                  
\newcommand{\dd}{\mathrm d}                  
\newcommand{\ind}{\boldsymbol 1}             
\newcommand{\simind}{\mathrel{\overset{\mathrm{ind}}{\sim}}}
\DeclareMathOperator{\Bin}{Bin}
\DeclareMathOperator{\sign}{sign}
\newcommand{\bmu}{\boldsymbol{\mu}}          
\newcommand{\btheta}{\boldsymbol{\theta}}    
\newcommand{\bpsi}{\boldsymbol{\psi}}        
\newcommand{\bdelta}{\boldsymbol{\delta}}
\newcommand{\by}{\boldsymbol{y}}
\newcommand{\bk}{\boldsymbol{k}}
\newcommand{\bu}{\boldsymbol{u}}
\newcommand{\bp}{\boldsymbol{p}}
\newcommand{\bv}{\boldsymbol{v}}
\newcommand{\bx}{\boldsymbol{x}}
\newcommand{\bs}{\boldsymbol{s}}
\newcommand{\bzero}{\boldsymbol{0}}
\newcommand{\nmu}{\|\bmu\|_\infty}           
\newcommand{\cB}{\mathcal B}                 
\newcommand{\cF}{\mathcal F}                 
\newcommand{\cL}{\mathcal L}                
\newcommand{\cD}{\mathcal D}                 
\newcommand{\cT}{\mathcal T}                 
\newcommand{\orc}{\mathrm{or}}

\title{When can repeated queries dominate a single query?}

\author{Yuxuan Han\\  
{\small Stern School of Business, New York University}\\
{\small
\href{mailto:yh6061@stern.nyu.edu}{\nolinkurl{yh6061@stern.nyu.edu}}}
\and Zhongyuan Lyu\\
{\small The University of Sydney Business School}\\
{\small \href{mailto:zhongyuan.lyu@sydney.edu.au}{\nolinkurl{zhongyuan.lyu@sydney.edu.au}}}
\and Xiaocong Xu\\
{\small Department of Statistics, University of Pittsburgh}\\
{\small \href{mailto:xix169@pitt.edu}{\nolinkurl{xix169@pitt.edu}}}
\and Zhengyuan Zhou\\  
{\small Stern School of Business, New York University}\\
{\small
\href{mailto:zz26@stern.nyu.edu}{\nolinkurl{zz26@stern.nyu.edu}}}
}
\date{}
\hypersetup{pdftitle={When can repeated queries dominate a single query?}}

\begin{document}
\maketitle

\begin{abstract}
Repeatedly querying a randomized predictor and taking a majority vote is a standard way to improve test-time accuracy. When the predictor is known only to beat random guessing on average across questions, however, separate majority votes can amplify its errors and underperform a single query per question. We study binary prediction across multiple questions without outcome feedback, and ask when repeated querying is guaranteed to perform at least as well as this baseline. We show that a procedure dominates the baseline if and only if its expected predictions scale the unknown response means by a common factor of at least one. Under fixed odd query caps, we combine this characterization with a Bernstein polynomial representation to derive a closed-form randomized aggregation rule that uniformly maximizes expected average accuracy among all dominating procedures. Under a total query budget, we further propose a near-optimal two-stage procedure that first evaluates response consistency across questions, then allocates more queries to the most consistent questions and applies the aggregation rule for fixed odd caps. 
\end{abstract}

\section{Introduction}\label{sec:introduction}

Repeatedly querying a randomized predictor is a simple way to spend extra computation at prediction time. For example, a language model with stochastic decoding can return different answers to the same prompt across independent queries, and self-consistency aggregates them by taking the most common answer \citep{WangEtAl2023}. For a binary question with a fixed correct answer, suppose that independent responses have common accuracy $p$. By Condorcet's jury theorem \citep{Condorcet1785}, majority-vote accuracy tends to one for $p>1/2$ and to zero for $p<1/2$ as the number of queries grows. In practice, a predictor is rarely known to beat random guessing on every question, and may do so only on average while getting some questions wrong more than half the time. Taking separate majority votes then reinforces errors alongside correct answers, so extra queries can lower average accuracy below that of a single response per question \citep{ChenEtAl2024, Liu2026}. Without outcome feedback, even exact knowledge of the response probabilities need not reveal which answer is correct.

We ask how much repeated querying can improve upon taking a single response per question, which we call the \emph{baseline}. Allowing the binary outcomes across $n$ questions to be either deterministic or random, we assume only \emph{average competence across questions}, meaning that the baseline's expected accuracy exceeds $1/2$. A procedure \emph{dominates} the baseline if its expected accuracy is no lower under any outcome distribution satisfying average competence (\cref{sec:model}). The following example contrasts separate majority votes with a dominating procedure.

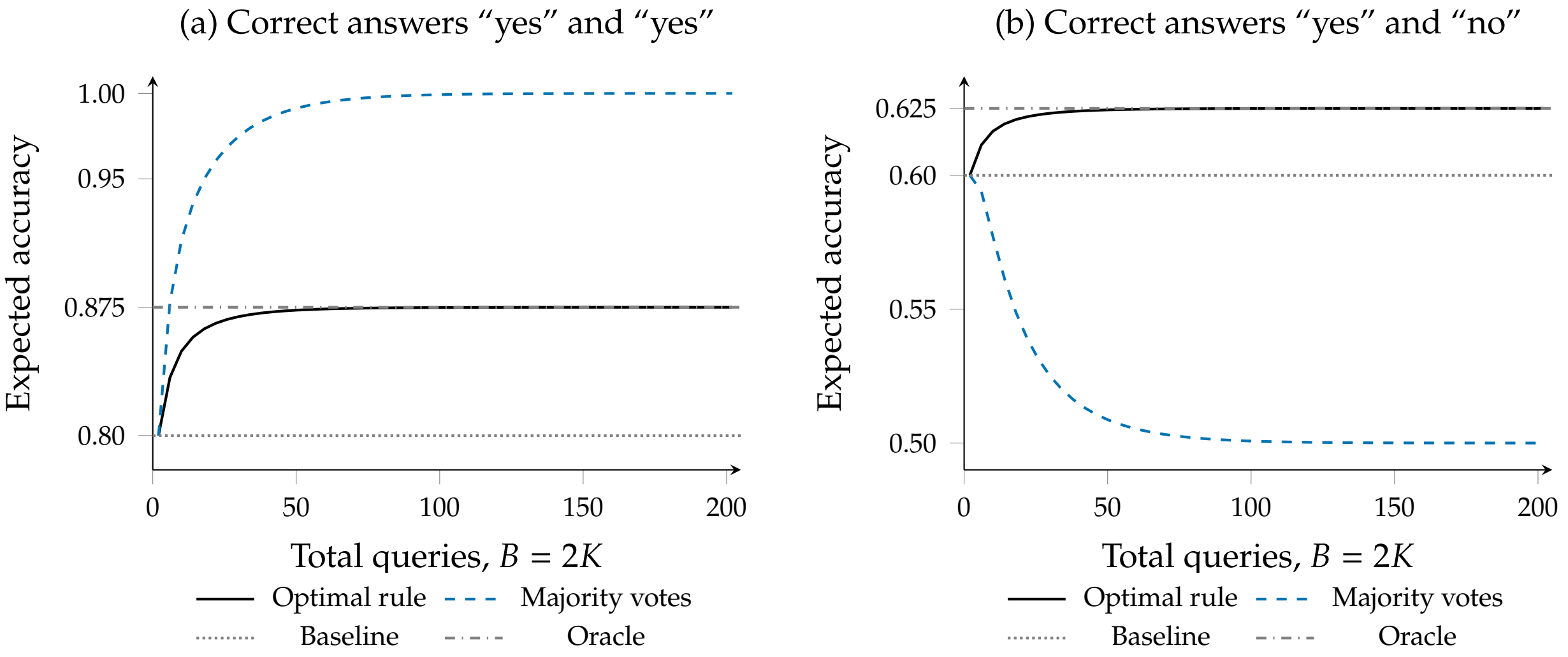
\begin{figure}[!t]
\centering
\begin{minipage}[t]{0.49\textwidth}
\centering
\begin{tikzpicture}
\begin{axis}[
  width=0.95\linewidth, height=0.70\linewidth,
  font=\small, tick label style={font=\scriptsize},
  label style={font=\small}, title style={font=\small},
  axis lines=left, tick align=outside,
  legend style={font=\scriptsize, draw=none,
    at={(0.5,-0.26)}, anchor=north, column sep=3pt},
  legend columns=2,
  xlabel={Total queries, $B=2K$}, ylabel={Expected accuracy},
  xmin=0, xmax=205, xtick={0,50,100,150,200},
  title={(a) Correct answers ``yes'' and ``yes''},
  ymin=0.78, ymax=1.01, ytick={0.80,0.875,0.95,1.00}, yticklabels={0.80,0.875,0.95,1.00}
]
\addplot[black,thick] coordinates {
(2,0.800000)
(6,0.834020)
(10,0.849335)
(14,0.857505)
(18,0.862441)
(22,0.865686)
(26,0.867939)
(30,0.869562)
(34,0.870761)
(38,0.871664)
(42,0.872353)
(46,0.872886)
(50,0.873302)
(54,0.873630)
(58,0.873889)
(62,0.874096)
(66,0.874261)
(70,0.874395)
(74,0.874502)
(78,0.874590)
(82,0.874661)
(86,0.874720)
(90,0.874767)
(94,0.874807)
(98,0.874839)
(102,0.874866)
(106,0.874888)
(110,0.874906)
(114,0.874922)
(118,0.874934)
(122,0.874945)
(126,0.874954)
(130,0.874961)
(134,0.874967)
(138,0.874972)
(142,0.874977)
(146,0.874980)
(150,0.874983)
(154,0.874986)
(158,0.874988)
(162,0.874990)
(166,0.874991)
(170,0.874993)
(174,0.874994)
(178,0.874995)
(182,0.874996)
(186,0.874996)
(190,0.874997)
(194,0.874997)
(198,0.874998)
(202,0.874998)
};
\addlegendentry{Optimal rule}
\addplot[plotblue,dashed,thick] coordinates {
(2,0.800000)
(6,0.878000)
(10,0.914180)
(14,0.935618)
(18,0.950150)
(22,0.960740)
(26,0.968763)
(30,0.974977)
(34,0.979856)
(38,0.983721)
(42,0.986804)
(46,0.989276)
(50,0.991265)
(54,0.992872)
(58,0.994173)
(62,0.995230)
(66,0.996090)
(70,0.996791)
(74,0.997363)
(78,0.997832)
(82,0.998215)
(86,0.998530)
(90,0.998788)
(94,0.999000)
(98,0.999174)
(102,0.999318)
(106,0.999436)
(110,0.999534)
(114,0.999614)
(118,0.999681)
(122,0.999736)
(126,0.999781)
(130,0.999819)
(134,0.999850)
(138,0.999875)
(142,0.999896)
(146,0.999914)
(150,0.999929)
(154,0.999941)
(158,0.999951)
(162,0.999959)
(166,0.999966)
(170,0.999972)
(174,0.999977)
(178,0.999980)
(182,0.999984)
(186,0.999987)
(190,0.999989)
(194,0.999991)
(198,0.999992)
(202,0.999994)
};
\addlegendentry{Majority votes}
\addplot[gray,densely dotted,thick] coordinates {(0,0.8) (205,0.8)};
\addlegendentry{Baseline}
\addplot[gray,dashdotted,thick] coordinates {(0,0.875) (205,0.875)};
\addlegendentry{Oracle}
\end{axis}
\end{tikzpicture}
\end{minipage}
\hfill
\begin{minipage}[t]{0.49\textwidth}
\centering
\begin{tikzpicture}
\begin{axis}[
  width=0.95\linewidth, height=0.70\linewidth,
  font=\small, tick label style={font=\scriptsize},
  label style={font=\small}, title style={font=\small},
  axis lines=left, tick align=outside,
  legend style={font=\scriptsize, draw=none,
    at={(0.5,-0.26)}, anchor=north, column sep=3pt},
  legend columns=2,
  xlabel={Total queries, $B=2K$}, ylabel={Expected accuracy},
  xmin=0, xmax=205, xtick={0,50,100,150,200},
  title={(b) Correct answers ``yes'' and ``no''},
  ymin=0.49, ymax=0.637, ytick={0.50,0.55,0.60,0.625}, yticklabels={0.50,0.55,0.60,0.625}
]
\addplot[black,thick] coordinates {
(2,0.600000)
(6,0.611340)
(10,0.616445)
(14,0.619168)
(18,0.620814)
(22,0.621895)
(26,0.622646)
(30,0.623187)
(34,0.623587)
(38,0.623888)
(42,0.624118)
(46,0.624295)
(50,0.624434)
(54,0.624543)
(58,0.624630)
(62,0.624699)
(66,0.624754)
(70,0.624798)
(74,0.624834)
(78,0.624863)
(82,0.624887)
(86,0.624907)
(90,0.624922)
(94,0.624936)
(98,0.624946)
(102,0.624955)
(106,0.624963)
(110,0.624969)
(114,0.624974)
(118,0.624978)
(122,0.624982)
(126,0.624985)
(130,0.624987)
(134,0.624989)
(138,0.624991)
(142,0.624992)
(146,0.624993)
(150,0.624994)
(154,0.624995)
(158,0.624996)
(162,0.624997)
(166,0.624997)
(170,0.624998)
(174,0.624998)
(178,0.624998)
(182,0.624999)
(186,0.624999)
(190,0.624999)
(194,0.624999)
(198,0.624999)
(202,0.624999)
};
\addlegendentry{Optimal rule}
\addplot[plotblue,dashed,thick] coordinates {
(2,0.600000)
(6,0.594000)
(10,0.577260)
(14,0.561654)
(18,0.548959)
(22,0.538965)
(26,0.531138)
(30,0.524989)
(34,0.520133)
(38,0.516275)
(42,0.513194)
(46,0.510724)
(50,0.508735)
(54,0.507128)
(58,0.505827)
(62,0.504770)
(66,0.503910)
(70,0.503209)
(74,0.502637)
(78,0.502168)
(82,0.501785)
(86,0.501470)
(90,0.501212)
(94,0.501000)
(98,0.500826)
(102,0.500682)
(106,0.500564)
(110,0.500466)
(114,0.500386)
(118,0.500319)
(122,0.500264)
(126,0.500219)
(130,0.500181)
(134,0.500150)
(138,0.500125)
(142,0.500104)
(146,0.500086)
(150,0.500071)
(154,0.500059)
(158,0.500049)
(162,0.500041)
(166,0.500034)
(170,0.500028)
(174,0.500023)
(178,0.500020)
(182,0.500016)
(186,0.500013)
(190,0.500011)
(194,0.500009)
(198,0.500008)
(202,0.500006)
};
\addlegendentry{Majority votes}
\addplot[gray,densely dotted,thick] coordinates {(0,0.6) (205,0.6)};
\addlegendentry{Baseline}
\addplot[gray,dashdotted,thick] coordinates {(0,0.625) (205,0.625)};
\addlegendentry{Oracle}
\end{axis}
\end{tikzpicture}
\end{minipage}
\caption{Expected accuracy on two questions answered ``yes'' with probabilities $0.9$ and $0.7$, plotted against the total number of queries $B=2K$ for $K=1,3,\ldots,101$ responses per question. Separate majority votes and the optimal dominating rule (\cref{alg:fixed} in \cref{sec:fixedcaps}) use the same $K$ responses per question. The baseline uses one response per question, and the oracle knows the response probabilities and maximizes expected accuracy subject to dominance.}
\label{fig:intro}
\end{figure}

\begin{example}\label{ex:intro}
Consider a predictor that answers ``yes'' with probabilities $0.9$ and $0.7$ on two questions. If both true answers are ``yes'', one response per question has average accuracy $0.8$, and separate majority votes drive accuracy towards $1$. If the true answers are ``yes'' and ``no'', one response per question still beats random guessing, with average accuracy $0.6$, yet separate majority votes push accuracy down towards $0.5$. Because the response distributions are identical in both cases, even knowing them exactly cannot tell the two cases apart. As shown in \cref{fig:intro}, separate majority votes fail to dominate the baseline, whereas the optimal dominating rule improves upon it in both cases.
\end{example}

\subsection{Overview of main results}\label{sec:overview}

Consider binary responses and outcomes in $\{-1,1\}$ and let $\bmu=(\mu_1,\ldots,\mu_n)$ be the unknown vector of response means across $n\geq2$ questions. We first show (\cref{prop:geometry}) that a procedure $A$ dominates the baseline if and only if, for every $\bmu\ne\bzero$, its expected prediction vector has the form $c_A(\bmu)\bmu$ with $1\leq c_A(\bmu)\leq\nmu^{-1}$, where $\nmu:=\max_i|\mu_i|$. Thus, any dominating procedure $A$ scales the baseline's margin over random guessing by $c_A(\bmu)$. The maximal factor $\nmu^{-1}$ corresponds to an \emph{oracle} procedure with expected prediction vector $\bmu/\nmu$, and we measure the loss from not knowing $\bmu$ by the \emph{deficit} $\eta_A(\bmu)=1-\nmu\,c_A(\bmu)$.

We next show that the oracle cannot be attained exactly, even without any bound on the number of queries (\cref{prop:no-exact-oracle}), and that a plug-in rule based on empirical means can violate dominance at finite sample sizes (\cref{app:plugin}). Under fixed odd caps $k_1,\ldots,k_n$ on the number of queries per question, however, we construct a randomized modification of majority voting (\cref{thm:fixedcaps}) that attains the largest factor $c_A(\bmu)$ at every $\bmu$ simultaneously over all dominating procedures subject to those caps. Uniform optimality can fail for even caps (\cref{rem:parity}).

Finally, we consider a total budget of $B$ queries across all $n$ questions, where a procedure may also allocate queries among questions. We show that no dominating procedure can improve on the baseline for $B\leq2n$, while strict improvement first becomes possible at $B=2n+1$ (\cref{prop:onset}). For every finite $B$, the worst-case deficit over all $\bmu\ne\bzero$ equals $1$ (\cref{prop:structure} and \cref{sec:pilot}), whereas the minimax deficit over $\nmu\geq\kappa$ is of order $B^{-1/2}$ for fixed $n$ and $\kappa\in(0,1)$ (\cref{thm:global}). Allowing $n$ to grow with $B$ while keeping $\kappa$ fixed, we obtain a lower bound of order $\sqrt{n/B}$ even for adaptive procedures, and equal odd caps attain this bound up to a factor of order $\sqrt{\log(2n)}$. For fixed $n$, suppose the two largest absolute response means are within $O(B^{-1/2})$ of each other, stay away from zero and one, and remain separated from the rest. We obtain the exact local limit of the minimum scaled deficit $\sqrt B\,\eta_A(\bmu)$ over all dominating procedures with budget $B$ (\cref{thm:cost}), and show that a two-stage procedure attains it by allocating most queries to the two most consistent questions. For $n>2$, when any pair may lead, fixing the query caps in advance strictly increases the local minimax constant. At an exact tie, the constant increases by a factor of $\sqrt{n/2}$ (\cref{cor:fixed-budget}).

\subsection{Related work}\label{sec:related}

\paragraph{Test-time scaling and self-consistency.}
Repeated sampling gives a large language model (LLM) more chances to generate a correct answer \citep{BrownEtAl2024}. Self-consistency selects the most frequent answer across sampled reasoning paths \citep{WangEtAl2023}. Recent work studies when to stop sampling \citep{AggarwalEtAl2023,li2024escape} and how to identify the model's most likely answer, or mode, with high confidence \citep{huang2026optimal,huang2026adaptive,ota2026cite}.
However, majority voting can help on some questions and hurt on others \citep{bahuguna2026self}, and average accuracy can decline as the budget grows \citep{ChenEtAl2024,Liu2026}. This risk is the main motivation for our work: rather than identifying the mode more efficiently, we ask how much repeated querying can improve expected accuracy while guaranteeing that it never falls below the single-query baseline under average competence.

\paragraph{Aggregation without outcome feedback.}
Classical work studies how to combine voters of varying accuracy \citep{GrofmanOwenFeld1983} and when agreement alone reveals their error rates \citep{DawidSkene1979,ParisiEtAl2014}. LLM aggregation can use models' predictions of one another's responses \citep{ai2025beyond} or confidence scores \citep{taubenfeld2025confidence,fu2026deep}. We observe only one predictor's binary responses, which leave its accuracy on each question unidentified.
Among these works, the closest to ours is transductive aggregation \citep{BalsubramaniFreund2015Aggregation,BalsubramaniFreund2015Transduction}. When $\bmu$ is known, their optimal rule reduces, in a special case, to our oracle prediction $\bmu/\nmu$. In contrast, we observe only sampled responses, so $\bmu$ must be learned from finitely many queries while maintaining dominance.

\paragraph{Adaptive allocation of test-time compute.}
Sampling budgets can depend on question difficulty \citep{SnellEtAl2025,wang2025make} or initial disagreement \citep{nguyen2026uncertainty}. Recent work studies efficient sampling for self-consistency \citep{feng2025optimal,liu2026pets} and the joint choice of sample sizes and voting rules \citep{wang2026pareto}. When the two most consistent questions nearly tie and the rest are well separated, we show that allocating most queries to those two is locally optimal under dominance.

\medskip
The remainder of the paper is organized as follows. \Cref{sec:model} develops the model and structural limits, \cref{sec:fixedcaps} studies fixed caps, \cref{sec:budget} studies total query budgets, \cref{sec:numerics} reports numerical experiments, and \cref{sec:discussion} discusses extensions. Proofs and computational details appear in the appendices.

\paragraph{Notation.}
Vectors are written in bold and their coordinates in italic, with $\|\bx\|_\infty=\max_i|x_i|$. We write $\PP$ and $\E$ for probability and expectation, $\ind_E$ for the indicator of an event $E$, $a\wedge b=\min(a,b)$, $a\vee b=\max(a,b)$ and $a_+=\max(a,0)$. Subscripts on constants such as $C_{\kappa,n}$ or $c_{\bmu,n}$ list the quantities on which they depend.

\section{Problem formulation}\label{sec:model}

\subsection{Model and dominance}\label{sec:setup}

Consider $n\geq2$ binary questions with outcomes $\by=(y_1,\ldots,y_n)\in\{-1,1\}^n$. To predict $\by$, a procedure queries the predictor sequentially, selecting a question $a_t\in\{1,\ldots,n\}$ and observing a response $x_t\in\{-1,1\}$ at each step $t$. Let $\cF_{t-1}$ denote the $\sigma$-field generated by the auxiliary randomization and the history $(a_1,x_1,\ldots,a_{t-1},x_{t-1})$, on which both the choice of $a_t$ and the decision to stop may depend. After stopping, the procedure outputs a prediction vector $\widehat\by=(\widehat y_1,\ldots,\widehat y_n)\in\{-1,1\}^n$ based on the observed history and auxiliary randomization. These rules do not depend on the unknown parameters.

\begin{assumption}[Query model]\label{ass:query}
There is an unknown vector of response means $\bmu\in[-1,1]^n$ such that, at every step $t$,
\begin{align*}
\E_{\bmu}(x_t\mid\cF_{t-1})=\mu_{a_t},
\end{align*}
where $\E_{\bmu}$ denotes expectation under the joint law $\PP_{\bmu}$ of the observed history and auxiliary randomization, and the law of the auxiliary randomization is parameter-free.
\end{assumption}

\begin{assumption}[Outcomes]\label{ass:outcome}
The outcome vector $\by$ is independent of the $\sigma$-field generated jointly by the auxiliary randomization and the entire query history up to stopping. Its coordinates may be dependent, and its mean $\btheta:=\E\by$ may be any vector in $[-1,1]^n$.
\end{assumption}

\begin{assumption}[Competence]\label{ass:competence}
$\bmu^\top\btheta>0$.
\end{assumption}

The risk of a procedure $A$, defined as the expected proportion of wrong predictions, depends under \cref{ass:query,ass:outcome} on $A$ only through its \emph{mean prediction} $\bpsi_A(\bmu):=\E_{\bmu}\widehat\by$ and on the outcomes only through $\btheta$:
\begin{align}\label{eq:accuracy}
R_A(\bmu,\btheta):=\frac1n\sum_{i=1}^n\PP(\widehat y_i\ne y_i)=\frac12-\frac{\btheta^\top\bpsi_A(\bmu)}{2n}.
\end{align}
The baseline queries each question once and has mean prediction $\bmu$ and risk $R_0(\bmu,\btheta)=1/2-\bmu^\top\btheta/(2n)$. \Cref{ass:competence} is therefore equivalent to $R_0(\bmu,\btheta)<1/2$, that is, the baseline beats random guessing on average.

\begin{definition}[Dominance]\label{def:dominance}
A procedure $A$ \emph{dominates the baseline} if
\begin{align}\label{eq:dominance}
R_A(\bmu,\btheta)\leq R_0(\bmu,\btheta)\qquad\text{for every }(\bmu,\btheta)\text{ with }\bmu^\top\btheta>0.
\end{align}
Equality may hold throughout. In particular, the baseline dominates itself.
\end{definition}

The requirement \eqref{eq:dominance} is equivalent to $\btheta^\top[\bpsi_A(\bmu)-\bmu]\geq0$ whenever $\bmu^\top\btheta>0$. This yields the following geometric characterization.

\begin{proposition}[Characterization of dominance]\label{prop:geometry}
Suppose that \cref{ass:outcome} holds. A procedure $A$ dominates the baseline if and only if, for every $\bmu\ne\bzero$,
\begin{align}\label{eq:ray}
\bpsi_A(\bmu)=c_A(\bmu)\,\bmu,\qquad 1\leq c_A(\bmu)\leq\nmu^{-1}.
\end{align}
\end{proposition}
By \cref{prop:geometry}, for $\bmu\ne\bzero$ the best possible performance among dominating procedures corresponds to the oracle mean prediction $\bpsi_{\orc}(\bmu):=\bmu/\nmu$, with risk $R_{\orc}(\bmu,\btheta):=1/2-\bmu^\top\btheta/(2n\nmu)$. Since the maximal factor $\nmu^{-1}$ varies with $\bmu$ and diverges as $\bmu\to\bzero$, we measure how close a dominating procedure $A$ is to this benchmark on a normalized scale through its \emph{deficit} $\eta_A(\bmu):=1-\nmu\,c_A(\bmu)\in[0,1-\nmu]$. For $\bmu^\top\btheta>0$, \eqref{eq:accuracy} and \eqref{eq:ray} give
\begin{align}\label{eq:deficit}
R_A-R_{\orc}=\frac{\bmu^\top\btheta}{2n\nmu}\,\eta_A(\bmu),\qquad
\eta_A(\bmu)=\frac{R_A-R_{\orc}}{1/2-R_{\orc}},
\end{align}
where both risks are evaluated at $(\bmu,\btheta)$. Thus the deficit is the fraction of the oracle's advantage over random guessing that $A$ fails to capture. Since $0<1/2-R_{\orc}\leq1/2$, the excess risk is at most $\eta_A(\bmu)/2$ uniformly in $\btheta$.

\subsection{Structural limits}\label{sec:exactness}

Although the oracle mean prediction $\bpsi_{\orc}(\bmu)$ depends only on the response means $\bmu$, the following proposition shows that no procedure can attain it exactly, even when the number of queries is unbounded.

\begin{proposition}\label{prop:no-exact-oracle}
Under \cref{ass:query}, no procedure terminates almost surely at every $\bmu\in(-1,1)^n\setminus\{\bzero\}$ and has mean prediction $\bpsi_{\orc}(\bmu)$ at every such $\bmu$.
\end{proposition}

\Cref{prop:no-exact-oracle} is proved in \cref{app:exact-oracle}. Motivated by the impossibility result in \Cref{prop:no-exact-oracle}, in this work we study how small the deficit $\eta_A(\bmu)$ can be made with a given budget of queries. More precisely, we study dominating procedures under two finite query constraints. For a procedure $A$, let $N$ denote its total number of queries (a stopping time with respect to $\{\cF_t\}$) and $N_i:=\sum_{t=1}^N\ind_{\{a_t=i\}}$ the number of queries made to question $i$. For positive integers $\bk=(k_1,\ldots,k_n)$ and an integer $B\geq n$, define
\begin{align*}
\cD(\bk):=\{A\text{ dominating}:N_i\leq k_i\text{ for all }i=1,\ldots,n\},\qquad \cD_B:=\{A\text{ dominating}:N\leq B\},
\end{align*}
where we refer to $k_i$ as the \emph{cap} for question $i$. Note that $\cD(\bk)\subseteq\cD_{\sum_i k_i}$. The next proposition shows that a finite query bound imposes a polynomial structure on the common factor $c_A(\bmu)$.

\begin{proposition}\label{prop:structure}
Suppose that \cref{ass:query,ass:outcome} hold, and set $Q(\bmu):=\prod_{j=1}^n(1-\mu_j^2)$. For every $A\in\cD_B$, there is a polynomial $c_A$ of total degree at most $B-1$ such that $\bpsi_A(\bmu)=c_A(\bmu)\bmu$ for all $\bmu\in[-1,1]^n$; in particular, $\bpsi_A(\bzero)=\bzero$. Moreover, there is a polynomial $P_A$, nonnegative on $[-1,1]^n$, such that
\begin{align}\label{eq:factorization}
c_A(\bmu)-1=Q(\bmu)P_A(\bmu),
\end{align}
and $\deg P_A\leq B-2n-1$ unless $P_A\equiv0$. If $A\in\cD(\bk)$, then $\deg_{\mu_i}c_A\leq k_i-1$ for each $i$.
\end{proposition}

\Cref{prop:structure} is proved in \cref{app:poly}. For $A\in\cD_B$, we thus set $\eta_A(\bzero):=1$ by continuity. The boundary factor $Q(\bmu)$ shows that a single question with deterministic responses ($|\mu_j|=1$) forces $c_A(\bmu)=1$ across the entire collection.

\section{Fixed query caps}\label{sec:fixedcaps}
In this section, we study how large the common amplification factor $c_A(\bmu)$ can be when the query caps $\bk=(k_1,\ldots,k_n)$ are fixed. We call a procedure in $\cD(\bk)$ \emph{uniformly optimal} if its factor $c_A(\bmu)$ is at least as large as that of every other procedure in $\cD(\bk)$ at every $\bmu\ne\bzero$, and hence minimizes risk simultaneously for all $(\bmu,\btheta)$ with $\bmu^\top\btheta>0$.

\paragraph{Bernstein representation and optimization formulation.}
We first describe the mean predictions that a procedure can achieve under caps $\bk$. Let $p_i=(1+\mu_i)/2$ be the probability of a positive response on question~$i$, and write $\bp=(p_1,\ldots,p_n)$. We may assume that question~$i$ is queried exactly $k_i$ times, since a procedure that stops earlier can make the remaining queries and ignore their responses. Let $u_i$ be the number of positive responses on question~$i$, so that $u_i\simind\Bin(k_i,p_i)$. The counts $\bu=(u_1,\ldots,u_n)$ are a complete sufficient statistic for $\bmu\in(-1,1)^n$, and their joint probability mass function is the degree-$\bk$ tensor Bernstein basis \citep{Lorentz1986}
\begin{align}\label{eq:bernstein-basis}
\cB_{\bk,\bu}(\bp)=\prod_{j=1}^n\binom{k_j}{u_j}p_j^{u_j}(1-p_j)^{k_j-u_j}\qquad(\bzero\leq\bu\leq\bk).
\end{align}
By the Rao--Blackwell theorem \citep{Rao1945,Blackwell1947}, the conditional expectation $f_i(\bu)=\E(\widehat y_i\mid\bu)$ does not depend on $\bmu$, takes values in $[-1,1]$, and yields the same mean prediction,
\begin{align*}
\psi_{A,i}(\bmu)=\E_{\bmu}[f_i(\bu)]=\sum_{\bzero\leq\bu\leq\bk}f_i(\bu)\,\cB_{\bk,\bu}(\bp).
\end{align*}
Conversely, any arrays $f_i(\bu)\in[-1,1]$ that do not depend on $\bmu$ define a valid procedure with these mean predictions: query question~$i$ exactly $k_i$ times and draw $\widehat y_i\in\{-1,1\}$ independently with $\PP(\widehat y_i=1\mid\bu)=[1+f_i(\bu)]/2$. Searching over all procedures under caps $\bk$ therefore reduces to choosing the arrays $f_i(\bu)\in[-1,1]$.

By \cref{prop:structure}, any common amplification factor $c_A(\bmu)$ has degree at most $k_i-1$ in each $\mu_i$, and hence admits a unique expansion in the degree-$\bk$ tensor Bernstein basis,
\begin{align}\label{eq:gamma-expansion}
c(\bmu;\Gamma):=\sum_{\bzero\leq\bu\leq\bk}\Gamma(\bu)\,\cB_{\bk,\bu}(\bp)=\E_{\bmu}[\Gamma(\bu)].
\end{align}
By the Lehmann--Scheff\'e theorem \citep{LehmannScheffe1950}, the Bernstein coefficients $\Gamma(\bu)$ give the unique count-level unbiased estimator of $c(\bmu;\Gamma)$, and $\E_{\bmu}[f_i(\bu)]=\mu_i\,c(\bmu;\Gamma)$ uniquely determines $f_i(\bu)$ from $\Gamma$ whenever a solution exists. For a fixed $\bmu_0\in(-1,1)^n$, the largest attainable amplification factor at $\bmu_0$ is given by the semi-infinite linear program
\begin{align}\label{eq:opt-fixed}
\begin{aligned}
\max_{\Gamma,\,f_1,\ldots,f_n}\quad & c(\bmu_0;\Gamma)\\
\text{subject to}\quad & \E_{\bmu}[f_i(\bu)]=\mu_i\,c(\bmu;\Gamma),\qquad |f_i(\bu)|\leq 1,\qquad c(\bmu;\Gamma)\geq 1,
\end{aligned}
\end{align}
for all $i=1,\ldots,n$, $\bzero\leq\bu\leq\bk$ and $\bmu\in[-1,1]^n$. Problem~\eqref{eq:opt-fixed} is related to finite-sample Bernoulli factories \citep{GoyalSigman2012} and range-preserving unbiased estimation \citep{Hoeffding1984}.

In general, the optimizer of \eqref{eq:opt-fixed} may depend on $\bmu_0$ (\cref{rem:parity}). When every $k_i$ is odd, however, positivity of $\cB_{\bk,\bu}(\bp)$ on $(0,1)^n$ allows us to construct a single $\bmu_0$-free solution in two steps. We first derive a pointwise upper bound on $\Gamma(\bu)$ over all feasible rules, and then solve $\E_{\bmu}[f_i(\bu)]=\mu_i\,c(\bmu;\Gamma)$ in closed form at that bound and verify $|f_i(\bu)|\leq1$.

\paragraph{Pointwise upper bound for odd caps.}
In \eqref{eq:opt-fixed}, the constraint $|f_i(\bu)|\leq1$ on question~$i$ forces $\Gamma(\bu)\leq D_{k_i}(u_i)$ for every feasible Bernstein array. Taking the minimum over $i=1,\ldots,n$ gives the pointwise upper bound
\begin{align}\label{eq:pointwise-bound}
\Gamma(\bu)\leq D^\ast(\bu):=\min_{1\leq j\leq n} D_{k_j}(u_j)\qquad(\bzero\leq\bu\leq\bk).
\end{align}
Here, for an odd cap $K=2\ell+1$, the single-question bound $D_K(u)$ is defined by
\begin{align}\label{eq:D}
D_K(u):=\frac{2\sum_{w=0}^{u}\binom Kw}{\binom Ku}-1\quad(0\leq u\leq \ell),\qquad D_K(K-u)=D_K(u).
\end{align}
For $u\sim\Bin(K,p)$ with $p=(1+\mu)/2$, it satisfies $\E_\mu[\sign(2u-K)]=\mu\,\E_\mu[D_K(u)]$, so $\E_\mu[D_K(u)]$ is the amplification factor of the $K$-query majority vote over a single query. For $K\geq3$, we have $1=D_K(0)<D_K(1)<\cdots<D_K(\ell)$, so closer votes allow larger amplification. By \eqref{eq:pointwise-bound}, every feasible $\Gamma$ satisfies $c(\bmu_0;\Gamma)=\E_{\bmu_0}[\Gamma(\bu)]\leq\E_{\bmu_0}[D^\ast(\bu)]=c(\bmu_0;D^\ast)$ for all $\bmu_0\in(-1,1)^n$. Hence $\Gamma=D^\ast$ is uniformly optimal provided that it is feasible in \eqref{eq:opt-fixed}.

\paragraph{Closed-form optimal rule.}
Given the counts $\bu_{-i}:=(u_j)_{j\ne i}$ of all other questions, the bound $z_i=\min_{j\ne i}D_{k_j}(u_j)$ is fixed and independent of $u_i$, so $D^\ast(\bu)=\min[D_{k_i}(u_i),z_i]$. By completeness of $\bu_{-i}$, the constraint $\E_{\bmu}[f_i^\star(\bu)]=\mu_i\,c(\bmu;D^\ast)$ reduces to the one-dimensional equation in $\mu_i$,
\begin{align}\label{eq:1d-unbiased}
\E_{\mu_i}[f_i^\star(\bu)\mid\bu_{-i}]=\mu_i\,\E_{\mu_i}\bigl\{\min[D_{k_i}(u_i),z_i]\bigr\}\qquad(\mu_i\in[-1,1]).
\end{align}
Matching Bernstein coefficients at degree $k_i+1$ in \eqref{eq:1d-unbiased} gives the unique solution below.

Consider first equal odd caps $k_1=\cdots=k_n=K$. For each question~$i$, let $\bar x_i=(2u_i-K)/K$ be the sample mean (so $\bar x_i\ne0$) and $m_i=\min(u_i,K-u_i)$ the number of minority responses, so that $|\bar x_i|=1-2m_i/K$ and $D_K(u_i)=D_K(m_i)$. Write $\bar\bx=(\bar x_1,\ldots,\bar x_n)$, and let $m^\ast=\min_{1\leq j\leq n}m_j$ denote the smallest minority count across the questions. This minimum is attained by the questions with the largest vote margin $|2u_i-K|=K|\bar x_i|$, for which $|\bar x_i|=\|\bar\bx\|_\infty$. Thus $D^\ast(\bu)=D_K(m^\ast)$. The unique solution of \eqref{eq:1d-unbiased} is
\begin{align}\label{eq:equal-rule}
f_i^\star(\bu)=\underbrace{D_K(m^\ast)\,\bar x_i\vphantom{\frac{\binom{K}{m^\ast}}{\binom{K}{m_i}}}}_{\text{common amplification}}+\underbrace{\sign(\bar x_i)(-1)^{m_i-m^\ast}\frac{\binom{K}{m^\ast}}{\binom{K}{m_i}}\bigl[1-D_K(m^\ast)\|\bar\bx\|_\infty\bigr]}_{\text{exact correction}}.
\end{align}
Expression \eqref{eq:equal-rule} shows how the optimal rule differs from the plug-in rule $\bar x_i/\|\bar\bx\|_\infty$. Here each $\bar x_i$ is scaled by the count-level quantity $D_K(m^\ast)$ and adjusted by an exact correction that enforces common scaling in expectation. Whenever any question is unanimous ($m^\ast=0$, so $D_K(0)=1$ and $\|\bar\bx\|_\infty=1$), the correction vanishes and every question reverts to a single random response with conditional mean $\bar x_i$. For any question attaining $\|\bar\bx\|_\infty$ ($m_i=m^\ast$), the two terms sum to $\sign(\bar x_i)$, recovering the majority vote. For the remaining questions, however, the correction alternates in sign through $(-1)^{m_i-m^\ast}$ across successive minority counts.

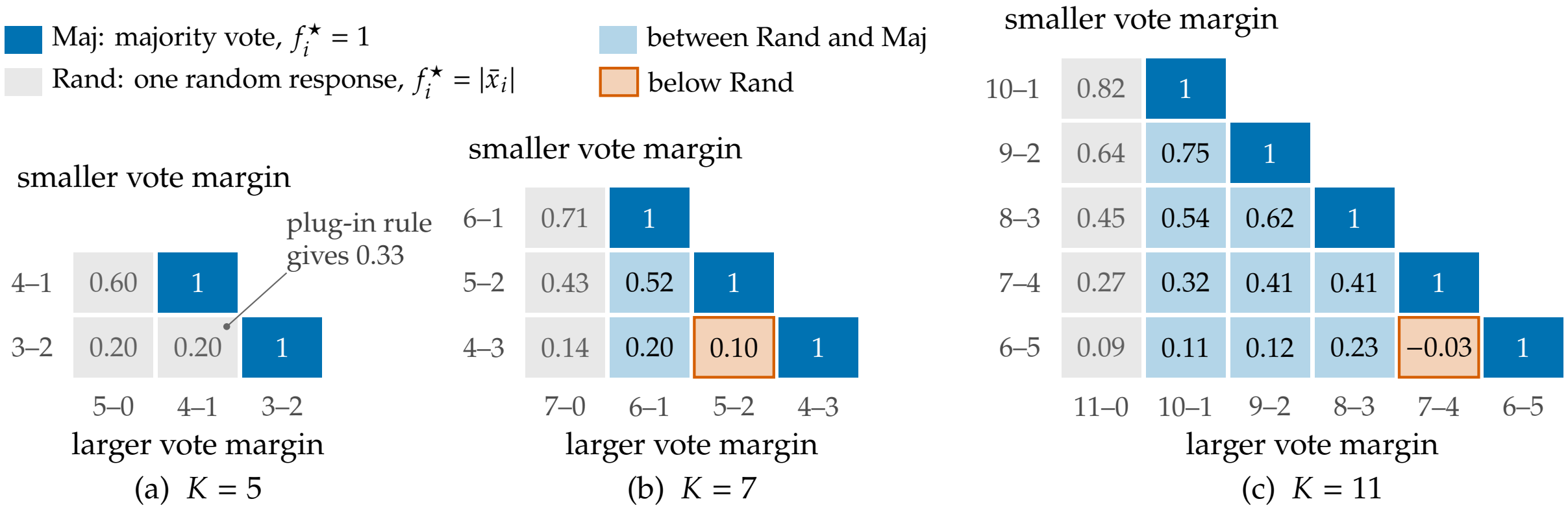
\begin{figure}[!t]
\centering
\begin{tikzpicture}[x=8.6mm, y=6.6mm,
  wcell/.style={minimum width=8.1mm, minimum height=6.1mm, inner sep=0pt, font=\scriptsize},
  wmaj/.style={wcell, fill=plotblue, text=white},
  wrnd/.style={wcell, fill=black!9, text=black!62},
  wup/.style={wcell, fill=plotblue!30},
  wdn/.style={wcell, fill=plotred!28, draw=plotred, line width=0.8pt},
  wkey/.style={minimum width=3.8mm, minimum height=2.8mm, inner sep=0pt},
  wleg/.style={anchor=west, font=\scriptsize, inner sep=0pt},
  wxtick/.style={anchor=north, font=\scriptsize, text=black!70},
  wytick/.style={anchor=east, font=\scriptsize, text=black!70},
  wxlab/.style={anchor=north, font=\footnotesize},
  wylab/.style={anchor=south west, font=\footnotesize},
  wtitle/.style={anchor=north, font=\footnotesize},
  wnote/.style={align=left, font=\scriptsize, text=black!75, inner sep=1pt},
  wlead/.style={black!60, line width=0.4pt}]
\node[wmaj, wkey, anchor=west] (k1) at (-1.3,4.75) {};  \node[wleg] at ([xshift=0.9mm]k1.east) {Maj: majority vote, $f_i^\star=1$};
\node[wrnd, wkey, anchor=west] (k2) at (-1.3,4.10) {};  \node[wleg] at ([xshift=0.9mm]k2.east) {Rand: one random response, $f_i^\star=|\bar x_i|$};
\node[wup,  wkey, anchor=west] (k3) at (5.75,4.75) {};  \node[wleg] at ([xshift=0.9mm]k3.east) {between Rand and Maj};
\node[wdn,  wkey, anchor=west] (k4) at (5.75,4.10) {};  \node[wleg] at ([xshift=0.9mm]k4.east) {below Rand};
\begin{scope}[xshift=0.00*8.6mm]
  \node[wylab] at (-1.3,2.14) {smaller vote margin};
  \node[wrnd] at (0,1) {0.60}; \node[wmaj] at (1,1) {1};
  \node[wrnd] at (0,0) {0.20}; \node[wrnd] at (1,0) {0.20}; \node[wmaj] at (2,0) {1};
  \node[wxtick] at (0,-0.56) {5--0}; \node[wxtick] at (1,-0.56) {4--1}; \node[wxtick] at (2,-0.56) {3--2};
  \node[wytick] at (-0.56,1) {4--1}; \node[wytick] at (-0.56,0) {3--2};
  \node[wxlab] at (1.00,-1.10) {larger vote margin};
  \node[wtitle] at (1.00,-1.78) {(a)\enskip $K=5$};
  \draw[wlead] (2.05,1.15) -- (1.34,0.32) node[circle, fill=black!60, inner sep=0.7pt] {};
  \node[wnote, anchor=south west] at (2.0,1.1) {plug-in rule\\gives 0.33};
\end{scope}
\begin{scope}[xshift=5.35*8.6mm]
  \node[wylab] at (-1.3,2.58) {smaller vote margin};
  \node[wrnd] at (0,2) {0.71}; \node[wmaj] at (1,2) {1};
  \node[wrnd] at (0,1) {0.43}; \node[wup] at (1,1) {0.52}; \node[wmaj] at (2,1) {1};
  \node[wrnd] at (0,0) {0.14}; \node[wup] at (1,0) {0.20}; \node[wdn] at (2,0) {0.10}; \node[wmaj] at (3,0) {1};
  \node[wxtick] at (0,-0.56) {7--0}; \node[wxtick] at (1,-0.56) {6--1}; \node[wxtick] at (2,-0.56) {5--2}; \node[wxtick] at (3,-0.56) {4--3};
  \node[wytick] at (-0.56,2) {6--1}; \node[wytick] at (-0.56,1) {5--2}; \node[wytick] at (-0.56,0) {4--3};
  \node[wxlab] at (1.50,-1.10) {larger vote margin};
  \node[wtitle] at (1.50,-1.78) {(b)\enskip $K=7$};
\end{scope}
\begin{scope}[xshift=11.70*8.6mm]
  \node[wylab] at (-1.3,4.58) {smaller vote margin};
  \node[wrnd] at (0,4) {0.82}; \node[wmaj] at (1,4) {1};
  \node[wrnd] at (0,3) {0.64}; \node[wup] at (1,3) {0.75}; \node[wmaj] at (2,3) {1};
  \node[wrnd] at (0,2) {0.45}; \node[wup] at (1,2) {0.54}; \node[wup] at (2,2) {0.62}; \node[wmaj] at (3,2) {1};
  \node[wrnd] at (0,1) {0.27}; \node[wup] at (1,1) {0.32}; \node[wup] at (2,1) {0.41}; \node[wup] at (3,1) {0.41}; \node[wmaj] at (4,1) {1};
  \node[wrnd] at (0,0) {0.09}; \node[wup] at (1,0) {0.11}; \node[wup] at (2,0) {0.12}; \node[wup] at (3,0) {0.23}; \node[wdn] at (4,0) {$-$0.03}; \node[wmaj] at (5,0) {1};
  \node[wxtick] at (0,-0.56) {11--0}; \node[wxtick] at (1,-0.56) {10--1}; \node[wxtick] at (2,-0.56) {9--2}; \node[wxtick] at (3,-0.56) {8--3}; \node[wxtick] at (4,-0.56) {7--4}; \node[wxtick] at (5,-0.56) {6--5};
  \node[wytick] at (-0.56,4) {10--1}; \node[wytick] at (-0.56,3) {9--2}; \node[wytick] at (-0.56,2) {8--3}; \node[wytick] at (-0.56,1) {7--4}; \node[wytick] at (-0.56,0) {6--5};
  \node[wxlab] at (2.50,-1.10) {larger vote margin};
  \node[wtitle] at (2.50,-1.78) {(c)\enskip $K=11$};
\end{scope}
\end{tikzpicture}
\caption{Prediction score $f_i^\star(\bu)$ in \eqref{eq:equal-rule} for $n=2$ questions with positive majorities and equal caps $K$. Rows and columns give the vote splits for the questions with the smaller and larger vote margins, respectively. Each cell shows the score for the row question. The rule follows the majority on the column question and on both questions when the margins coincide (diagonal). In the left column, the responses to the column question are unanimous, so $f_i^\star=|\bar x_i|$ for the row question. (a) At $K=5$ every cell is Maj or Rand, whereas the plug-in rule sets $1/3$ at $(4\text{--}1,3\text{--}2)$ and breaks dominance. (b) At $K=7$ the score falls below Rand only at $(5\text{--}2,4\text{--}3)$, to $11/105<1/7$. (c) At $K=11$ it turns negative at $(7\text{--}4,6\text{--}5)$, where $f_i^\star=-31/1155$ and the minority answer is predicted with probability $51.34\%$. Entries are rounded to two decimals.}
\label{fig:warmup}
\end{figure}

\begin{example}[Small equal odd caps]\label{ex:smallcaps}
For comparison, the \emph{majority-or-random rule} takes the majority vote on every question attaining the largest vote margin and selects one observed response uniformly at random on each remaining question. We compare \eqref{eq:equal-rule} with this rule and the plug-in rule for small odd $K$. See \cref{app:smallcaps} for the calculations at $K=3,5,7$.
\begin{itemize}[leftmargin=1.5em,itemsep=2pt,topsep=3pt]
\item \emph{$K=3$:} Only $m_i\in\{0,1\}$ occur, so the two boundary cases above determine the entire rule---majority when every question splits $2$--$1$ and a random response otherwise---coinciding with the plug-in rule. Since each question splits independently with probability $\frac34(1-\mu_j^2)$ and $D_3(1)=5/3$, the common factor is
\begin{align}\label{eq:k3-mean}
c(\bmu;D^\ast)=1+\frac23\Bigl(\frac34\Bigr)^n Q(\bmu)=1+\frac12\Bigl(\frac34\Bigr)^{n-1}Q(\bmu),
\end{align}
showing how requiring all other questions to split supplies the missing factors of $Q(\bmu)$ in \eqref{eq:factorization}.
\item \emph{$K=5$:} Whenever $m^\ast=1$ and $m_i=2$ (the cell $(4\text{--}1,3\text{--}2)$ for $n=2$), the correction in \eqref{eq:equal-rule} exactly offsets the amplification, giving $f_i^\star=\bar x_i$. The majority-or-random rule therefore still matches \eqref{eq:equal-rule}, whereas plug-in assigns $\pm1/3$ to the $3$--$2$ question and breaks dominance (\cref{app:plugin}; annotated cell in \cref{fig:warmup}(a)).
\item \emph{$K=7$ and $K=11$:} At $K=7$, the majority-or-random rule no longer yields a common factor (\cref{app:smallcaps}). For $n=2$ with positive majorities (\cref{fig:warmup}(b)), the score in \eqref{eq:equal-rule} for the question with the smaller vote margin exceeds the sample mean on $(6\text{--}1,5\text{--}2)$ and $(6\text{--}1,4\text{--}3)$ (light blue cells) and falls strictly below the sample mean on $(5\text{--}2,4\text{--}3)$ to $f_i^\star=11/105<1/7$ (red cell). At $K=11$ (\cref{fig:warmup}(c)), the correction makes the score negative on $(7\text{--}4,6\text{--}5)$, where $f_i^\star=-31/1155$, so the rule predicts the minority answer with probability $51.34\%$.
\end{itemize}
Thus \eqref{eq:equal-rule} is neither a convex combination of majority and random responses nor guaranteed to favour the majority sign with probability at least $1/2$.
\end{example}

For arbitrary odd caps $\bk=(k_1,\ldots,k_n)$, set $\bar x_i=(2u_i-k_i)/k_i$, $m_i=\min(u_i,k_i-u_i)$, $D^\ast=D^\ast(\bu)=\min_{1\leq j\leq n}D_{k_j}(m_j)$, and define $v_i=\max\{v\leq m_i:D_{k_i}(v)\leq D^\ast\}$. In this general case, the unique solution of \eqref{eq:1d-unbiased} is
\begin{align}\label{eq:unequal-rule}
f_i^\star(\bu)=D^\ast\bar x_i+\sign(\bar x_i)(-1)^{m_i-v_i}\frac{\binom{k_i}{v_i}}{\binom{k_i}{m_i}}\Bigl[1+D_{k_i}(v_i)-2D^\ast\Bigl(1-\frac{v_i}{k_i}\Bigr)\Bigr].
\end{align}
\Cref{alg:fixed} summarizes the procedure, which evaluates \eqref{eq:unequal-rule} directly in $O(\sum_{i=1}^nk_i)$ arithmetic operations without forming the full count table. The next theorem shows that this procedure is valid and uniformly optimal.

\begin{algorithm}[htbp]
\caption{Prediction under fixed odd caps}\label{alg:fixed}
\begin{algorithmic}[1]
\Require odd caps $k_1,\ldots,k_n$
\For{$i=1,\ldots,n$}
\State Query question $i$ exactly $k_i$ times; let $u_i$ be the number of positive responses, $\bar x_i=(2u_i-k_i)/k_i$, and $m_i=\min(u_i,k_i-u_i)$.
\EndFor
\State $D^\ast\gets\min_{1\leq j\leq n}D_{k_j}(m_j)$, with $D_K$ as in \eqref{eq:D}.
\For{$i=1,\ldots,n$}
\State $v_i\gets\max\{v\leq m_i:D_{k_i}(v)\leq D^\ast\}$, and compute $f_i=f_i^\star(\bu)$ from \eqref{eq:unequal-rule}, or from \eqref{eq:equal-rule} when all caps are equal.
\State Draw $\widehat y_i\in\{-1,1\}$ independently with $\PP(\widehat y_i=1\mid\bu)=(1+f_i)/2$.
\EndFor
\Ensure $\widehat\by$
\end{algorithmic}
\end{algorithm}

\begin{theorem}[Optimal procedure under odd caps]\label{thm:fixedcaps}
Suppose that \cref{ass:query,ass:outcome} hold, and let $\bk$ be a vector of positive odd caps. Then \cref{alg:fixed} is well defined, belongs to $\cD(\bk)$, and has mean prediction $\bpsi_{\bk}^\star(\bmu)=c_{\bk}^\star(\bmu)\bmu$, where
\begin{align}\label{eq:fixedmultiplier}
c_{\bk}^\star(\bmu)=\E_{\bmu}\Bigl[\min_{1\leq j\leq n}D_{k_j}(u_j)\Bigr],\qquad u_j\simind\Bin(k_j,p_j),\qquad p_j=(1+\mu_j)/2.
\end{align}
Every $A\in\cD(\bk)$ satisfies
\begin{align*}
1\leq c_A(\bmu)\leq c_{\bk}^\star(\bmu)\leq\nmu^{-1}\qquad(\bmu\ne\bzero).
\end{align*}
Consequently, among all procedures in $\cD(\bk)$, \cref{alg:fixed} minimizes risk simultaneously for all $(\bmu,\btheta)$ with $\bmu^\top\btheta>0$. If $A\in\cD(\bk)$ has a different mean-prediction function, then $c_A(\bmu)<c_{\bk}^\star(\bmu)$ at every $\bmu\in(-1,1)^n$. Finally, $c_{\bk}^\star(\bmu)>1$ if all $k_i\geq3$ and $0<\nmu<1$, whereas $c_{\bk}^\star(\bmu)=1$ if $\nmu=1$ or some $k_i=1$.
\end{theorem}

\Cref{thm:fixedcaps} is proved in \cref{app:attain}. Two implications are worth noting. First, under fixed odd caps there is no gain from adapting the query order or stopping early: \cref{alg:fixed} is non-adaptive yet attains the unique optimal mean prediction across all procedures in $\cD(\bk)$. Second, combining \cref{thm:fixedcaps} with \cref{ex:smallcaps} shows that the plug-in rule at $K=3$ and the majority-or-random rule at $K=3,5$ are uniformly optimal, whereas the majority-or-random rule already fails to dominate the baseline at $K=7$.

Before turning to total query budgets, we conclude this section with two remarks on the scope of \cref{thm:fixedcaps}: how the gain over the baseline scales with the collection size $n$ (\cref{rem:collection-size}), and what happens when the caps are even (\cref{rem:parity}).

\begin{remark}[Effect of collection size]\label{rem:collection-size}
For fixed equal odd caps $K=2\ell+1$, the gain over a single query drops exponentially as the number of questions $n$ grows. Whenever any question receives unanimous responses, $D^\ast$ equals $1$. Otherwise, $D^\ast-1$ is at most $D_K(\ell)-1$. With $p_i=(1+\mu_i)/2$, each question is unanimous with probability $p_i^K+(1-p_i)^K\geq2^{1-K}$, so independence across questions gives
\begin{align*}
c_{(K,\ldots,K)}^\star(\bmu)-1\leq [D_K(\ell)-1]\prod_{i=1}^n[1-p_i^K-(1-p_i)^K]\leq [D_K(\ell)-1](1-2^{1-K})^n.
\end{align*}
Avoiding unanimous draws in larger collections therefore requires $K$ to grow at least logarithmically in $n$.
\end{remark}

\begin{remark}[Even caps]\label{rem:parity}
The oddness condition in \cref{thm:fixedcaps} is essential. When the query caps are even, the optimizer of \eqref{eq:opt-fixed} can depend on $\bmu_0$, and uniform optimality can fail. Specifically, under \cref{ass:query,ass:outcome} with $n=2$ and $\bk=(4,4)$, the factors
\begin{align*}
c_\pm(\bmu)=1+Q(\bmu)\Bigl(\frac38\pm\frac{\mu_1\mu_2}8\Bigr)
\end{align*}
are attained by procedures in $\cD(\bk)$, but no $A\in\cD(\bk)$ satisfies $c_A\geq\max\{c_+,c_-\}$ everywhere. Hence no procedure in $\cD(\bk)$ is uniformly optimal; a more detailed discussion is provided in \cref{app:parity}.
\end{remark}

\section{Total query budgets}\label{sec:budget}

We now move from fixed query caps to a total budget of $B$ queries, studying procedures in $\cD_B$ that may allocate queries across the $n$ questions.

\subsection{Budget limits}\label{sec:gap}

When $B\leq2n$, \cref{prop:structure} forces $P_A\equiv0$, so no procedure in $\cD_B$ can improve upon the baseline. At $B=2n+1$, however, strict improvement becomes possible. For any budget $B=2n+r$ with $1\leq r\leq n$, \cref{alg:onset} chooses a subset $S$ of $r$ questions uniformly at random and queries each remaining question $j\notin S$ twice, using its first response as the prediction. If the two responses disagree for every $j\notin S$ (which holds vacuously when $r=n$), it runs \cref{alg:fixed} on $S$ with equal caps $K=3$ (the three-response majority when $r=1$); otherwise it reverts to a single query ($K=1$) on each question in $S$. Since two responses on $j\notin S$ disagree with probability $(1-\mu_j^2)/2$, this check supplies the missing factors $1-\mu_j^2$ of $Q(\bmu)$ in \eqref{eq:factorization}, playing the same role as split votes in \cref{ex:smallcaps}.

\begin{algorithm}[htbp]
\caption{Prediction with a budget of $2n+r$ queries}\label{alg:onset}
\begin{algorithmic}[1]
\Require budget $B\in\{2n+1,\ldots,3n\}$
\State Set $r\gets B-2n$ and draw $S$ uniformly from the $r$-element subsets of $\{1,\ldots,n\}$.
\State For each $j\notin S$, query question $j$ twice and set $\widehat y_j$ to its first response.
\State Set $K\gets3$ if $r=n$ or the two responses disagree for every $j\notin S$, and $K\gets1$ otherwise.
\State Run \cref{alg:fixed} on $S$ with $k_i=K$ for all $i\in S$ (the $K$-response majority when $r=1$) to obtain $(\widehat y_i)_{i\in S}$.
\Ensure $\widehat\by$
\end{algorithmic}
\end{algorithm}

\begin{proposition}\label{prop:onset}
Suppose that \cref{ass:query,ass:outcome} hold. If $B\leq2n$, every $A\in\cD_B$ has mean prediction $\bpsi_A(\bmu)=\bmu$.  For $B=2n+r$ with $1\leq r\leq n$, \cref{alg:onset} belongs to $\cD_B$ and has mean prediction
\begin{align}\label{eq:firstgain}
\psi_i(\bmu)=\mu_i\Bigl[1+\frac{r}{n2^n}\Bigl(\frac32\Bigr)^{r-1}Q(\bmu)\Bigr]\qquad(i=1,\ldots,n).
\end{align}
Whenever $\bmu^\top\btheta>0$ and $\nmu<1$, its risk is strictly smaller than the baseline risk and strictly decreases with $r$.
\end{proposition}

\Cref{prop:onset} is proved in \cref{app:onset}. To see how a larger budget $B>3n$ should be distributed across questions, consider the deficit $\eta_{\bk}^\star(\bmu):=1-\nmu\,c_{\bk}^\star(\bmu)$ of \cref{alg:fixed} under odd caps $\bk$. When the caps $k_i$ are large and the sample means $|\bar x_i|$ stay away from zero, we have $D_{k_i}(u_i)\approx|\bar x_i|^{-1}$, so \eqref{eq:fixedmultiplier} gives $c_{\bk}^\star(\bmu)\approx\E_{\bmu}[(\max_i|\bar x_i|)^{-1}]$. Linearizing $1-\nmu/\max_i|\bar x_i|$ around $\nmu$ then yields
\begin{align}\label{eq:heuristic}
\eta_{\bk}^\star(\bmu)\approx\frac{\E_{\bmu}\max_i|\bar x_i|-\nmu}{\nmu}.
\end{align}
The deficit is therefore driven by how far $\max_i|\bar x_i|$ overshoots $\nmu$, which comes mostly from questions whose $|\mu_i|$ is close to $\nmu$. Let $\Delta_i:=\nmu-|\mu_i|$ be the gap of question~$i$ below the maximum and set $k_{\min}:=\min_i k_i$. As shown in \cref{app:gap-proof}, for any odd caps $k_i\geq3$ and any $\kappa\in(0,1)$, whenever $\nmu\geq\kappa$ we have
\begin{align}\label{eq:gapbound}
\eta_{\bk}^\star(\bmu)\leq\frac{2\sqrt{2\pi}}\kappa\sum_{i=1}^n\frac{\exp[-(k_i-1)\Delta_i^2/2]}{\sqrt{k_i-1}}+\frac{32}{\kappa^3k_{\min}}.
\end{align}
Each summand decays exponentially in $(k_i-1)\Delta_i^2$, so a non-leading question contributes negligibly once $k_i$ is large relative to $\Delta_i^{-2}$, whereas questions near the maximum contribute at scale $k_i^{-1/2}$.

\subsection{Two-stage allocation and global guarantees}\label{sec:pilot}

The bound \eqref{eq:gapbound} points to a simple allocation strategy: direct most queries to questions with small gaps $\Delta_i$, while giving separated questions just enough queries to keep both $k_i\Delta_i^2$ and $k_{\min}$ large. Because the gaps $\Delta_i$ are unknown, we estimate them in a first stage and run \cref{alg:fixed} on fresh responses in a second stage (\cref{alg:pilot}). When $L>0$, we first query each question $L$ times to form sample means $\bar x_i^{(1)}$ and empirical gaps
\begin{align*}
\widehat\Delta_i=\max_{1\leq j\leq n}|\bar x_j^{(1)}|-|\bar x_i^{(1)}|.
\end{align*}
Regularizing $\widehat\Delta_i^2$ with a smoothing parameter $\lambda\in(0,1]$ gives the inverse-squared-gap weights
\begin{align}\label{eq:alloc-weights}
w_i=\frac{(\lambda^2+\widehat\Delta_i^2)^{-1}}{\sum_{j=1}^n(\lambda^2+\widehat\Delta_j^2)^{-1}},\qquad \widehat k_i\approx(B-nL)w_i.
\end{align}
To keep every second-stage cap odd and at least three, \cref{alg:pilot} reserves three queries per question and distributes the remaining $T=\lfloor(B-nL-3n)/2\rfloor$ query pairs by largest-remainder rounding. Since $\widehat\Delta_i\leq1$ and $\lambda\leq1$, every question receives at least $\min_i\widehat k_i\geq2T\min_i w_i\geq T\lambda^2/n$ queries, which controls the remainder in \eqref{eq:gapbound}.

For fixed $n$ and $L^{-1/2}=o(\lambda)$, the first-stage error satisfies $\max_i|\widehat\Delta_i-\Delta_i|=O_{\PP}(L^{-1/2})=o_{\PP}(\lambda)$. Questions with $\Delta_i=o(\lambda)$ therefore have asymptotically equal weights, while those with $\lambda=o(\Delta_i)$ receive weights of order $\lambda^2/\Delta_i^2$ in probability.

\begin{algorithm}[!htb]
\caption{Two-stage allocation $A_{B,L,\lambda}^\star$}\label{alg:pilot}
\begin{algorithmic}[1]
\Require budget $B$, integer $L\geq0$ and $\lambda\in(0,1]$, with $nL+3n\leq B$
\State Set $T\gets\lfloor(B-nL-3n)/2\rfloor$.
\If{$L>0$}
\State Query each question $L$ times to obtain first-stage means $\bar x_i^{(1)}$ and $\widehat\Delta_i\gets\max_j|\bar x_j^{(1)}|-|\bar x_i^{(1)}|$.
\Else
\State Set $\widehat\Delta_i\gets0$ for every $i$.
\EndIf
\State Set $w_i\gets(\lambda^2+\widehat\Delta_i^2)^{-1}\big/\sum_{j=1}^n(\lambda^2+\widehat\Delta_j^2)^{-1}$; round $(Tw_i)$ to integers $(t_i)$ summing to $T$ by largest remainders (breaking ties by index), and set $\widehat k_i\gets3+2t_i$.
\State Run \cref{alg:fixed} on fresh responses with caps $\widehat\bk=(\widehat k_1,\ldots,\widehat k_n)$ to obtain $\widehat\by$.
\Ensure $\widehat\by$
\end{algorithmic}
\end{algorithm}

Conditionally on the first stage, the second stage runs \cref{alg:fixed} on fresh responses with odd caps $\widehat\bk$. Taking expectations in \cref{thm:fixedcaps} therefore gives
\begin{align}\label{eq:reuse-identity}
\E_{\bmu}\widehat\by=\E_{\bmu}\!\left[c_{\widehat\bk}^\star(\bmu)\right]\bmu,\qquad \eta_{A_{B,L,\lambda}^\star}(\bmu)=\E_{\bmu}\!\left[\eta_{\widehat\bk}^\star(\bmu)\right].
\end{align}
Since $1\leq c_{\widehat\bk}^\star(\bmu)\leq\nmu^{-1}$ for all $\bmu\ne\bzero$, the same bounds hold for $\E_{\bmu}[c_{\widehat\bk}^\star(\bmu)]$, so \cref{alg:pilot} dominates the baseline for every admissible $(L,\lambda)$. Although \cref{alg:pilot} predicts from the second-stage responses alone, one can also incorporate the first-stage counts via Rao--Blackwellization in $O(B+n^2)$ operations without changing \eqref{eq:reuse-identity} or increasing the variance of any prediction score (\cref{app:pilot-reuse}).

\paragraph{Complete budget policy and tuning.}
For $B\geq3n$, we run \cref{alg:pilot} with the tuning schedule
\begin{align}\label{eq:unified-tuning}
\begin{aligned}
L_B&=\begin{cases}
0,& n=2\ \text{or}\ B<9n^2,\\
\lfloor\sqrt B/n\rfloor_{\mathrm{odd}},&n\geq3,\ B\geq9n^2,
\end{cases}\\[3pt]
\lambda_B^2&=\begin{cases}
1,&L_B=0,\\
\min\{1,(\log\log B)/L_B\},&L_B>0,
\end{cases}
\end{aligned}
\end{align}
where $\lfloor x\rfloor_{\mathrm{odd}}$ denotes the largest positive odd integer not exceeding $x$. When $n=2$, setting $L_B=0$ splits the budget evenly between the two questions up to rounding. When $n\geq3$, the threshold $B\geq9n^2$ ensures that $L_B\geq3$ (a single first-stage query per question would give $|\bar x_i^{(1)}|=1$ everywhere and zero empirical gaps) while leaving at least half the budget for the second stage. As $B\to\infty$ with $n\geq3$ fixed, the first stage uses only $nL_B\sim\sqrt B=o(B)$ queries, and $L_B\lambda_B^2=\log\log B$ for all large $B$ gives $L_B^{-1/2}=o(\lambda_B)$ and $\lambda_B\to0$. Moreover, $T\lambda_B^2/n\sim\sqrt B\log\log B/2$, so the remainder in \eqref{eq:gapbound} is $o(B^{-1/2})$ for fixed $\kappa$.

For smaller budgets, we use the baseline when $n\leq B\leq2n$ and \cref{alg:onset} when $2n+1\leq B<3n$, since any fixed vector of positive odd caps summing to less than $3n$ has a coordinate equal to one and yields no gain by \cref{thm:fixedcaps}. At the boundary $B=3n$, we have $L_B=T=0$, so \cref{alg:onset,alg:pilot} both reduce to \cref{alg:fixed} with three queries per question. \Cref{tab:budget} summarizes the complete policy $A_B^\star$. Other tuning schedules, including a shorter first stage using $O\{n^2(\log\log B)^2\}$ queries, are treated in \cref{app:tuning,app:short-pilot}.

\begin{table}[!htb]
\centering
\caption{Complete budget policy $A_B^\star$ with $(L_B,\lambda_B)$ as in \eqref{eq:unified-tuning}.}\label{tab:budget}
\small
\begin{tabular}{@{}l >{\raggedright\arraybackslash}p{5.1cm} >{\raggedright\arraybackslash}p{5.0cm}@{}}
\toprule
Budget & Procedure & Reason \\
\midrule
$n\leq B\leq2n$ & One response per question & Improvement is impossible. \\
$2n+1\leq B<3n$ & \cref{alg:onset} & Every feasible vector of odd caps has a cap equal to one. \\
$B\geq3n$ & \cref{alg:pilot} with $(L_B,\lambda_B)$ & All questions can be assigned odd caps of at least three. \\
\bottomrule
\end{tabular}
\end{table}

By \cref{prop:structure}, $\eta_A(\bmu)\to1$ as $\bmu\to\bzero$ for every $A\in\cD_B$. We therefore measure global performance by the worst-case deficit over $\{\bmu:\nmu\geq\kappa\}$ for $\kappa\in(0,1)$. On this set, the baseline already achieves deficit $1-\nmu\leq1-\kappa$. Meanwhile, when all $|\mu_i|=\kappa$ and each question receives $K\sim B/n$ queries, each sample mean has standard deviation of order $\sqrt{(1-\kappa^2)n/B}$. Together with the baseline bound and \eqref{eq:heuristic}, this suggests the scale
\begin{align*}
r_{B,n}(\kappa):=(1-\kappa)\wedge\frac{\sqrt{1-\kappa^2}}{\kappa}\sqrt{\frac nB}.
\end{align*}
The next theorem gives a lower bound of $c\,r_{B,n}(\kappa)$ on the minimax deficit for a universal constant $c>0$, even for adaptive procedures. Both equal odd caps and $A_B^\star$ match this bound up to logarithmic factors in $n$.

\begin{theorem}[Minimax deficit under a total query budget]\label{thm:global}
Suppose that \cref{ass:query,ass:outcome} hold, and let $B\geq n$. Then the procedure $A_B^\star$ in \cref{tab:budget} belongs to $\cD_B$, and if $B\geq2n+1$, its risk is strictly smaller than the baseline risk for every $(\bmu,\btheta)$ with $\bmu^\top\btheta>0$ and $\nmu<1$. Moreover, there exist universal constants $c,C>0$ such that, for every $\kappa\in(0,1)$,
\begin{align}
c\,r_{B,n}(\kappa)\leq\inf_{A\in\cD_B}\sup_{\bmu:\,\nmu\geq\kappa}\eta_A(\bmu)&\leq C\sqrt{\log(2n)}\,r_{B,n}(\kappa),\label{eq:budget-minimax}\\
\sup_{\bmu:\,\nmu\geq\kappa}\eta_{A_B^\star}(\bmu)&\leq C\log(2n)\,r_{B,n}(\kappa),\label{eq:budget-policy}
\end{align}
where the upper bound in \eqref{eq:budget-minimax} is attained by \cref{alg:fixed} with equal odd caps $K=\lfloor B/n\rfloor_{\mathrm{odd}}$.
\end{theorem}

\Cref{thm:global} is proved in \cref{app:budget-nonasymptotic}. For fixed $n$, $A_B^\star$ attains the minimax rate $r_{B,n}(\kappa)$ uniformly over $B$ and $\kappa$ without knowing $\kappa$: the minimax deficit is of order $B^{-1/2}$ when $\kappa\in(0,1)$ is fixed, and for a sequence $\kappa=\kappa_B$ it vanishes if and only if $\sqrt B\,\kappa_B\to\infty$. By \eqref{eq:deficit} and \eqref{eq:D-risk}, the same bounds \eqref{eq:budget-minimax} hold up to universal constants for the minimax excess risk $\inf_{A\in\cD_B}\sup\{R_A(\bmu,\btheta)-R_{\orc}(\bmu,\btheta)\}$ over all $(\bmu,\btheta)$ with $\bmu^\top\btheta>0$ and $\nmu\geq\kappa$. In addition, the nonasymptotic bound in \cref{app:budget-nonasymptotic} refines the logarithmic factor in \eqref{eq:budget-policy} to $\sqrt{\log(2n)}$ once $\log\log B$ exceeds $\log(2n)$.

\subsection{Sharp local optimality}\label{sec:sharp}

By \cref{thm:global}, equal odd caps $K=\lfloor B/n\rfloor_{\mathrm{odd}}$ already attain the global minimax rate for fixed $n$, as well as the sharper $\sqrt{\log(2n)}$ bound when $n$ grows. Yet at any fixed $\bmu$ with a unique largest absolute response mean, their deficit decays exponentially in $B$ (\cref{app:separated}). The slower $B^{-1/2}$ rate comes from points where $\nmu$ fails to be differentiable, namely when two or more questions tie for the largest absolute mean. We therefore examine local neighbourhoods where two leading absolute means lie within $O(B^{-1/2})$ of each other while the remaining ones stay separated.

Fix a compact interval $\cT=[\tau_-,\tau_+]\subset(0,1)$, a bound $\bar h\geq0$ and, when $n>2$, a separation $\gamma\in(0,\tau_-)$. For each budget $B$, let $\cL_B$ consist of all $\bmu\in[-1,1]^n$ for which there exist $\tau\in\cT$, $h\in[-\bar h,\bar h]$ and distinct indices $i_1,i_2$ satisfying
\begin{align}\label{eq:local}
|\mu_{i_1}|=\tau+\frac{h}{2\sqrt B},\qquad |\mu_{i_2}|=\tau-\frac{h}{2\sqrt B},\qquad |\mu_j|\leq\tau-\gamma\quad(j\notin\{i_1,i_2\}),
\end{align}
omitting the last condition when $n=2$.

For $\bmu\in\cL_B$ with fixed $n>2$, the two leading questions have gaps of order at most $B^{-1/2}=o(\lambda_B)$, whereas every other gap is at least $\gamma$. Under \eqref{eq:alloc-weights} and \eqref{eq:unified-tuning}, the weights therefore concentrate on the leading pair with $w_{i_1},w_{i_2}\to1/2$ in probability; because $nL_B=o(B)$, each leading question receives roughly $B/2$ queries, matching the two-question case. Take for concreteness $\mu_1=\tau+h/(2\sqrt B)$ and $\mu_2=\tau-h/(2\sqrt B)$ with $h\geq0$. Then the second-stage means $\bar x_1,\bar x_2$ each have variance roughly $2(1-\tau^2)/B$, so $\sqrt B(\bar x_2-\bar x_1)$ is approximately normal with mean $-h$ and variance $4(1-\tau^2)$. Writing $\max(\bar x_1,\bar x_2)-\mu_1=(\bar x_1-\mu_1)+(\bar x_2-\bar x_1)_+$ in \eqref{eq:heuristic} suggests that $\sqrt B\,\eta_{A_B^\star}(\bmu)$ approaches
\begin{align}\label{eq:profile}
F_\tau(h):=\frac1\tau\E(\sigma_\tau Z-|h|)_+,\qquad \sigma_\tau:=2\sqrt{1-\tau^2},\qquad Z\sim N(0,1).
\end{align}
The next theorem confirms that $F_\tau(h)$ is the sharp local limit over all dominating procedures and is attained uniformly by $A_B^\star$.

\begin{theorem}[Sharp local optimality]\label{thm:cost}
Suppose that \cref{ass:query,ass:outcome} hold. For fixed $n$, as $B\to\infty$, uniformly over $\bmu\in\cL_B$ with parameters $\tau,h$ in \eqref{eq:local},
\begin{align}\label{eq:local-sandwich}
F_\tau(h)-o(1)\leq\inf_{A\in\cD_B}\sqrt B\,\eta_A(\bmu)\leq\sqrt B\,\eta_{A_B^\star}(\bmu)\leq F_\tau(h)+o(1).
\end{align}
\end{theorem}

The proof is given in \cref{app:budget-nonasymptotic}. Even though the lower bound in \eqref{eq:local-sandwich} holds pointwise in $\bmu$ over all procedures in $\cD_B$, including fully adaptive ones, $A_B^\star$ achieves the matching upper bound uniformly over $\cL_B$. The nonasymptotic analysis in the appendix further shows that \eqref{eq:local-sandwich} continues to hold whenever $n^2\log\log B=o(\sqrt B)$.

Because equal odd caps already achieve the global rate in \cref{thm:global}, the benefit of learning the allocation shows up at the level of the local constant. To quantify this gain, let $\cL_B(\tau,h)$ be the set of all $\bmu$ satisfying \eqref{eq:local} for a fixed pair $(\tau,h)$, allowing any two questions to lead, and compare $\cD_B$ with procedures restricted to deterministic query caps $\bk$ fixed before querying ($\sum_i k_i\leq B$, with each $k_i\geq1$). Within those caps, a procedure may still adapt its query order and stopping time to the responses.

\begin{corollary}[Cost of fixing the query caps in advance]\label{cor:fixed-budget}
Suppose that \cref{ass:query,ass:outcome} hold and $n>2$ is fixed. As $B\to\infty$, uniformly over $\tau\in\cT$ and $|h|\leq\bar h$,
\begin{align}\label{eq:fixed-budget}
\begin{aligned}
\inf_{A\in\cD_B}\sup_{\bmu\in\cL_B(\tau,h)}\sqrt B\,\eta_A(\bmu)&=F_\tau(h)+o(1),\\
\inf_{\bk:\,\sum_i k_i\leq B}\inf_{A\in\cD(\bk)}\sup_{\bmu\in\cL_B(\tau,h)}\sqrt B\,\eta_A(\bmu)&=\sqrt{\frac n2}\,F_\tau\!\left(h\sqrt{\frac2n}\right)+o(1).
\end{aligned}
\end{align}
Both conclusions continue to hold if all response means outside the leading pair are set to zero.
\end{corollary}

Among deterministic caps, \cref{alg:fixed} with equal odd caps $K=\lfloor B/n\rfloor_{\mathrm{odd}}$ already achieves the second limit in \eqref{eq:fixed-budget}: it devotes $K\sim B/n$ queries to each leading question ($2K\sim 2B/n$ to the pair), so applying \cref{thm:cost} at budget $2K$ gives, uniformly over $\cL_B$,
\begin{align}\label{eq:balanced-limit}
\sqrt B\,\eta_{(K,\ldots,K)}^\star(\bmu)=\sqrt{\frac n2}\,F_\tau\!\left(h\sqrt{\frac2n}\right)+o(1).
\end{align}
Conversely, for any fixed cap vector with $\sum_i k_i\leq B$, the two smallest caps sum to at most $2B/n$, and those two questions may form the leading pair. Because $F_\tau(h)$ is strictly positive and strictly decreasing in $|h|$, fixing the caps in advance strictly increases the local minimax constant for every $n>2$, by a factor of $\sqrt{n/2}$ at an exact tie ($h=0$). The proofs of \cref{cor:fixed-budget} and \eqref{eq:balanced-limit} are deferred to \cref{app:balanced-proof}.

\FloatBarrier
\section{Numerical results}\label{sec:numerics}

We examine the finite-budget behaviour of the bounds in \cref{thm:cost} by evaluating the exact binomial expectations in double precision without simulation.

\begin{figure}[!htbp]
\centering
\begin{minipage}{0.6\textwidth}
\centering
\begin{tikzpicture}
\begin{axis}[
  width=0.95\linewidth, height=0.70\linewidth,
  font=\small, tick label style={font=\scriptsize},
  label style={font=\small}, title style={font=\small},
  axis lines=left, tick align=outside,
  legend style={font=\scriptsize, draw=none,
    at={(0.5,-0.26)}, anchor=north, column sep=3pt},
  legend columns=2,
  xlabel={Local separation, $h$},
  ylabel={Scaled deficit, $\sqrt{B}\,\eta$},
  xmin=0, xmax=4, ymin=0, ymax=1.15,
  xtick={0,1,2,3,4}, ytick={0,0.2,0.4,0.6,0.8,1.0}
]
\addplot[gray,densely dotted,thick] coordinates {
(0.0,0.9862234835967469)
(0.02,0.9719356699596883)
(0.04,0.9577569600699383)
(0.06,0.943688086962104)
(0.08,0.9297297613075094)
(0.1,0.9158826711812331)
(0.12,0.9021474818393381)
(0.14,0.8885248355063444)
(0.16,0.8750153511732038)
(0.18,0.86161962440575)
(0.2,0.8483382271638441)
(0.22,0.835171707631299)
(0.24,0.822120590056649)
(0.26,0.8091853746049209)
(0.28,0.7963665372204367)
(0.3,0.7836645295007392)
(0.32,0.7710797785817497)
(0.34,0.758612687034177)
(0.36,0.7462636327712376)
(0.38,0.7340329689677678)
(0.4,0.7219210239907273)
(0.42,0.7099281013411748)
(0.44,0.6980544796076663)
(0.46,0.6863004124311762)
(0.48,0.6746661284814921)
(0.5,0.6631518314451081)
(0.52,0.6517577000246072)
(0.54,0.6404838879495027)
(0.56,0.629330523998535)
(0.58,0.6182977120334001)
(0.6,0.6073855310438214)
(0.62,0.5965940352039834)
(0.64,0.5859232539402269)
(0.66,0.5753731920099697)
(0.68,0.5649438295917727)
(0.7000000000000001,0.5546351223864616)
(0.72,0.5444470017292317)
(0.74,0.5343793747126775)
(0.76,0.5244321243205802)
(0.78,0.5146051095723847)
(0.8,0.5048981656782574)
(0.8200000000000001,0.49531110420460084)
(0.84,0.48584371324987213)
(0.86,0.47649575763060975)
(0.88,0.46726697907748405)
(0.9,0.45815709644127356)
(0.92,0.4491658059085615)
(0.9400000000000001,0.44029278122703713)
(0.96,0.4315376739401855)
(0.98,0.4229001136312465)
(1.0,0.41437970817624037)
(1.02,0.4059760440058366)
(1.04,0.397688686375967)
(1.06,0.38951717964687566)
(1.08,0.38146104757052335)
(1.1,0.3735197935860244)
(1.12,0.3656929011229945)
(1.1400000000000001,0.3579798339125477)
(1.16,0.3503800363057503)
(1.18,0.34289293359926387)
(1.2,0.335517932368015)
(1.22,0.3282544208045959)
(1.24,0.32110176906520294)
(1.26,0.3140593296218427)
(1.28,0.3071264376206118)
(1.3,0.30030241124571916)
(1.32,0.29358655208911144)
(1.34,0.28697814552535317)
(1.36,0.2804764610915671)
(1.3800000000000001,0.2740807528721712)
(1.4000000000000001,0.26779025988810634)
(1.42,0.2616042064903749)
(1.44,0.25552180275757286)
(1.46,0.24954224489715093)
(1.48,0.2436647156501736)
(1.5,0.2378883846992975)
(1.52,0.2322124090796989)
(1.54,0.22663593359266299)
(1.56,0.22115809122163158)
(1.58,0.21577800355037768)
(1.6,0.21049478118308124)
(1.62,0.20530752416601133)
(1.6400000000000001,0.20021532241057038)
(1.6600000000000001,0.19521725611745205)
(1.68,0.19031239620159482)
(1.7,0.18549980471772334)
(1.72,0.18077853528617857)
(1.74,0.17614763351882828)
(1.76,0.17160613744473074)
(1.78,0.16715307793535522)
(1.8,0.16278747912907432)
(1.82,0.15850835885469805)
(1.84,0.15431472905378882)
(1.86,0.15020559620149382)
(1.8800000000000001,0.1461799617257278)
(1.9000000000000001,0.1422368224243276)
(1.92,0.1383751708801274)
(1.94,0.13459399587354598)
(1.96,0.1308922827925709)
(1.98,0.12726901403988727)
(2.0,0.12372316943687371)
(2.02,0.12025372662436518)
(2.04,0.11685966145985735)
(2.06,0.11353994841098125)
(2.08,0.11029356094510355)
(2.1,0.10711947191475926)
(2.12,0.1040166539387798)
(2.14,0.10098407977891036)
(2.16,0.09802072271176629)
(2.18,0.09512555689588313)
(2.2,0.09229755773373438)
(2.22,0.08953570222856791)
(2.24,0.08683896933582728)
(2.2600000000000002,0.08420634030907131)
(2.2800000000000002,0.0816367990402163)
(2.3000000000000003,0.07912933239392488)
(2.32,0.07668293053605128)
(2.34,0.07429658725599626)
(2.36,0.071969300282784)
(2.38,0.0697000715948672)
(2.4,0.06748790772337869)
(2.42,0.06533182004887185)
(2.44,0.06323082509135121)
(2.46,0.06118394479352423)
(2.48,0.05919020679720345)
(2.5,0.05724864471271874)
(2.52,0.055358298381325985)
(2.54,0.0535182141304869)
(2.56,0.051727445021986805)
(2.58,0.04998505109280015)
(2.6,0.04829009958867239)
(2.62,0.046641665190367936)
(2.64,0.04503883023253243)
(2.66,0.043480684915117467)
(2.68,0.04196632750738896)
(2.7,0.040494864544429764)
(2.72,0.039065411016165404)
(2.74,0.037677090548883276)
(2.7600000000000002,0.03632903557924128)
(2.7800000000000002,0.035020387520748666)
(2.8000000000000003,0.03375029692276848)
(2.82,0.03251792362198753)
(2.84,0.031322436886433935)
(2.86,0.030163015552011542)
(2.88,0.02903884815162749)
(2.9,0.02794913303688614)
(2.92,0.026893078492446775)
(2.94,0.025869902843047358)
(2.96,0.02487883455325567)
(2.98,0.023919112320016044)
(3.0,0.022989985157997238)
(3.02,0.022090712477889803)
(3.04,0.021220564157615272)
(3.06,0.020378820606618307)
(3.08,0.019564772823240234)
(3.1,0.018777722445303503)
(3.12,0.01801698179396042)
(3.14,0.017281873910916932)
(3.16,0.01657173258910829)
(3.18,0.01588590239691458)
(3.2,0.015223738696049595)
(3.22,0.014584607653192048)
(3.24,0.013967886245458156)
(3.2600000000000002,0.013372962259873288)
(3.2800000000000002,0.012799234286898484)
(3.3000000000000003,0.012246111708169595)
(3.3200000000000003,0.011713014678522869)
(3.34,0.011199374102494592)
(3.36,0.010704631605319908)
(3.38,0.010228239498667122)
(3.4,0.00976966074113339)
(3.42,0.009328368893707478)
(3.44,0.008903848070275729)
(3.46,0.008495592883336126)
(3.48,0.008103108385056231)
(3.5,0.0077259100037739385)
(3.52,0.007363523476127085)
(3.54,0.0070154847749124135)
(3.56,0.0066813400328285385)
(3.58,0.006360645462239508)
(3.6,0.006052967271102635)
(3.62,0.005757881575196406)
(3.64,0.005474974306785057)
(3.66,0.005203841119883124)
(3.68,0.004944087292232999)
(3.7,0.004695327624154079)
(3.72,0.004457186334401674)
(3.74,0.004229296953182476)
(3.7600000000000002,0.004011302212444347)
(3.7800000000000002,0.0038028539336194232)
(3.8000000000000003,0.0036036129129249305)
(3.8200000000000003,0.0034132488043685334)
(3.84,0.0032314400006254176)
(3.86,0.0030578735118695476)
(3.88,0.0028922448427514246)
(3.9,0.0027342578676173446)
(3.92,0.002583624704116956)
(3.94,0.002440065585337283)
(3.96,0.0023033087305833343)
(3.98,0.00217309021495052)
(4.0,0.0020491538377697452)
};
\addlegendentry{$B=50$}
\addplot[plotblue,dashdotted,thick] coordinates {
(0.0,1.0421888502696464)
(0.02,1.0268106948454365)
(0.04,1.011565588833336)
(0.06,0.9964539616275431)
(0.08,0.9814762177521237)
(0.1,0.9666327367457896)
(0.12,0.9519238730583074)
(0.14,0.9373499559587632)
(0.16,0.9229112894556093)
(0.18,0.9086081522286649)
(0.2,0.8944407975730222)
(0.22,0.8804094533548485)
(0.24,0.8665143219792942)
(0.26,0.8527555803702244)
(0.28,0.839133379962034)
(0.3,0.825647846703426)
(0.32,0.8122990810730872)
(0.34,0.7990871581073945)
(0.36,0.7860121274399231)
(0.38,0.7730740133528266)
(0.4,0.7602728148399909)
(0.42,0.7476085056820525)
(0.44,0.7350810345328682)
(0.46,0.7226903250176968)
(0.48,0.7104362758428793)
(0.5,0.6983187609168569)
(0.52,0.6863376294824636)
(0.54,0.6744927062605147)
(0.56,0.6627837916042817)
(0.58,0.6512106616650344)
(0.6,0.6397730685682544)
(0.62,0.6284707406005943)
(0.64,0.6173033824072164)
(0.66,0.6062706751995477)
(0.68,0.5953722769731357)
(0.7000000000000001,0.5846078227354955)
(0.72,0.5739769247437913)
(0.74,0.5634791727520886)
(0.76,0.5531141342680073)
(0.78,0.5428813548186702)
(0.8,0.532780358225594)
(0.8200000000000001,0.5228106468883553)
(0.84,0.512971702076904)
(0.86,0.5032629842321358)
(0.88,0.4936839332747028)
(0.9,0.4842339689215733)
(0.92,0.4749124910103267)
(0.9400000000000001,0.4657188798308391)
(0.96,0.4566524964640921)
(0.98,0.4477126831278801)
(1.0,0.4388987635292216)
(1.02,0.430210043223066)
(1.04,0.4216458099771802)
(1.06,0.4132053341429054)
(1.08,0.40488786903143653)
(1.1,0.3966926512954227)
(1.12,0.38861890131571597)
(1.1400000000000001,0.3806658235927329)
(1.16,0.37283260714241373)
(1.18,0.3651184258963492)
(1.2,0.35752243910582016)
(1.22,0.3500437917495492)
(1.24,0.34268161494475397)
(1.26,0.335435026361294)
(1.28,0.32830313063868427)
(1.3,0.32128501980555435)
(1.32,0.31437977370138026)
(1.34,0.30758646040019766)
(1.36,0.3009041366359062)
(1.3800000000000001,0.294331848229137)
(1.4000000000000001,0.28786863051505596)
(1.42,0.281513508772179)
(1.44,0.2752654986515923)
(1.46,0.2691236066066412)
(1.48,0.26308683032251373)
(1.5,0.2571541591457309)
(1.52,0.25132457451293444)
(1.54,0.24559705037910248)
(1.56,0.23997055364465356)
(1.58,0.23444404458126542)
(1.6,0.22901647725622087)
(1.62,0.22368679995488128)
(1.6400000000000001,0.2184539556013055)
(1.6600000000000001,0.2133168821763603)
(1.68,0.2082745131336229)
(1.7,0.20332577781230168)
(1.72,0.19846960184737136)
(1.74,0.19370490757644232)
(1.76,0.18903061444331118)
(1.78,0.18444563939781625)
(1.8,0.1799488972919719)
(1.82,0.17553930127201148)
(1.84,0.1712157631663168)
(1.86,0.1669771938688581)
(1.8800000000000001,0.16282250371808352)
(1.9000000000000001,0.1587506028711125)
(1.92,0.15476040167286903)
(1.94,0.15085081102022355)
(1.96,0.1470207427208381)
(1.98,0.14326910984658014)
(2.0,0.1395948270813947)
(2.02,0.13599681106345965)
(2.04,0.13247398072146646)
(2.06,0.12902525760504682)
(2.08,0.1256495662089207)
(2.1,0.12234583429099789)
(2.12,0.11911299318406349)
(2.14,0.11594997810105727)
(2.16,0.11285572843386135)
(2.18,0.10982918804541009)
(2.2,0.10686930555514904)
(2.22,0.10397503461771519)
(2.24,0.10114533419468848)
(2.2600000000000002,0.09837916881960086)
(2.2800000000000002,0.09567550885574855)
(2.3000000000000003,0.09303333074709436)
(2.32,0.09045161726217055)
(2.34,0.08792935773067262)
(2.36,0.08546554827305038)
(2.38,0.08305919202290195)
(2.4,0.08070929934209373)
(2.42,0.07841488802873066)
(2.44,0.07617498351785545)
(2.46,0.0739886190749667)
(2.48,0.07185483598226908)
(2.5,0.06977268371764608)
(2.52,0.06774122012655598)
(2.54,0.06575951158656014)
(2.56,0.06382663316485676)
(2.58,0.06194166876850374)
(2.6,0.06010371128763273)
(2.62,0.058311862731559146)
(2.64,0.05656523435785632)
(2.66,0.05486294679445048)
(2.68,0.053204130154761824)
(2.7,0.051587924146014756)
(2.72,0.05001347817067153)
(2.74,0.048479951421207076)
(2.7600000000000002,0.046986512968057705)
(2.7800000000000002,0.045532341841144526)
(2.8000000000000003,0.044116627104692246)
(2.82,0.04273856792572844)
(2.84,0.041397373636130615)
(2.86,0.04009226378845316)
(2.88,0.038822468205512)
(2.9,0.03758722702391164)
(2.92,0.03638579073156813)
(2.94,0.03521742019931492)
(2.96,0.03408138670673661)
(2.98,0.03297697196229694)
(3.0,0.03190346811784618)
(3.02,0.03086017777771162)
(3.04,0.029846414002421405)
(3.06,0.028861500307079308)
(3.08,0.027904770654740587)
(3.1,0.026975569444642276)
(3.12,0.026073251495587636)
(3.14,0.025197182024577918)
(3.16,0.02434673662069774)
(3.18,0.023521301214501782)
(3.2,0.0227202720429991)
(3.22,0.021943055610285513)
(3.24,0.021189068644056022)
(3.2600000000000002,0.020457738048035173)
(3.2800000000000002,0.019748500850454685)
(3.3000000000000003,0.019060804148826146)
(3.3200000000000003,0.0183941050509314)
(3.34,0.017747870612311534)
(3.36,0.0171215777703239)
(3.38,0.0165147132749107)
(3.4,0.015926773616166005)
(3.42,0.015357264948884194)
(3.44,0.014805703014124533)
(3.46,0.014271613058050683)
(3.48,0.013754529747988338)
(3.5,0.013253997086026023)
(3.52,0.012769568320102275)
(3.54,0.012300805852768526)
(3.56,0.011847281147796556)
(3.58,0.011408574634676254)
(3.6,0.010984275611120472)
(3.62,0.01057398214375683)
(3.64,0.010177300967020703)
(3.66,0.009793847380486057)
(3.68,0.009423245144613622)
(3.7,0.009065126375126287)
(3.72,0.008719131436051134)
(3.74,0.00838490883157962)
(3.7600000000000002,0.00806211509682162)
(3.7800000000000002,0.007750414687576444)
(3.8000000000000003,0.007449479869164969)
(3.8200000000000003,0.007158990604537519)
(3.84,0.006878634441595927)
(3.86,0.006608106399968073)
(3.88,0.006347108857208041)
(3.9,0.0060953514346381)
(3.92,0.005852550882793041)
(3.94,0.005618430966601005)
(3.96,0.005392722350431763)
(3.98,0.005175162483045589)
(4.0,0.004965495482475857)
};
\addlegendentry{$B=202$}
\addplot[black,dashed,thick] coordinates {
(0.0,1.0581997001281693)
(0.02,1.042229852778216)
(0.04,1.0264082611260834)
(0.06,1.0107351480536335)
(0.08,0.9952107107497523)
(0.1,0.9798351206654498)
(0.12,0.9646085234806515)
(0.14,0.9495310390833878)
(0.16,0.934602761561003)
(0.18,0.9198237592034157)
(0.2,0.9051940745186915)
(0.22,0.8907137242604537)
(0.24,0.8763826994674826)
(0.26,0.8622009655154118)
(0.28,0.8481684621801789)
(0.3,0.8342851037135219)
(0.32,0.8205507789303916)
(0.34,0.8069653513079441)
(0.36,0.7935286590963359)
(0.38,0.7802405154411425)
(0.4,0.7671007085171095)
(0.42,0.7541090016734002)
(0.44,0.7412651335901005)
(0.46,0.7285688184457456)
(0.48,0.7160197460959753)
(0.5,0.7036175822628906)
(0.52,0.6913619687352076)
(0.54,0.679252523578875)
(0.56,0.6672888413580956)
(0.58,0.6554704933664842)
(0.6,0.6437970278683464)
(0.62,0.6322679703495088)
(0.64,0.6208828237781202)
(0.66,0.6096410688745986)
(0.68,0.5985421643908393)
(0.7000000000000001,0.5875855473984463)
(0.72,0.5767706335857892)
(0.74,0.566096817563398)
(0.76,0.5555634731778575)
(0.78,0.5451699538337166)
(0.8,0.5349155928230638)
(0.8200000000000001,0.5247997036629616)
(0.84,0.5148215804398966)
(0.86,0.5049804981615512)
(0.88,0.4952757131151915)
(0.9,0.4857064632326444)
(0.92,0.4762719684615665)
(0.9400000000000001,0.46697143114282835)
(0.96,0.4578040363931489)
(0.98,0.4487689524939247)
(1.0,0.4398653312844752)
(1.02,0.43109230856074787)
(1.04,0.42244900447820066)
(1.06,0.4139345239592562)
(1.08,0.4055479571046959)
(1.1,0.39728837960887087)
(1.12,0.3891548531781669)
(1.1400000000000001,0.38114642595284287)
(1.16,0.37326213293170574)
(1.18,0.36550099639925615)
(1.2,0.35786202635522085)
(1.22,0.3503442209462261)
(1.24,0.3429465668988041)
(1.26,0.3356680399544149)
(1.28,0.3285076053050061)
(1.3,0.3214642180299115)
(1.32,0.314536823533162)
(1.34,0.30772435798108566)
(1.36,0.3010257487399897)
(1.3800000000000001,0.2944399148136627)
(1.4000000000000001,0.2879657672802078)
(1.42,0.28160220972830313)
(1.44,0.27534813869232455)
(1.46,0.2692024440860595)
(1.48,0.2631640096351913)
(1.5,0.25723171330753314)
(1.52,0.25140442774158206)
(1.54,0.24568102067268396)
(1.56,0.2400603553564037)
(1.58,0.23454129098947665)
(1.6,0.22912268312757306)
(1.62,0.22380338409970676)
(1.6400000000000001,0.21858224341956645)
(1.6600000000000001,0.21345810819268385)
(1.68,0.20842982352015282)
(1.7,0.20349623289800972)
(1.72,0.19865617861243506)
(1.74,0.19390850213034924)
(1.76,0.18925204448560645)
(1.78,0.18468564666008555)
(1.8,0.18020814995971607)
(1.82,0.1758183963857312)
(1.84,0.17151522900005722)
(1.86,0.16729749228545202)
(1.8800000000000001,0.1631640325000946)
(1.9000000000000001,0.15911369802603692)
(1.92,0.15514533971201555)
(1.94,0.15125781121003462)
(1.96,0.14744996930580206)
(1.98,0.1437206742428652)
(2.0,0.140068790040307)
(2.02,0.1364931848038462)
(2.04,0.13299273103045725)
(2.06,0.12956630590613)
(2.08,0.12621279159686927)
(2.1,0.12293107553289086)
(2.12,0.11972005068570551)
(2.14,0.11657861583834543)
(2.16,0.11350567584844125)
(2.18,0.11050014190409896)
(2.2,0.10756093177278434)
(2.22,0.10468697004276206)
(2.24,0.10187718835748587)
(2.2600000000000002,0.09913052564264714)
(2.2800000000000002,0.09644592832580018)
(2.3000000000000003,0.09382235054885055)
(2.32,0.09125875437326458)
(2.34,0.08875410997761066)
(2.36,0.08630739584822718)
(2.38,0.08391759896225692)
(2.4,0.08158371496351577)
(2.42,0.0793047483310232)
(2.44,0.07707971254033905)
(2.46,0.07490763021759014)
(2.48,0.07278753328642282)
(2.5,0.070718463107683)
(2.52,0.06869947061196865)
(2.54,0.06672961642534696)
(2.56,0.06480797098776449)
(2.58,0.06293361466470081)
(2.6,0.061105637851901866)
(2.62,0.05932314107325914)
(2.64,0.057585235071969956)
(2.66,0.055891040895000764)
(2.68,0.05423968997103275)
(2.7,0.05263032418177643)
(2.72,0.05106209592690697)
(2.74,0.04953416818270489)
(2.7600000000000002,0.04804571455444948)
(2.7800000000000002,0.046595919322505175)
(2.8000000000000003,0.04518397748262267)
(2.82,0.04380909478004937)
(2.84,0.042470487737876685)
(2.86,0.04116738367969013)
(2.88,0.03989902074653499)
(2.9,0.03866464790828851)
(2.92,0.03746352496974063)
(2.94,0.036294922571332836)
(2.96,0.03515812218458977)
(2.98,0.03405241610273722)
(3.0,0.03297710742605056)
(3.02,0.03193151004263487)
(3.04,0.030914948604391305)
(3.06,0.029926758498314596)
(3.08,0.028966285813476732)
(3.1,0.028032887303571237)
(3.12,0.027125930345231718)
(3.14,0.02624479289225052)
(3.16,0.02538886342594897)
(3.18,0.02455754090148862)
(3.2,0.023750234690642177)
(3.22,0.02296636452086385)
(3.24,0.02220536041092632)
(3.2600000000000002,0.021466662603162073)
(3.2800000000000002,0.020749721492601497)
(3.3000000000000003,0.020053997552803394)
(3.3200000000000003,0.019378961258937514)
(3.34,0.018724093007798467)
(3.36,0.018088883035304332)
(3.38,0.017472831331118415)
(3.4,0.016875447550988375)
(3.42,0.016296250926651823)
(3.44,0.015734770173440434)
(3.46,0.015190543395736625)
(3.48,0.014663117990506033)
(3.5,0.014152050548748617)
(3.52,0.01365690675529594)
(3.54,0.013177261286901207)
(3.56,0.012712697708540303)
(3.58,0.012262808368606106)
(3.6,0.011827194292376693)
(3.62,0.01140546507441139)
(3.64,0.010997238769723777)
(3.66,0.01060214178397058)
(3.68,0.010219808762502402)
(3.7,0.009849882478744746)
(3.72,0.009492013721654698)
(3.74,0.009145861182567615)
(3.7600000000000002,0.008811091341415027)
(3.7800000000000002,0.008487378352518055)
(3.8000000000000003,0.008174403929865227)
(3.8200000000000003,0.007871857232075848)
(3.84,0.007579434747184182)
(3.86,0.007296840177222405)
(3.88,0.00702378432258346)
(3.9,0.00675998496665432)
(3.92,0.006505166760122255)
(3.94,0.006259061105847037)
(3.96,0.006021406043437608)
(3.98,0.00579194613460219)
(4.0,0.005570432348429227)
};
\addlegendentry{$B=802$}
\addplot[black,thick] coordinates {
(0.0,1.0638460810704873)
(0.02,1.047262526296721)
(0.04,1.0308451823233675)
(0.06,1.0145940102003497)
(0.08,0.9985089450311537)
(0.1,0.9825898960032391)
(0.12,0.9668367464305715)
(0.14,0.9512493538082594)
(0.16,0.9358275498792394)
(0.18,0.9205711407129649)
(0.2,0.9054799067960364)
(0.22,0.8905536031346997)
(0.24,0.8757919593691342)
(0.26,0.8611946798994463)
(0.28,0.8467614440232595)
(0.3,0.8324919060848073)
(0.32,0.8183856956354041)
(0.34,0.8044424176051739)
(0.36,0.790661652485903)
(0.38,0.7770429565248762)
(0.4,0.7635858619295474)
(0.42,0.7502898770828857)
(0.44,0.7371544867692358)
(0.46,0.7241791524105128)
(0.48,0.7113633123125597)
(0.5,0.6987063819214717)
(0.52,0.6862077540896981)
(0.54,0.6738667993517178)
(0.56,0.661682866209079)
(0.58,0.6496552814245906)
(0.6,0.637783350325441)
(0.62,0.6260663571150201)
(0.64,0.6145035651932079)
(0.66,0.6030942174848963)
(0.68,0.591837536776492)
(0.7000000000000001,0.5807327260601618)
(0.72,0.5697789688855573)
(0.74,0.5589754297187666)
(0.76,0.5483212543082274)
(0.78,0.5378155700573358)
(0.8,0.5274574864034828)
(0.8200000000000001,0.5172460952032397)
(0.84,0.5071804711234207)
(0.86,0.4972596720377401)
(0.88,0.48748273942878256)
(0.9,0.47784869879500086)
(0.92,0.4683565600624563)
(0.9400000000000001,0.45900531800101035)
(0.96,0.44979395264468147)
(0.98,0.44072142971586986)
(1.0,0.43178670105316586)
(1.02,0.4229887050424422)
(1.04,0.41432636705093934)
(1.06,0.4057985998640537)
(1.08,0.39740430412453004)
(1.1,0.3891423687737695)
(1.12,0.3810116714949604)
(1.1400000000000001,0.3730110791577397)
(1.16,0.3651394482640968)
(1.18,0.3573956253952304)
(1.2,0.34977844765907534)
(1.22,0.34228674313820784)
(1.24,0.3349193313378547)
(1.26,0.32767502363372303)
(1.28,0.3205526237193745)
(1.3,0.3135509280528693)
(1.32,0.3066687263024103)
(1.34,0.2999048017907206)
(1.36,0.2932579319378879)
(1.3800000000000001,0.28672688870242113)
(1.4000000000000001,0.28031043902025776)
(1.42,0.2740073452414755)
(1.44,0.26781636556445687)
(1.46,0.26173625446726856)
(1.48,0.2557657631360158)
(1.5,0.24990363988993664)
(1.52,0.2441486306030168)
(1.54,0.23849947912189104)
(1.56,0.2329549276798256)
(1.58,0.22751371730656317)
(1.6,0.22217458823383016)
(1.62,0.2169362802962997)
(1.6400000000000001,0.21179753332782503)
(1.6600000000000001,0.20675708755274938)
(1.68,0.20181368397211297)
(1.7,0.19696606474458261)
(1.72,0.19221297356193573)
(1.74,0.18755315601892986)
(1.76,0.18298535997741247)
(1.78,0.17850833592451193)
(1.8,0.17412083732477227)
(1.82,0.16982162096609132)
(1.84,0.1656094472993383)
(1.86,0.1614830807715223)
(1.8800000000000001,0.15744129015239486)
(1.9000000000000001,0.15348284885438823)
(1.92,0.14960653524576836)
(1.94,0.14581113295692336)
(1.96,0.1420954311796896)
(1.98,0.1384582249596314)
(2.0,0.13489831548120734)
(2.02,0.13141451034574264)
(2.04,0.1280056238421538)
(2.06,0.12467047721036555)
(2.08,0.12140789889737033)
(2.1,0.11821672480589139)
(2.12,0.11509579853560381)
(2.14,0.11204397161689644)
(2.16,0.10906010373713855)
(2.18,0.10614306295943765)
(2.2,0.10329172593388439)
(2.22,0.10050497810126231)
(2.24,0.09778171388924095)
(2.2600000000000002,0.09512083690104428)
(2.2800000000000002,0.09252126009661457)
(2.3000000000000003,0.08998190596628505)
(2.32,0.08750170669698729)
(2.34,0.08507960433101726)
(2.36,0.08271455091739983)
(2.38,0.08040550865588303)
(2.4,0.07815145003361243)
(2.42,0.07595135795452998)
(2.44,0.0738042258615533)
(2.46,0.07170905785158925)
(2.48,0.06966486878345123)
(2.5,0.06767068437873869)
(2.52,0.06572554131575681)
(2.54,0.06382848731654525)
(2.56,0.06197858122710079)
(2.58,0.060174893090871)
(2.6,0.05841650421560892)
(2.62,0.05670250723367645)
(2.64,0.05503200615588982)
(2.66,0.05340411641900314)
(2.68,0.05181796492692963)
(2.7,0.05027269008580066)
(2.72,0.048767441832970077)
(2.74,0.047301381660067754)
(2.7600000000000002,0.04587368263021359)
(2.7800000000000002,0.04448352938950448)
(2.8000000000000003,0.04313011817288433)
(2.82,0.041812656804518074)
(2.84,0.04053036469278251)
(2.86,0.039282472819996306)
(2.88,0.03806822372700731)
(2.9,0.036886871492760716)
(2.92,0.035737681708971444)
(2.94,0.03461993145002303)
(2.96,0.033532909238220415)
(2.98,0.032475915004521114)
(3.0,0.03144826004487157)
(3.02,0.030449266972276748)
(3.04,0.029478269664728447)
(3.06,0.02853461320912287)
(3.08,0.02761765384129184)
(3.1,0.026726758882279468)
(3.12,0.025861306670988776)
(3.14,0.02502068649332746)
(3.16,0.024204298507980358)
(3.18,0.023411553668933605)
(3.2,0.022641873644879153)
(3.22,0.021894690735623386)
(3.24,0.02116944778562578)
(3.2600000000000002,0.020465598094790892)
(3.2800000000000002,0.019782605326636706)
(3.3000000000000003,0.019119943413963003)
(3.3200000000000003,0.01847709646213803)
(3.34,0.01785355865012497)
(3.36,0.01724883412936657)
(3.38,0.016662436920643807)
(3.4,0.016093890809026415)
(3.42,0.015542729237026076)
(3.44,0.0150084951960684)
(3.46,0.014490741116392146)
(3.48,0.013989028755485983)
(3.5,0.013502929085169417)
(3.52,0.013032022177425346)
(3.54,0.01257589708908529)
(3.56,0.012134151745471732)
(3.58,0.01170639282309619)
(3.6,0.01129223563151161)
(3.62,0.010891303994413893)
(3.64,0.010503230130088475)
(3.66,0.01012765453129165)
(3.68,0.009764225844658206)
(3.7,0.009412600749720916)
(3.72,0.009072443837629477)
(3.74,0.008743427489650337)
(3.7600000000000002,0.008425231755530005)
(3.7800000000000002,0.008117544231798848)
(3.8000000000000003,0.007820059940093865)
(3.8200000000000003,0.007532481205573908)
(3.84,0.007254517535499166)
(3.86,0.006985885498046006)
(3.88,0.006726308601423542)
(3.9,0.006475517173359236)
(3.92,0.00623324824101427)
(3.94,0.0059992454113927)
(3.96,0.00577325875230061)
(3.98,0.005555044673914058)
(4.0,0.005344365811008554)
};
\addlegendentry{Limit $F_{0.6}(h)$}
\end{axis}
\end{tikzpicture}
\end{minipage}
\caption{Scaled deficit $\sqrt B\,\eta_{(K,K)}^\star(\bmu)$ of \cref{alg:fixed} with equal odd caps $K=B/2$ for $\bmu=(0.6+h/(2\sqrt B),\,0.6-h/(2\sqrt B))$ at $B=50,202,802$. The solid curve is the limit $F_{0.6}(h)$ of \cref{thm:cost}.}
\label{fig:local}
\end{figure}
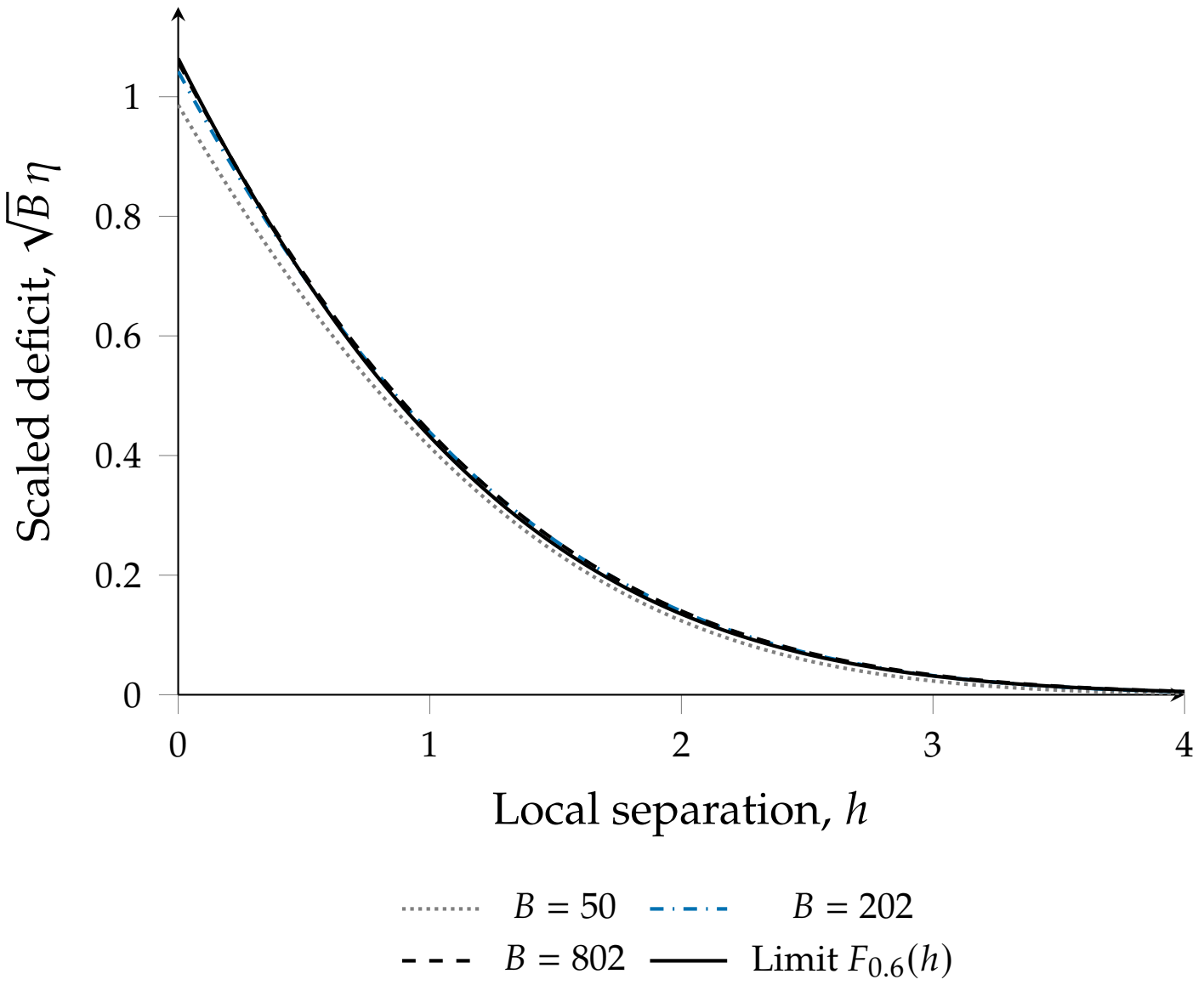

\Cref{fig:local} compares the scaled deficit $\sqrt B\,\eta_{(K,K)}^\star(\bmu)$ of \cref{alg:fixed} with equal odd caps $K=B/2$ against the limit $F_{0.6}(h)$, for two questions with absolute means $0.6\pm h/(2\sqrt B)$. On the grid $h=0,0.02,\ldots,4$, the largest absolute gap between the finite-budget curve and $F_{0.6}(h)$ is $0.078$ at $B=50$, $0.022$ at $B=202$ and $0.008$ at $B=802$. The local limit is already accurate at moderate budgets.

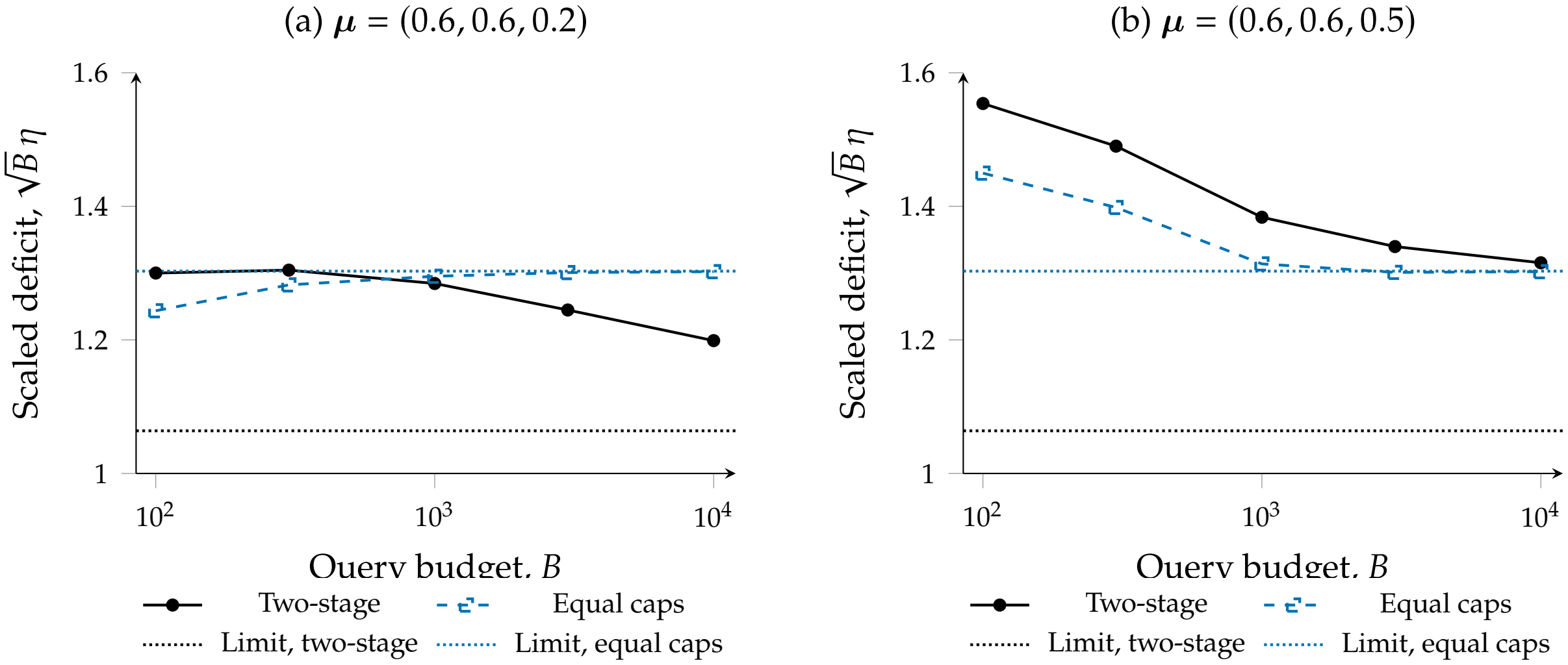
\begin{figure}[!htbp]
\centering
\begin{minipage}[t]{0.49\textwidth}
\centering
\begin{tikzpicture}
\begin{axis}[
  width=0.95\linewidth, height=0.70\linewidth,
  font=\small, tick label style={font=\scriptsize},
  label style={font=\small}, title style={font=\small},
  axis lines=left, tick align=outside,
  legend style={font=\scriptsize, draw=none,
    at={(0.5,-0.26)}, anchor=north, column sep=3pt},
  legend columns=2,
  title={(a) $\bmu=(0.6,0.6,0.2)$},
  xlabel={Query budget, $B$},
  ylabel={Scaled deficit, $\sqrt{B}\,\eta$},
  xmode=log, log basis x=10,
  xmin=85, xmax=12000, ymin=1.0, ymax=1.6,
  xtick={100,1000,10000}, xticklabels={$10^2$,$10^3$,$10^4$},
  ytick={1.0,1.2,1.4,1.6}
]
\addplot[black,thick,mark=*,mark size=1.5pt] coordinates {
(100,1.300088624579305)
(300,1.3044697327809005)
(1000,1.2844564049825866)
(3000,1.244757465769539)
(10000,1.198907043901177)
};
\addlegendentry{Two-stage}
\addplot[plotblue,dashed,thick,mark=square,mark size=1.8pt] coordinates {
(100,1.2436060830366902)
(300,1.2823853890339052)
(1000,1.2952807513654119)
(3000,1.3007944589526916)
(10000,1.302164150627494)
};
\addlegendentry{Equal caps}
\addplot[black,densely dotted,thick] coordinates {(85,1.0638460810704873) (12000,1.0638460810704873)};
\addlegendentry{Limit, two-stage}
\addplot[plotblue,densely dotted,thick] coordinates {(85,1.30294003174112) (12000,1.30294003174112)};
\addlegendentry{Limit, equal caps}
\end{axis}
\end{tikzpicture}
\end{minipage}
\hfill
\begin{minipage}[t]{0.49\textwidth}
\centering
\begin{tikzpicture}
\begin{axis}[
  width=0.95\linewidth, height=0.70\linewidth,
  font=\small, tick label style={font=\scriptsize},
  label style={font=\small}, title style={font=\small},
  axis lines=left, tick align=outside,
  legend style={font=\scriptsize, draw=none,
    at={(0.5,-0.26)}, anchor=north, column sep=3pt},
  legend columns=2,
  title={(b) $\bmu=(0.6,0.6,0.5)$},
  xlabel={Query budget, $B$},
  ylabel={Scaled deficit, $\sqrt{B}\,\eta$},
  xmode=log, log basis x=10,
  xmin=85, xmax=12000, ymin=1.0, ymax=1.6,
  xtick={100,1000,10000}, xticklabels={$10^2$,$10^3$,$10^4$},
  ytick={1.0,1.2,1.4,1.6}
]
\addplot[black,thick,mark=*,mark size=1.5pt] coordinates {
(100,1.5539460706687236)
(300,1.4900849390350313)
(1000,1.383644970954421)
(3000,1.339733084954896)
(10000,1.315472073439655)
};
\addlegendentry{Two-stage}
\addplot[plotblue,dashed,thick,mark=square,mark size=1.8pt] coordinates {
(100,1.4496735746854283)
(300,1.398264007043744)
(1000,1.3137987641280136)
(3000,1.3010824094099078)
(10000,1.3021641516849258)
};
\addlegendentry{Equal caps}
\addplot[black,densely dotted,thick] coordinates {(85,1.0638460810704873) (12000,1.0638460810704873)};
\addlegendentry{Limit, two-stage}
\addplot[plotblue,densely dotted,thick] coordinates {(85,1.30294003174112) (12000,1.30294003174112)};
\addlegendentry{Limit, equal caps}
\end{axis}
\end{tikzpicture}
\end{minipage}
\caption{Scaled deficit $\sqrt B\,\eta$ of the two-stage rule (\cref{tab:budget}) and of equal odd caps, both based on the fixed-cap rule in \cref{alg:fixed}, at $B=100,300,1000,3000,10\,000$. Lines join the evaluated budgets, and horizontal dotted lines mark the limits $F_{0.6}(0)$ for the two-stage rule and $\sqrt{3/2}\,F_{0.6}(0)$ for equal caps. (a) Well-separated third question, $\bmu=(0.6,0.6,0.2)$. (b) Closer third question, $\bmu=(0.6,0.6,0.5)$. At these budgets the first stage takes $3,5,9,17,33$ responses per question, while equal caps use the largest odd $K$ with $3K\leq B$.}
\label{fig:allocation-cost}
\end{figure}

\Cref{fig:allocation-cost} compares the two-stage rule against equal odd caps for three questions, two of which tie at absolute mean $0.6$. By \cref{thm:cost} and \eqref{eq:balanced-limit}, the limiting scaled deficits are $F_{0.6}(0)=1.064$ for the two-stage rule and $\sqrt{3/2}\,F_{0.6}(0)=1.303$ for equal caps. When the third question is well separated, $\bmu=(0.6,0.6,0.2)$, the two-stage rule lags slightly behind equal caps at $B=100$ and $300$, overtakes them by $B=1000$, and thereafter allocates most queries to the leading pair. At $B=10\,000$, the first stage uses $99$ queries ($33$ per question), gives expected second-stage caps of about $(4248.7,4248.6,1403.7)$, and reaches a scaled deficit of $1.199$, compared with $1.302$ for equal caps. When the third question is closer, $\bmu=(0.6,0.6,0.5)$, the gap $0.1$ is still smaller than $\lambda_B\approx0.26$ at $B=10\,000$. The allocation stays nearly equal, and the two-stage rule has a slightly larger scaled deficit of $1.315$, reflecting the cost of learning the allocation. Convergence to $F_{0.6}(0)$ is correspondingly slow because $\lambda_B$ shrinks at rate $(\log\log B)^{1/2}B^{-1/4}$ and $L_B\lambda_B^2=\log\log B$ grows only doubly logarithmically.

\FloatBarrier
\section{Discussion}\label{sec:discussion}

Several questions remain open within this exact-dominance framework. Optimal allocation at a fixed finite budget remains unknown: as \cref{sec:numerics} illustrates, the two-stage rule can lag behind equal caps at moderate budgets, and the largest gain attainable at $B=2n+1$ has not yet been determined. When $n$ grows with $B$, it remains open whether the $\sqrt{\log(2n)}$ gap between the lower and upper bounds in \eqref{eq:budget-minimax} can be closed. Sharp local constants when three or more questions nearly tie for the largest absolute mean and the existence of uniformly best rules under general even or mixed caps are also open.

Other directions involve modifying the dominance requirement or incorporating prior information. Restricting dominance to deterministic outcomes $\btheta$ with $\bmu^\top\btheta>0$ enlarges the class of dominating procedures and allows departures from the common-factor form (\cref{app:outcome-class}). Similarly, knowing a positive lower bound on $\bmu^\top\btheta/n$ allows improvement directions beyond a common multiple, as in the transductive analysis of \citet{BalsubramaniFreund2015Transduction}. Allowing a fixed slack in the risk comparison would also soften the boundary constraints studied here.

Finally, the composition of the question collection and more general query protocols suggest further extensions. If the baseline is known to beat chance on average within each of several subcollections, each can use its own amplification factor. Identifying such subcollections before querying is a separate statistical question. Extending the analysis to questions with more than two answers, or to sequential prompting in which earlier answers enter later prompts and create dependence across queries, would require new characterizations of dominance.

\bibliographystyle{plainnat}
\bibliography{references}

@article{Liu2026,
  author  = {Liu, Yi},
  title   = {When can voting help, hurt, or change course? {E}xact structure of binary test-time aggregation},
  journal = {arXiv:2605.05592},
  year    = {2026}
}

@inproceedings{WangEtAl2023,
  author    = {Wang, Xuezhi and Wei, Jason and Schuurmans, Dale and Le, Quoc V. and Chi, Ed H. and Narang, Sharan and Chowdhery, Aakanksha and Zhou, Denny},
  title     = {Self-consistency improves chain of thought reasoning in language models},
  booktitle = {International Conference on Learning Representations},
  year      = {2023}
}

@article{BrownEtAl2024,
  author  = {Brown, Bradley and Juravsky, Jordan and Ehrlich, Ryan and Clark, Ronald and Le, Quoc V. and R{\'e}, Christopher and Mirhoseini, Azalia},
  title   = {Large language monkeys: Scaling inference compute with repeated sampling},
  journal = {arXiv:2407.21787},
  year    = {2024}
}

@inproceedings{SnellEtAl2025,
  author    = {Snell, Charlie and Lee, Jaehoon and Xu, Kelvin and Kumar, Aviral},
  title     = {Scaling {LLM} test-time compute optimally can be more effective than scaling parameters for reasoning},
  booktitle = {International Conference on Learning Representations},
  year      = {2025}
}

@book{Condorcet1785,
  author    = {{Marquis de Condorcet}},
  title     = {Essai sur l'application de l'analyse {\`a} la probabilit{\'e} des d{\'e}cisions rendues {\`a} la pluralit{\'e} des voix},
  publisher = {Imprimerie Royale},
  address   = {Paris},
  year      = {1785}
}

@inproceedings{ChenEtAl2024,
  author    = {Chen, Lingjiao and Davis, Jared Quincy and Hanin, Boris and Bailis, Peter and Stoica, Ion and Zaharia, Matei and Zou, James},
  title     = {Are more {LLM} calls all you need? {T}owards the scaling properties of compound {AI} systems},
  booktitle = {Advances in Neural Information Processing Systems},
  volume    = {37},
  year      = {2024}
}

@article{GrofmanOwenFeld1983,
  author  = {Grofman, Bernard and Owen, Guillermo and Feld, Scott L.},
  title   = {Thirteen theorems in search of the truth},
  journal = {Theory and Decision},
  volume  = {15},
  number  = {3},
  pages   = {261--278},
  year    = {1983}
}

@article{DawidSkene1979,
  author  = {Dawid, A. P. and Skene, A. M.},
  title   = {Maximum likelihood estimation of observer error-rates using the {EM} algorithm},
  journal = {Journal of the Royal Statistical Society: Series C (Applied Statistics)},
  volume  = {28},
  number  = {1},
  pages   = {20--28},
  year    = {1979}
}

@article{ParisiEtAl2014,
  author  = {Parisi, Fabio and Strino, Francesco and Nadler, Boaz and Kluger, Yuval},
  title   = {Ranking and combining multiple predictors without labeled data},
  journal = {Proceedings of the National Academy of Sciences},
  volume  = {111},
  number  = {4},
  pages   = {1253--1258},
  year    = {2014}
}

@inproceedings{AggarwalEtAl2023,
  author    = {Aggarwal, Pranjal and Madaan, Aman and Yang, Yiming and {Mausam}},
  title     = {Let's sample step by step: Adaptive-consistency for efficient reasoning and coding with {LLMs}},
  booktitle = {Proceedings of the 2023 Conference on Empirical Methods in Natural Language Processing},
  pages     = {12375--12396},
  year      = {2023},
  doi       = {10.18653/v1/2023.emnlp-main.761}
}

@inproceedings{BalsubramaniFreund2015Aggregation,
  author    = {Balsubramani, Akshay and Freund, Yoav},
  title     = {Optimally combining classifiers using unlabeled data},
  booktitle = {Proceedings of the 28th Conference on Learning Theory},
  editor    = {Gr{\"u}nwald, Peter and Hazan, Elad and Kale, Satyen},
  series    = {Proceedings of Machine Learning Research},
  volume    = {40},
  pages     = {211--225},
  publisher = {PMLR},
  year      = {2015}
}

@article{BalsubramaniFreund2015Transduction,
  author  = {Balsubramani, Akshay and Freund, Yoav},
  title   = {{PAC-Bayes} with minimax for confidence-rated transduction},
  journal = {arXiv:1501.03838},
  year    = {2015}
}

@article{GoyalSigman2012,
  author  = {Goyal, Vineet and Sigman, Karl},
  title   = {On simulating a class of {Bernstein} polynomials},
  journal = {ACM Transactions on Modeling and Computer Simulation},
  volume  = {22},
  number  = {2},
  pages   = {12:1--12:5},
  year    = {2012},
  doi     = {10.1145/2133390.2133396}
}

@article{Hoeffding1984,
  author  = {Hoeffding, Wassily},
  title   = {Range preserving unbiased estimators in the multinomial case},
  journal = {Journal of the American Statistical Association},
  volume  = {79},
  number  = {387},
  pages   = {712--714},
  year    = {1984}
  }

@book{Lorentz1986,
  author    = {Lorentz, George G.},
  title     = {Bernstein Polynomials},
  edition   = {2nd},
  publisher = {Chelsea Publishing Company},
  address   = {New York},
  year      = {1986}
}

@article{Rao1945,
  author  = {Rao, C. Radhakrishna},
  title   = {Information and accuracy attainable in the estimation of statistical parameters},
  journal = {Bulletin of the Calcutta Mathematical Society},
  volume  = {37},
  number  = {3},
  pages   = {81--91},
  year    = {1945}
}

@article{Blackwell1947,
  author  = {Blackwell, David},
  title   = {Conditional expectation and unbiased sequential estimation},
  journal = {Annals of Mathematical Statistics},
  volume  = {18},
  number  = {1},
  pages   = {105--110},
  year    = {1947}
}

@article{LehmannScheffe1950,
  author  = {Lehmann, Erich L. and Scheff{\'e}, Henry},
  title   = {Completeness, similar regions, and unbiased estimation. {Part I}},
  journal = {Sankhy\=a},
  volume  = {10},
  number  = {4},
  pages   = {305--340},
  year    = {1950}
}

@book{ChenGoldsteinShao2011,
  author    = {Chen, Louis H. Y. and Goldstein, Larry and Shao, Qi-Man},
  title     = {Normal Approximation by {Stein}'s Method},
  publisher = {Springer},
  address   = {Berlin},
  year      = {2011},
  doi       = {10.1007/978-3-642-15007-4}
}

@article{liu2026pets,
  title={PETS: A Principled Framework Towards Optimal Trajectory Allocation for Efficient Test-Time Self-Consistency},
  author={Liu, Zhangyi and Qu, Huaizhi and Yin, Xiaowei and Sun, He and Han, Yanjun and Chen, Tianlong and Deng, Zhun},
  journal={arXiv preprint arXiv:2602.16745},
  year={2026}
}

@article{feng2025optimal,
  title={Optimal self-consistency for efficient reasoning with large language models},
  author={Feng, Austin and Alonso, Marius and Odonnat, Ambroise and Feofanov, Vasilii and Redko, Ievgen},
  journal={arXiv preprint arXiv:2511.12309},
  year={2025}
}

@inproceedings{taubenfeld2025confidence,
  title={Confidence improves self-consistency in llms},
  author={Taubenfeld, Amir and Sheffer, Tom and Ofek, Eran and Feder, Amir and Goldstein, Ariel and Gekhman, Zorik and Yona, Gal},
  booktitle={Findings of the Association for Computational Linguistics: ACL 2025},
  pages={20090--20111},
  year={2025}
}

@article{ai2025beyond,
  title={Beyond majority voting: LLM aggregation by leveraging higher-order information},
  author={Ai, Rui and Pan, Yuqi and Simchi-Levi, David and Tambe, Milind and Xu, Haifeng},
  journal={arXiv preprint arXiv:2510.01499},
  year={2025}
}

@article{wang2026pareto,
  title={Pareto Frontier of LLM Test-Time Compute: Adaptive Rollouts and Voting Under Token Budgets},
  author={Wang, Zhenyu and Zhu, Xiaozhi and Hu, Yifan},
  journal={Available at SSRN 7650878},
  year={2026}
}

@article{nguyen2026uncertainty,
  title={Uncertainty-Aware Budget Allocation for Adaptive Test-Time Reasoning},
  author={Nguyen, Manh and Gupta, Sunil and Le, Hung},
  journal={arXiv preprint arXiv:2605.26849},
  year={2026}
}

@inproceedings{fu2026deep,
  title={Deep think with confidence},
  author={Fu, Yichao and Wang, Xuewei and Zhang, Hao and Tian, Yuandong and Zhao, Jiawei},
  booktitle={International Conference on Learning Representations},
  volume={2026},
  pages={94355--94377},
  year={2026}
}

@article{huang2026optimal,
  title={Optimal Bayesian stopping for efficient inference of consistent LLM answers},
  author={Huang, Jingkai and Ma, Will and Zhou, Zhengyuan},
  journal={arXiv preprint arXiv:2602.05395},
  year={2026}
}

@article{huang2026adaptive,
  title={Adaptive Self-Consistency: From Black-Box Sampling to Distribution-Valued Feedback},
  author={Huang, Jingkai and Zhang, Yunfan and Ma, Will and Zhou, Weihua and Zhou, Zhengyuan},
  journal={arXiv preprint arXiv:2609.38931},
  year={2026}
}

@inproceedings{li2024escape,
  title={Escape sky-high cost: Early-stopping self-consistency for multi-step reasoning},
  author={Li, Yiwei and Yuan, Peiwen and Feng, Shaoxiong and Pan, Boyuan and Wang, Xinglin and Sun, Bin and Wang, Heda and Li, Kan},
  booktitle={International Conference on Learning Representations},
  volume={2024},
  pages={14751--14768},
  year={2024}
}

@article{ota2026cite,
  title={CITE: Anytime-Valid Statistical Inference in LLM Self-Consistency},
  author={Ota, Hirofumi and Iwase, Naoto and Ichihara, Yuki and Komiyama, Junpei and Imaizumi, Masaaki},
  journal={arXiv preprint arXiv:2605.05873},
  year={2026}
}

@article{bahuguna2026self,
  title={When self-consistency backfires: Majority vote hurts the majority of hard science problems for small LLMs},
  author={Bahuguna, Utkarsh},
  journal={arXiv preprint arXiv:2608.11403},
  year={2026}
}

@inproceedings{wang2025make,
  title={Make every penny count: Difficulty-adaptive self-consistency for cost-efficient reasoning},
  author={Wang, Xinglin and Feng, Shaoxiong and Li, Yiwei and Yuan, Peiwen and Zhang, Yueqi and Tan, Chuyi and Pan, Boyuan and Hu, Yao and Li, Kan},
  booktitle={Findings of the Association for Computational Linguistics: NAACL 2025},
  pages={6919--6932},
  year={2025}
}

\clearpage

\appendix
\section{Proofs for \texorpdfstring{Section~\ref{sec:model}}{Section 2}}
\label{app:structure}

\subsection{Proof of \texorpdfstring{Proposition~\ref{prop:geometry}}{Proposition 2.5}}
\label{app:geometry-structure}

\begin{proof}[Proof of \cref{prop:geometry}]
Fix $\bmu\ne\bzero$, and let $\bpsi\equiv\bpsi_A(\bmu)$ and $\bdelta\equiv\bpsi-\bmu$. By \eqref{eq:accuracy}, for any $\btheta\in[-1,1]^n$,
\begin{align*}
R_0(\bmu,\btheta)-R_A(\bmu,\btheta)=\frac{\btheta^\top\bdelta}{2n}.
\end{align*}
As \cref{ass:outcome} allows every $\btheta\in[-1,1]^n$, dominance at $\bmu$ is equivalent to
\begin{align}\label{eq:A-dominance}
\btheta^\top\bdelta\geq0\qquad\text{for all }\btheta\in[-1,1]^n\text{ with }\bmu^\top\btheta>0.
\end{align}

We first prove necessity. Suppose \eqref{eq:A-dominance} holds. Fix any $\bv\in\mathbb R^n$ with $\bv^\top\bmu=0$, and choose $s>0$ such that $\|s\bv\|_\infty\leq1/2$. For $\varepsilon\in(0,1/2]$, let $\btheta_\pm\equiv\pm s\bv+\varepsilon\bmu$. Then $\btheta_\pm\in[-1,1]^n$ and $\bmu^\top\btheta_\pm=\varepsilon\|\bmu\|_2^2>0$, so \eqref{eq:A-dominance} gives
\begin{align*}
\pm s\,\bv^\top\bdelta+\varepsilon\,\bmu^\top\bdelta\geq0.
\end{align*}
Letting $\varepsilon\downarrow0$, we have $\bv^\top\bdelta=0$. As $\bv$ is an arbitrary vector orthogonal to $\bmu$, $\bdelta=\alpha\bmu$ for some $\alpha\in\mathbb R$. Next, taking $\btheta=\varepsilon\bmu$ in \eqref{eq:A-dominance}, we have $\varepsilon\alpha\|\bmu\|_2^2\geq0$, and therefore $\alpha\geq0$. On the other hand, $\bpsi=(1+\alpha)\bmu$ and $\|\bpsi\|_\infty\leq1$ as $\widehat\by\in\{-1,1\}^n$, so $(1+\alpha)\nmu\leq1$. This proves \eqref{eq:ray} with $c_A(\bmu)\equiv1+\alpha$.

Next we prove sufficiency. Suppose $\bpsi=c\bmu$ for some $c\in[1,\nmu^{-1}]$. Then for any $\btheta\in[-1,1]^n$ with $\bmu^\top\btheta>0$,
\begin{align*}
\btheta^\top\bdelta=(c-1)\,\bmu^\top\btheta\geq0,
\end{align*}
which is \eqref{eq:A-dominance}.
\end{proof}

\subsection{Deterministic outcomes and the plug-in rule}
\label{app:outcome-class}
\label{app:plugin}

\paragraph{Deterministic outcomes only.}
Every $\btheta\in[-1,1]^n$ is realized by independent outcomes with $\PP(y_i=1)=(1+\theta_i)/2$, whereas deterministic outcomes restrict \eqref{eq:dominance} to the vertices $\btheta\in\{-1,1\}^n$ with $\bmu^\top\btheta>0$. We now construct a procedure that meets the latter requirement but violates \eqref{eq:ray}. Let $n=2$ and $0<\varepsilon\leq1/16$. For $i=1,2$, take three responses $x_{i1},x_{i2},x_{i3}$, and let
\begin{align*}
\bar x_i\equiv\frac{x_{i1}+x_{i2}}2,\qquad \chi_i\equiv1-\bar x_i^2=\ind_{\{x_{i1}\ne x_{i2}\}}.
\end{align*}
Draw independent signs with conditional means
\begin{align}\label{eq:vertex-rule}
f_1\equiv\bar x_1+4\varepsilon\chi_1\chi_2(3x_{13}-x_{23}),\qquad f_2\equiv\bar x_2+4\varepsilon\chi_1\chi_2(3x_{23}-x_{13}).
\end{align}
If $\chi_1\chi_2=0$, then $|f_i|=|\bar x_i|\leq1$. If $\chi_1\chi_2=1$, then $\bar x_1=\bar x_2=0$ and $|f_i|\leq16\varepsilon\leq1$. So \eqref{eq:vertex-rule} defines a valid procedure. As $\E\bar x_i=\mu_i$, $\E\chi_i=(1-\mu_i^2)/2$ and $(x_{13},x_{23})$ is independent of $(\chi_1,\chi_2)$, we have $\E(\chi_1\chi_2x_{i3})=Q\mu_i/4$ with $Q\equiv(1-\mu_1^2)(1-\mu_2^2)$. Consequently,
\begin{align}\label{eq:vertex-mean}
\bpsi=\bmu+\varepsilon Q\begin{pmatrix}3&-1\\-1&3\end{pmatrix}\bmu.
\end{align}
Now consider the vertices $\btheta=s(1,\pm1)$ with $s\in\{-1,1\}$. By \eqref{eq:accuracy} and \eqref{eq:vertex-mean}, whenever $\bmu^\top\btheta>0$,
\begin{align*}
R_0(\bmu,\btheta)-R_A(\bmu,\btheta)=\frac{\btheta^\top(\bpsi-\bmu)}{4}=\begin{cases}
(\varepsilon Q/2)\,\bmu^\top\btheta\geq0,&\btheta=s(1,1),\\
\varepsilon Q\,\bmu^\top\btheta\geq0,&\btheta=s(1,-1).
\end{cases}
\end{align*}
Thus the procedure is no worse than the baseline for every deterministic outcome vector $\btheta$ with $\bmu^\top\btheta>0$. On the other hand, let $\bmu=(3/5,1/5)$ and $\btheta=(-3/10,1)$, the latter being realized by $\PP(y_1=1)=7/20$ and $y_2=1$ a.s. Then
\begin{align}\label{eq:vertex-failure}
\bmu^\top\btheta=\frac1{50}>0,\qquad (\bpsi-\bmu)^\top\btheta=-\frac{12}{25}\varepsilon Q<0,\qquad Q=\frac{384}{625},
\end{align}
and therefore $R_A=99/200+(3/25)\varepsilon Q>99/200=R_0$.

\paragraph{The plug-in rule.}
For odd $K$, let $\bar\bx_K\equiv(\bar x_{K,1},\ldots,\bar x_{K,n})$ denote the vector of sample means of $K$ responses per question. Then each $\bar x_{K,i}\ne0$, and the plug-in rule outputs independent signs with conditional means $\bar x_{K,i}/\|\bar\bx_K\|_\infty$. Fix $\bmu\ne\bzero$. As $K\to\infty$ along odd integers, $\bar\bx_K\to\bmu$ a.s., and the map $\bx\mapsto\bx/\|\bx\|_\infty$ is continuous at $\bmu$. So by bounded convergence,
\begin{align*}
\E_{\bmu}\bigl(\bar\bx_K/\|\bar\bx_K\|_\infty\bigr)\to\bmu/\nmu=\bpsi_{\orc}(\bmu).
\end{align*}
At a fixed $K$, however, the plug-in rule may violate dominance. Let $n=2$, $K=5$ and $\bmu=(4/5,2/5)$. Then the counts $u_1\sim\Bin(5,9/10)$ and $u_2\sim\Bin(5,7/10)$ are independent with joint mass
\begin{align}\label{eq:A-mass}
\pi_{uv}\equiv\PP_{\bmu}(u_1=u,u_2=v)=\binom5u\binom5v\frac{9^u\,7^v\,3^{5-v}}{10^{10}},\qquad 0\leq u,v\leq5.
\end{align}
Direct summation over the $36$ pairs $(u,v)$ yields
\begin{align}\label{eq:plugin-means}
\psi_1=\sum_{u,v=0}^5\pi_{uv}\frac{2u-5}{|2u-5|\vee|2v-5|}=\frac{11686447}{12500000},\qquad \psi_2=\sum_{u,v=0}^5\pi_{uv}\frac{2v-5}{|2u-5|\vee|2v-5|}=\frac{11837647}{25000000}.
\end{align}
Hence $\psi_1/\mu_1=1.1686447\ne1.1837647=\psi_2/\mu_2$, and \eqref{eq:ray} fails. In particular, at $\btheta=(51/100,-1)$ we have $\bmu^\top\btheta=1/125>0$, while \eqref{eq:accuracy} gives
\begin{align}\label{eq:A-plugin-risk}
R_0=\frac{249}{500}=0.498<0.4991747106=\frac{2495873553}{5000000000}=R_{\mathrm{plug\text{-}in}}.
\end{align}

\subsection{Proof of \texorpdfstring{Proposition~\ref{prop:no-exact-oracle}}{Proposition 2.6}}
\label{app:exact-oracle}

\begin{proof}[Proof of \cref{prop:no-exact-oracle}]
Suppose, for contradiction, that some procedure terminates a.s.\ and has mean prediction $\bpsi_{\orc}(\bmu)$ at every $\bmu\in(-1,1)^n\setminus\{\bzero\}$. Let $N$ denote its total number of queries, and let
\begin{align*}
\bmu\equiv(0.8,0.4,0,\ldots,0),\qquad \bmu'\equiv(0.4,0.8,0,\ldots,0).
\end{align*}
As $\psi_{\orc,1}(\bmu)=1$ and $\widehat y_1\in\{-1,1\}$, we have $\widehat y_1=1$ $\PP_{\bmu}$-a.s., and therefore
\begin{align}\label{eq:A-oracle-zero}
\PP_{\bmu}(N\leq m,\ \widehat y_1=-1)=0,\qquad m\in\mathbb N.
\end{align}
On the other hand, by \cref{ass:query}, $\PP_{\bmu}(x_t=x\mid\cF_{t-1})=(1+x\mu_{a_t})/2$ for $x\in\{-1,1\}$. As the auxiliary randomization has the same law under both parameters, the likelihood ratio up to $N\wedge m$ is
\begin{align*}
\frac{\dd(\PP_{\bmu'}|_{\cF_{N\wedge m}})}{\dd(\PP_{\bmu}|_{\cF_{N\wedge m}})}=\prod_{t=1}^{N\wedge m}\frac{1+x_t\mu'_{a_t}}{1+x_t\mu_{a_t}}\in(0,\infty).
\end{align*}
This means $\PP_{\bmu'}\ll\PP_{\bmu}$ on $\{N\leq m\}$, so \eqref{eq:A-oracle-zero} yields $\PP_{\bmu'}(N\leq m,\ \widehat y_1=-1)=0$ for all $m\in\mathbb N$. Letting $m\to\infty$ and using $\PP_{\bmu'}(N<\infty)=1$, we obtain $\widehat y_1=1$ $\PP_{\bmu'}$-a.s. This contradicts $\psi_{\orc,1}(\bmu')=1/2$.

Under \cref{ass:query,ass:outcome}, the same argument rules out zero deficit at any nonzero interior point for a dominating procedure. Let $A$ dominate the baseline and terminate a.s.\ at every $\bmu\in(-1,1)^n\setminus\{\bzero\}$, and suppose $\eta_A(\bmu)=0$, i.e., $c_A(\bmu)=\nmu^{-1}$, at some such $\bmu$. Fix $i$ with $|\mu_i|=\nmu$ and let $s\equiv\sign(\mu_i)$. Then by \eqref{eq:ray},
\begin{align*}
s\,\E_{\bmu}\widehat y_i=|\mu_i|\,c_A(\bmu)=1,
\end{align*}
so $s\widehat y_i=1$ $\PP_{\bmu}$-a.s. Repeating the above absolute-continuity argument with $\bmu'$ replaced by $-\bmu$, we have $s\widehat y_i=1$ $\PP_{-\bmu}$-a.s. Hence by \eqref{eq:ray} again,
\begin{align*}
1=s\,\E_{-\bmu}\widehat y_i=-|\mu_i|\,c_A(-\bmu)<0,
\end{align*}
a contradiction.
\end{proof}

\subsection{Proof of \texorpdfstring{Proposition~\ref{prop:structure}}{Proposition 2.7}}
\label{app:poly}

\begin{proof}[Proof of \cref{prop:structure}]
\noindent(\textbf{Step 1}). In this step we show that $\bpsi_A$ is a polynomial of total degree at most $B$. By \cref{ass:query}, $\PP_{\bmu}(x_t=x\mid\cF_{t-1})=(1+x\mu_{a_t})/2$ for $x\in\{-1,1\}$, while the query choices, the stopping decisions and the output given the history and the auxiliary randomization have $\bmu$-free conditional laws. As the law of the auxiliary randomization does not depend on $\bmu$, integrating it out shows that there exist $\bmu$-free constants $w_i(\boldsymbol a,\bx)$, indexed by histories $(\boldsymbol a,\bx)\equiv(a_1,x_1,\ldots,a_\ell,x_\ell)$ with $\ell\leq B$, such that
\begin{align}\label{eq:A-transcripts}
\psi_{A,i}(\bmu)=\sum_{\ell\leq B}\ \sum_{(\boldsymbol a,\bx)}w_i(\boldsymbol a,\bx)\prod_{t=1}^\ell\frac{1+x_t\mu_{a_t}}2,\qquad i=1,\ldots,n.
\end{align}
In particular, each $\psi_{A,i}$ is a polynomial in $\bmu$ of total degree at most $B$.

\noindent(\textbf{Step 2}). In this step we extract the common factor $c_A$. By \cref{prop:geometry}, $\psi_{A,i}(\bmu)=0$ for all $\bmu\in[-1,1]^n\setminus\{\bzero\}$ with $\mu_i=0$. As $n\geq2$, this set is dense in $\{\bmu\in[-1,1]^n:\mu_i=0\}$, so by continuity, the polynomial $\psi_{A,i}$ vanishes identically on $\{\mu_i=0\}$. Therefore $\psi_{A,i}=\mu_ic_i$ for some polynomial $c_i$ of total degree at most $B-1$. Moreover, by \cref{prop:geometry} again, $c_1(\bmu)=\cdots=c_n(\bmu)$ on the open set $\{\bmu\in(-1,1)^n:\prod_j\mu_j\ne0\}$, so $c_1=\cdots=c_n$ as polynomials. With $c_A\equiv c_1$, we then have
\begin{align}\label{eq:A-common}
\psi_{A,i}=\mu_ic_A\quad(i=1,\ldots,n),\qquad \deg c_A\leq B-1.
\end{align}
Now \cref{prop:geometry} gives $c_A\geq1$ on $[-1,1]^n\setminus\{\bzero\}$, and hence on $[-1,1]^n$ by continuity. In particular, $\bpsi_A(\bzero)=\bzero$.

\noindent(\textbf{Step 3}). In this step we prove the factorization \eqref{eq:factorization}. If $\bmu\in[-1,1]^n$ has $\mu_j=\pm1$ for some $j$, then $\nmu=1$, so \cref{prop:geometry} forces $c_A(\bmu)=1$. This means that the polynomial $c_A-1$ vanishes on the faces $\{\mu_j=1\}$ and $\{\mu_j=-1\}$ of $[-1,1]^n$ for every $j$, and is therefore divisible by $\prod_{j=1}^n(1-\mu_j)(1+\mu_j)=Q(\bmu)$. Consequently,
\begin{align}\label{eq:A-factor}
c_A-1=QP_A,\qquad \deg P_A\leq B-2n-1\quad\text{unless }P_A\equiv0.
\end{align}
As $Q>0$ on $(-1,1)^n$ and $c_A-1\geq0$ by Step~2, we have $P_A\geq0$ on $(-1,1)^n$, and hence on $[-1,1]^n$ by continuity.

\noindent(\textbf{Step 4}). Finally suppose $A\in\cD(\bk)$, so that Steps~1--3 apply with $B\equiv\sum_ik_i$. Then every history in \eqref{eq:A-transcripts} contains at most $k_i$ queries to question $i$, so $\deg_{\mu_i}\psi_{A,i}\leq k_i$. Using \eqref{eq:A-common}, we conclude that
\begin{align}\label{eq:A-degree}
\deg_{\mu_i}c_A\leq k_i-1,\qquad i=1,\ldots,n.
\end{align}
\end{proof}

\section{Proofs for \texorpdfstring{Section~\ref{sec:fixedcaps}}{Section 3}}
\label{app:fixedcaps}

\subsection{Proof of \texorpdfstring{Theorem~\ref{thm:fixedcaps}}{Theorem 3.1}}
\label{app:attain}

The proof of \cref{thm:fixedcaps} relies on \cref{lem:count-representation,lem:tables,lem:coefficient-bound,lem:clipping} below. We first collect some elementary facts on Bernstein polynomials. Set
\begin{align*}
\cB_{K,u}(p)\equiv\binom Ku p^u(1-p)^{K-u},\qquad \cB_{\bk,\bu}(\bp)\equiv\prod_{i=1}^n\cB_{k_i,u_i}(p_i),\qquad p_i\equiv(1+\mu_i)/2.
\end{align*}
The tensor Bernstein polynomials $\{\cB_{\bk,\bu}(\bp):\bzero\leq\bu\leq\bk\}$ form a basis for the polynomials of coordinate degree at most $\bk$, are strictly positive on $(0,1)^n$, and sum to $1$. Moreover, for $0\leq j\leq K-1$,
\begin{align*}
p\,\cB_{K-1,j}(p)=\frac{j+1}K\,\cB_{K,j+1}(p),\qquad (1-p)\,\cB_{K-1,j}(p)=\frac{K-j}K\,\cB_{K,j}(p).
\end{align*}
Using $1=p+(1-p)$ and $2p-1=p-(1-p)$, we then have the following degree elevation and multiplication formulae: for any $a_0,\ldots,a_{K-1}\in\mathbb R$, with the convention $a_{-1}=a_K\equiv0$,
\begin{align}
\sum_{j=0}^{K-1}a_j\cB_{K-1,j}(p)&=\sum_{u=0}^{K}\Bigl\{\frac uK\,a_{u-1}+\frac{K-u}K\,a_u\Bigr\}\cB_{K,u}(p),\label{eq:elevation}\\
(2p-1)\sum_{j=0}^{K-1}a_j\cB_{K-1,j}(p)&=\sum_{u=0}^{K}\frac{u\,a_{u-1}-(K-u)\,a_u}{K}\,\cB_{K,u}(p).\label{eq:multiplication}
\end{align}

\begin{lemma}\label{lem:count-representation}
Suppose that \cref{ass:query,ass:outcome} hold. Every procedure $A$ taking at most $k_i$ responses for question $i$ admits $\bmu$-free arrays $f_i(\bu)\in[-1,1]$ such that
\begin{align}\label{eq:bernstein}
\psi_{A,i}(\bmu)=\sum_{\bzero\leq\bu\leq\bk}f_i(\bu)\,\cB_{\bk,\bu}(\bp),\qquad |f_i(\bu)|\leq1.
\end{align}
Conversely, any such arrays are realized by taking exactly $k_i$ responses for question $i$.
\end{lemma}

\begin{proof}
For $i=1,\ldots,n$, let $(x_{i,1},\ldots,x_{i,k_i})$ be i.i.d.\ $\{-1,1\}$-valued responses with mean $\mu_i$, independent over $i$ and of the auxiliary randomization. We run $A$ by revealing $x_{i,1},x_{i,2},\ldots$ in order whenever $A$ queries question $i$. By \cref{ass:query}, this coupling preserves the joint law of the history and the output, and the unrevealed responses do not affect $A$. Let $u_i\equiv\sum_{l=1}^{k_i}\ind_{\{x_{i,l}=1\}}$. Conditional on $\bu=(u_1,\ldots,u_n)$, the vector $(x_{i,1},\ldots,x_{i,k_i})$ is uniformly distributed over the $\binom{k_i}{u_i}$ arrangements with $u_i$ positive entries, independently over $i$ and regardless of $\bmu$. Therefore $f_i(\bu)\equiv\E(\widehat y_i\mid\bu)\in[-1,1]$ does not depend on $\bmu$, and as $u_i\simind\Bin(k_i,p_i)$,
\begin{align*}
\psi_{A,i}(\bmu)=\E_{\bmu}f_i(\bu)=\sum_{\bzero\leq\bu\leq\bk}f_i(\bu)\,\cB_{\bk,\bu}(\bp),
\end{align*}
which is \eqref{eq:bernstein}. Conversely, given arrays $f_i(\bu)\in[-1,1]$, we query each question $i$ exactly $k_i$ times and draw independent $\widehat y_i\in\{-1,1\}$ with $\PP(\widehat y_i=1\mid\bu)=\{1+f_i(\bu)\}/2$. Then $\E(\widehat y_i\mid\bu)=f_i(\bu)$, and the same computation shows that $\psi_{A,i}(\bmu)=\sum_{\bu}f_i(\bu)\cB_{\bk,\bu}(\bp)$.
\end{proof}

For odd $K=2r+1$, define $d_{K,0},\ldots,d_{K,K-1}$ via
\begin{align}\label{eq:d}
d_{K,0}\equiv1,\qquad d_{K,j}\equiv\frac{K+j\,d_{K,j-1}}{K-j}\quad(1\leq j\leq r),\qquad d_{K,K-1-j}\equiv d_{K,j}\quad(0\leq j\leq r).
\end{align}
We also write $b_u\equiv\binom Ku$ and $S_u\equiv\sum_{w=0}^ub_w$, with $S_{-1}\equiv0$. Then by \eqref{eq:D}, $D_K(u)=(S_{u-1}+S_u)/b_u$ for $0\leq u\leq r$.

\begin{lemma}\label{lem:tables}
Let $K=2r+1$ be positive and odd. The following hold:
\begin{enumerate}[label=(\arabic*),leftmargin=2.2em]
\item $\binom{K-1}{j}d_{K,j}=S_j$ for $0\leq j\leq r$, and $D_K(u)=(u/K)\,d_{K,u-1}+\{(K-u)/K\}\,d_{K,u}$ for $0\leq u\leq K$, with the convention $d_{K,-1}=d_{K,K}\equiv0$.
\item For $p=(1+\mu)/2$ and $u\sim\Bin(K,p)$, $\sum_{j=0}^{K-1}d_{K,j}\cB_{K-1,j}(p)=\E_\mu[D_K(u)]$ and $\E_\mu[\sign(2u-K)]=\mu\,\E_\mu[D_K(u)]$.
\item If $K\geq3$, then $1=d_{K,0}<d_{K,1}<\cdots<d_{K,r}\leq K$ and $1=D_K(0)<D_K(1)<\cdots<D_K(r)$. In all cases, $d_{K,j}\geq1$ and $D_K(u)\geq1$.
\end{enumerate}
\end{lemma}

\begin{proof}
\noindent(1). The case $j=0$ is trivial as $d_{K,0}=1=S_0$. For $1\leq j\leq r$, using the identities
\begin{align*}
\binom{K-1}{j}\frac{K}{K-j}=b_j,\qquad \binom{K-1}{j}\frac{j}{K-j}=\binom{K-1}{j-1},
\end{align*}
the recursion \eqref{eq:d} gives
\begin{align*}
\binom{K-1}{j}d_{K,j}=b_j+\binom{K-1}{j-1}d_{K,j-1}.
\end{align*}
A direct induction argument then shows that $\binom{K-1}{j}d_{K,j}=b_j+S_{j-1}=S_j$ for $0\leq j\leq r$. For $0\leq u\leq K$, let $m\equiv\min(u,K-u)$. By symmetry of $d_{K,\cdot}$ and $D_K$,
\begin{align}\label{eq:B-elevated}
\frac uK\,d_{K,u-1}+\frac{K-u}K\,d_{K,u}=\frac mK\,d_{K,m-1}+\frac{K-m}K\,d_{K,m}=\frac{S_{m-1}+S_m}{b_m}=D_K(u).
\end{align}

\noindent(2). By \eqref{eq:multiplication}, the degree-$K$ Bernstein coefficients of $(2p-1)\sum_{j}d_{K,j}\cB_{K-1,j}(p)$ are $\{u\,d_{K,u-1}-(K-u)\,d_{K,u}\}/K$. By \eqref{eq:d}, $(K-u)\,d_{K,u}=K+u\,d_{K,u-1}$ for $0\leq u\leq r$, so these coefficients equal $-1$ for $0\leq u\leq r$, and by the symmetry of $d_{K,\cdot}$, they equal $1$ for $r<u\leq K$. Hence
\begin{align*}
(2p-1)\sum_{j=0}^{K-1}d_{K,j}\cB_{K-1,j}(p)=\sum_{u=0}^K\sign(2u-K)\,\cB_{K,u}(p)=\E_\mu\sign(2u-K).
\end{align*}
On the other hand, \eqref{eq:elevation} and part~(1) give
\begin{align*}
\sum_{j=0}^{K-1}d_{K,j}\cB_{K-1,j}(p)=\sum_{u=0}^KD_K(u)\,\cB_{K,u}(p)=\E_\mu D_K(u).
\end{align*}
Combining the two displays with $2p-1=\mu$ proves $\E_\mu[\sign(2u-K)]=\mu\,\E_\mu[D_K(u)]$.

\noindent(3). Let $q_j\equiv j/(K-j)$ and $\bar d_j\equiv K/(K-2j)$ for $0\leq j\leq r$. Then \eqref{eq:d} can be rewritten as
\begin{align*}
d_{K,j}=q_j\,d_{K,j-1}+(1-q_j)\,\bar d_j,\qquad 1\leq j\leq r.
\end{align*}
Suppose $K\geq3$. As $q_j\in(0,1)$ and $1=\bar d_0<\bar d_1<\cdots<\bar d_r=K$, a direct induction argument shows that
\begin{align*}
d_{K,j-1}<d_{K,j}<\bar d_j\leq K,\qquad 1\leq j\leq r.
\end{align*}
Using part~(1), we then have for $0\leq u<r$,
\begin{align*}
D_K(u+1)-D_K(u)=\frac uK\bigl(d_{K,u}-d_{K,u-1}\bigr)+\Bigl(1-\frac{u+1}K\Bigr)\bigl(d_{K,u+1}-d_{K,u}\bigr)>0.
\end{align*}
The bounds $d_{K,j}\geq1$ and $D_K(u)\geq1$ then follow by symmetry. Finally, when $K=1$, $d_{1,0}=D_1(0)=D_1(1)=1$.
\end{proof}

\begin{lemma}\label{lem:coefficient-bound}
Suppose that \cref{ass:query,ass:outcome} hold, every $k_i$ is positive and odd, and $A\in\cD(\bk)$. Then the Bernstein coefficients $\Gamma_A(\bu)$ of $c_A(\bmu)=\sum_{\bu}\Gamma_A(\bu)\,\cB_{\bk,\bu}(\bp)$ satisfy
\begin{align}\label{eq:coefficient-domination}
\Gamma_A(\bu)\leq\min_{1\leq i\leq n}D_{k_i}(u_i)\qquad(\bzero\leq\bu\leq\bk).
\end{align}
\end{lemma}

\begin{proof}
Fix $i$ and let $K\equiv k_i=2r+1$. By \cref{prop:structure}, $\deg_{\mu_i}c_A\leq K-1$, so we may expand $c_A$ in the tensor Bernstein basis of degree $K-1$ in the $i$th coordinate and degree $k_l$ in the $l$th coordinate ($l\ne i$). For a fixed $\bu_{-i}\equiv(u_l)_{l\ne i}$, let $\beta_0,\ldots,\beta_{K-1}$ denote the corresponding coefficients, i.e.,
\begin{align*}
c_A(\bmu)=\sum_{\bu_{-i}}\sum_{j=0}^{K-1}\beta_j(\bu_{-i})\,\cB_{K-1,j}(p_i)\prod_{l\ne i}\cB_{k_l,u_l}(p_l).
\end{align*}
For notational simplicity, we suppress the dependence of $\beta_j$ on $\bu_{-i}$.

\noindent(\textbf{Step 1}). In this step we identify the boundary values of $\beta$ and its relation to $f_i$. By \cref{prop:structure}, $c_A=1$ whenever $p_i\in\{0,1\}$. As $\cB_{K-1,j}(0)=\ind_{\{j=0\}}$ and $\cB_{K-1,j}(1)=\ind_{\{j=K-1\}}$, uniqueness of Bernstein coefficients in the remaining coordinates gives $\beta_0=\beta_{K-1}=1$. Moreover, as $\psi_{A,i}=(2p_i-1)c_A$, both \eqref{eq:multiplication} and \cref{lem:count-representation} give the degree-$\bk$ Bernstein coefficients of $\psi_{A,i}$. By uniqueness of these coefficients,
\begin{align}\label{eq:B-beta}
\beta_0=\beta_{K-1}=1,\qquad f_i(u,\bu_{-i})=\frac{u\beta_{u-1}-(K-u)\beta_u}{K}\in[-1,1]\quad(0\leq u\leq K).
\end{align}

\noindent(\textbf{Step 2}). In this step we prove that $\beta_j\leq d_{K,j}$ for all $j$. By \eqref{eq:B-beta},
\begin{align*}
f_i(j,\bu_{-i})\geq-1\quad&\Longleftrightarrow\quad\beta_j\leq\frac{K+j\beta_{j-1}}{K-j},&&1\leq j\leq r,\\
f_i(j+1,\bu_{-i})\leq1\quad&\Longleftrightarrow\quad\beta_j\leq\frac{K+(K-1-j)\beta_{j+1}}{j+1},&&r\leq j\leq K-2.
\end{align*}
Both right-hand sides are increasing in $\beta_{j\mp1}$. Starting from $\beta_0=1=d_{K,0}$, an upward induction based on the first line and \eqref{eq:d} shows that $\beta_j\leq d_{K,j}$ for $0\leq j\leq r$. Similarly, starting from $\beta_{K-1}=1=d_{K,K-1}$, a downward induction based on the second line, \eqref{eq:d} and the symmetry of $d_{K,\cdot}$ shows that $\beta_j\leq d_{K,j}$ for $r\leq j\leq K-1$. Hence
\begin{align}\label{eq:B-beta-bound}
\beta_j\leq d_{K,j},\qquad 0\leq j\leq K-1.
\end{align}
This holds trivially when $K=1$, as $\beta_0=1=d_{1,0}$.

\noindent(\textbf{Step 3}). Finally we elevate the degree in the $i$th coordinate. Using \eqref{eq:elevation}, \eqref{eq:B-beta-bound} and \cref{lem:tables}-(1),
\begin{align}\label{eq:B-gamma}
\Gamma_A(u,\bu_{-i})=\frac uK\,\beta_{u-1}+\frac{K-u}K\,\beta_u\leq\frac uK\,d_{K,u-1}+\frac{K-u}K\,d_{K,u}=D_K(u),\qquad 0\leq u\leq K.
\end{align}
As $i$ is arbitrary, taking the minimum over $i$ yields \eqref{eq:coefficient-domination}.
\end{proof}

To prove \cref{thm:fixedcaps}, we connect the closed form \eqref{eq:unequal-rule} to an equivalent single-question recursion. For odd $K=2r+1$ and any $z\geq1$, define $g_{K,0}(z),\ldots,g_{K,K}(z)$ by
\begin{align}\label{eq:g}
\begin{aligned}
g_{K,0}(z)&=-1,\\
g_{K,u}(z)&=\frac{u}{K+1-u}\bigl[\min\{D_K(u-1),z\}-g_{K,u-1}(z)\bigr]-\min\{D_K(u),z\},\qquad 1\leq u\leq r,\\
g_{K,K-u}(z)&=-g_{K,u}(z),\qquad 0\leq u\leq r.
\end{aligned}
\end{align}
The single-question clipping identity is
\begin{align}\label{eq:clip}
\E_\mu\bigl\{g_{K,u}(z)\bigr\}=\mu\,\E_\mu\bigl[\min\{D_K(u),z\}\bigr]\qquad(\mu\in[-1,1]).
\end{align}

\begin{lemma}\label{lem:clipping}
For every positive odd $K$, every $z\geq1$ and $0\leq u\leq K$, we have $|g_{K,u}(z)|\leq1$, and \eqref{eq:clip} holds for all $\mu\in[-1,1]$. Moreover, with $\bar x=(2u-K)/K$, $m=\min(u,K-u)$, $D^\ast=\min\{D_K(m),z\}$ and $v=\max\{j\leq m:D_K(j)\leq D^\ast\}$,
\begin{align}\label{eq:B-closed-equiv}
g_{K,u}(z)=D^\ast\bar x+\sign(\bar x)(-1)^{m-v}\frac{\binom Kv}{\binom Km}\Bigl\{1+D_K(v)-2D^\ast\Bigl(1-\frac vK\Bigr)\Bigr\}.
\end{align}
\end{lemma}

\begin{proof}
Let $K=2r+1$. For notational simplicity, we write $\ell_u\equiv D_K(u)\wedge z$ and $g_u\equiv g_{K,u}(z)$ for $0\leq u\leq K$.

\noindent(\textbf{Step 1}). We prove the identity \eqref{eq:clip} in this step. Applying \eqref{eq:elevation} to the left-hand side of \eqref{eq:clip} and \eqref{eq:multiplication} to its right-hand side, both at degree $K+1$, \eqref{eq:clip} holds for all $\mu\in[-1,1]$ if and only if
\begin{align}\label{eq:clip-system}
(K+1-w)\,g_w+w\,g_{w-1}=w\,\ell_{w-1}-(K+1-w)\,\ell_w,\qquad 0\leq w\leq K+1.
\end{align}
For $w=0$, \eqref{eq:clip-system} reads $g_0=-\ell_0$, which holds as $g_0=-1$ and $\ell_0=1\wedge z=1$. For $1\leq w\leq r$, \eqref{eq:clip-system} is a rearrangement of the second line of \eqref{eq:g}. For $w=r+1$, both sides of \eqref{eq:clip-system} vanish as $g_{r+1}=-g_r$ and $\ell_{r+1}=\ell_r$. Finally, for $r+2\leq w\leq K+1$, using $g_{K-u}=-g_u$ and $\ell_{K-u}=\ell_u$, \eqref{eq:clip-system} at $w$ reduces to \eqref{eq:clip-system} at $K+1-w\in[0,r]$.

\noindent(\textbf{Step 2}). In this step we bound a tail ratio of binomial coefficients. Let $K\geq3$, and for $0\leq u\leq r$, let $s_u\equiv K-2u$ and $\rho_u\equiv S_{u-1}/b_u$, so that $D_K(u)=1+2\rho_u$. For $1\leq u\leq r$ and $1\leq j\leq u$,
\begin{align*}
\frac{b_{u-j}}{b_u}=\prod_{l=0}^{j-1}\frac{u-l}{K-u+l+1}\leq\Bigl(\frac{u}{K-u+1}\Bigr)^{j}.
\end{align*}
Summing over $j\geq1$, we have
\begin{align}\label{eq:tail-ratio}
0\leq\rho_u\leq\frac{u}{s_u+1}<\frac{u}{s_u},\quad 1\leq u\leq r,\qquad \rho_0=0.
\end{align}

\noindent(\textbf{Step 3}). In this step we compute $g_{K,u}$ at the breakpoints. By \eqref{eq:g} and \cref{lem:tables}-(3), $z\mapsto g_{K,u}(z)$ is continuous and piecewise affine on $[1,\infty)$ with breakpoints $D_K(0)<\cdots<D_K(r)$, and is constant on $[D_K(r),\infty)$. Fix $0\leq v\leq r$ and let $z=D_K(v)$. Then $\ell_u=D_K(u)$ for $u\leq v$, and $\ell_u=1+2\rho_v$ for $v\leq u\leq r$. As $b_{u-1}/b_u=u/(K+1-u)$,
\begin{align*}
D_K(u)-1=\frac{2S_{u-1}}{b_u}=\frac{u}{K+1-u}\bigl\{D_K(u-1)+1\bigr\},\qquad 1\leq u\leq r.
\end{align*}
Plugging this into \eqref{eq:g}, a direct induction argument shows that
\begin{align}\label{eq:B-g-minus-one}
g_{K,u}\{D_K(v)\}=-1,\qquad 0\leq u\leq v.
\end{align}
For $v<u\leq r$, we have $\ell_{u-1}=\ell_u=1+2\rho_v$, so with $e_u\equiv g_{K,u}\{D_K(v)\}+s_u(1+2\rho_v)/K$, the recursion \eqref{eq:g} reduces to
\begin{align*}
b_ue_u=-b_{u-1}e_{u-1},\qquad v<u\leq r.
\end{align*}
By \eqref{eq:B-g-minus-one} at $u=v$, $b_ve_v=-2H_v/K$ with $H_v\equiv b_v(v-s_v\rho_v)$. Iterating the above display, we arrive at
\begin{align}\label{eq:breakpoint}
g_{K,u}\{D_K(v)\}=-\frac{s_u(1+2\rho_v)}K-\frac{2(-1)^{u+v}H_v}{K\,b_u},\qquad v<u\leq r.
\end{align}

\noindent(\textbf{Step 4}). Now we prove $|g_{K,u}(z)|\leq1$. By the antisymmetry $g_{K,K-u}=-g_{K,u}$, it suffices to consider $0\leq u\leq r$. The case $K=1$ is trivial as $(g_{1,0},g_{1,1})=(-1,1)$, so we assume $K\geq3$. By the piecewise affinity in Step~3, it suffices to prove $|g_{K,u}\{D_K(v)\}|\leq1$ for $0\leq v\leq r$. If $u\leq v$, this follows from \eqref{eq:B-g-minus-one}. If $v=0<u\leq r$, then $\rho_0=H_0=0$, and \eqref{eq:breakpoint} gives
\begin{align*}
g_{K,u}(1)=\frac{2u-K}K\in[-1,1].
\end{align*}
It remains to consider $1\leq v<u\leq r$. In this case, $s_v\geq3$, $s_u\leq s_v-2$, $H_v\geq0$ by \eqref{eq:tail-ratio}, and $b_v/b_u\leq b_v/b_{v+1}=(v+1)/(K-v)$. Using these estimates in \eqref{eq:breakpoint},
\begin{align}\label{eq:B-affine}
K\bigl|g_{K,u}\{D_K(v)\}\bigr|\leq(s_v-2)(1+2\rho_v)+\frac{2(v+1)}{K-v}(v-s_v\rho_v)\equiv L_v(\rho_v).
\end{align}
The map $\rho\mapsto L_v(\rho)$ is affine with
\begin{align*}
L_v(0)=K-\frac{2(v+1)s_v}{K-v}<K,\qquad L_v(v/s_v)=\frac{K(s_v-2)}{s_v}<K.
\end{align*}
As $\rho_v\in[0,v/s_v)$ by \eqref{eq:tail-ratio}, we conclude that $|g_{K,u}\{D_K(v)\}|<1$.

\noindent(\textbf{Step 5}). Finally we prove \eqref{eq:B-closed-equiv}. Fix $m=\min(u,K-u)\in\{0,\ldots,r\}$, $D^\ast=\min\{D_K(m),z\}$ and $v=\max\{j\leq m:D_K(j)\leq D^\ast\}$. Since $D_K$ is increasing on $\{0,\ldots,r\}$, we have $\min\{D_K(j),z\}=\min\{D_K(j),D^\ast\}$ for all $0\leq j\leq m$, so $g_{K,m}(z)=g_{K,m}(D^\ast)$. Write $h_j\equiv-g_{K,j}(D^\ast)$, $\tilde\ell_j\equiv\min\{D_K(j),D^\ast\}$ and $a_j\equiv1-2j/K$ for $0\leq j\leq m$. Multiplying the recursion \eqref{eq:g} by $-b_j$ and using $b_j\,j/(K+1-j)=b_{j-1}$ gives
\begin{align*}
b_jh_j=b_j\tilde\ell_j-b_{j-1}(\tilde\ell_{j-1}+h_{j-1}),\qquad 1\leq j\leq m.
\end{align*}
For $0\leq j\leq v$, $\tilde\ell_j=D_K(j)$ and $b_jD_K(j)=S_{j-1}+S_j$, so induction from $h_0=1$ gives $h_j=1$. In particular, if $m=v$, then $D^\ast=D_K(v)$ and the right-hand side of \eqref{eq:B-closed-equiv} equals $\sign(\bar x)\{D^\ast a_v+1+D^\ast-2D^\ast(1-v/K)\}=\sign(\bar x)=g_{K,u}(z)$. Now suppose $m>v$. Using $b_ja_j=\binom{K-1}{j}-\binom{K-1}{j-1}$ and $b_j=\binom{K-1}{j}+\binom{K-1}{j-1}$, we have $b_ja_j+b_{j-1}a_{j-1}=b_j-b_{j-1}$ for all $j\geq1$, and $b_{v+1}(1-a_{v+1})=2b_v(1-v/K)$. At $j=v+1$, since $\tilde\ell_{v+1}=D^\ast$, $\tilde\ell_v=D_K(v)$ and $h_v=1$,
\begin{align*}
b_{v+1}(h_{v+1}-D^\ast a_{v+1})=D^\ast b_{v+1}(1-a_{v+1})-b_v\{1+D_K(v)\}=-b_v\Bigl\{1+D_K(v)-2D^\ast\Bigl(1-\frac vK\Bigr)\Bigr\}.
\end{align*}
For $v+1<j\leq m$, we have $\tilde\ell_j=\tilde\ell_{j-1}=D^\ast$, so
\begin{align*}
b_j(h_j-D^\ast a_j)+b_{j-1}(h_{j-1}-D^\ast a_{j-1})=D^\ast(b_j-b_{j-1})-D^\ast(b_ja_j+b_{j-1}a_{j-1})=0.
\end{align*}
Induction in $j$ then yields $h_m=D^\ast a_m+(-1)^{m-v}(b_v/b_m)\{1+D_K(v)-2D^\ast(1-v/K)\}$. Since $g_{K,u}(z)=\sign(\bar x)\,h_m$ by antisymmetry and $\sign(\bar x)\,a_m=\bar x$, this establishes \eqref{eq:B-closed-equiv}.
\end{proof}

\begin{proof}[Proof of \cref{thm:fixedcaps}]
\noindent(\textbf{Step 1}). In this step we prove that \cref{alg:fixed} is well defined, belongs to $\cD(\bk)$, and has mean prediction $c_{\bk}^\star(\bmu)\bmu$. Set $z_i=\min_{j\ne i}D_{k_j}(m_j)\geq1$ by \cref{lem:tables}-(3), so that $D^\ast=\min\{D_{k_i}(m_i),z_i\}$. By \cref{lem:clipping}, the closed form \eqref{eq:unequal-rule} used in \cref{alg:fixed} equals $g_{k_i,u_i}(z_i)\in[-1,1]$, so \cref{alg:fixed} is well defined. As $z_i$ is a function of $(u_j)_{j\ne i}$, and $u_i$ is independent of $(u_j)_{j\ne i}$, applying \eqref{eq:clip} conditionally on $(u_j)_{j\ne i}$ yields
\begin{align}\label{eq:B-attain}
\E_{\bmu}\widehat y_i=\E_{\bmu}\bigl[\E_{\bmu}\{\widehat y_i\mid(u_j)_{j\ne i}\}\bigr]=\mu_i\,\E_{\bmu}\bigl\{D_{k_i}(u_i)\wedge z_i\bigr\}=\mu_i\,c_{\bk}^\star(\bmu),\qquad i=1,\ldots,n.
\end{align}
As $D_K\geq1$, we have $c_{\bk}^\star(\bmu)\geq1$. Moreover, choosing $i$ with $|\mu_i|=\nmu$ in \eqref{eq:B-attain}, we have $\nmu\,c_{\bk}^\star(\bmu)=|\E_{\bmu}\widehat y_i|\leq1$. As \cref{alg:fixed} queries question $i$ exactly $k_i$ times, \cref{prop:geometry} shows that \cref{alg:fixed} belongs to $\cD(\bk)$.

\noindent(\textbf{Step 2}). In this step we prove the optimality and uniqueness claims. Let $\Gamma^\star(\bu)\equiv\min_jD_{k_j}(u_j)$. By \eqref{eq:fixedmultiplier}, $\Gamma^\star$ is the Bernstein coefficient array of $c_{\bk}^\star$. By \cref{lem:coefficient-bound}, every $A\in\cD(\bk)$ satisfies $\Gamma_A\leq\Gamma^\star$, and therefore
\begin{align}\label{eq:B-dominate}
c_{\bk}^\star(\bmu)-c_A(\bmu)=\sum_{\bzero\leq\bu\leq\bk}\{\Gamma^\star(\bu)-\Gamma_A(\bu)\}\,\cB_{\bk,\bu}(\bp)\geq0.
\end{align}
Now suppose that $\bpsi_A\ne\bpsi_{\bk}^\star$. Then $c_A\ne c_{\bk}^\star$ as polynomials, so by uniqueness of Bernstein coefficients, $\Gamma^\star(\bu)>\Gamma_A(\bu)$ for some $\bu$. As $\cB_{\bk,\bu}(\bp)>0$ for $\bp\in(0,1)^n$, \eqref{eq:B-dominate} yields $c_A(\bmu)<c_{\bk}^\star(\bmu)$ for all $\bmu\in(-1,1)^n$. Finally, by \eqref{eq:accuracy} and \eqref{eq:ray},
\begin{align*}
R_A(\bmu,\btheta)=\frac12-\frac{c_A(\bmu)\,\bmu^\top\btheta}{2n}
\end{align*}
is strictly decreasing in $c_A(\bmu)$ whenever $\bmu^\top\btheta>0$. Hence \cref{alg:fixed} minimizes risk over $\cD(\bk)$ simultaneously for all such pairs.

\noindent(\textbf{Step 3}). Finally we consider the boundary cases. If $k_i=1$ for some $i$, then $D_{k_i}\equiv1$. If $|\mu_i|=1$ for some $i$, then $u_i\in\{0,k_i\}$ a.s.\ and $D_{k_i}(0)=D_{k_i}(k_i)=1$. In both cases, $\min_jD_{k_j}(u_j)=1$ a.s., so $c_{\bk}^\star(\bmu)=1$. If all $k_i\geq3$ and $\bmu\in(-1,1)^n$, then
\begin{align*}
\PP_{\bmu}\bigl(0<u_i<k_i\text{ for all }i\bigr)>0,
\end{align*}
and on this event, $\min_iD_{k_i}(u_i)>1$ by \cref{lem:tables}-(3). This means $c_{\bk}^\star(\bmu)>1$.

As for the computational cost, the binomial coefficients, partial sums, values $D_{k_i}(0),\ldots,D_{k_i}(m_i)$ and threshold $v_i$ take $O(k_i)$ operations for question~$i$, and $D^\ast=\min_j D_{k_j}(m_j)$ takes $O(n)$ operations. Equation \eqref{eq:unequal-rule} then requires $O(1)$ additional operations per question, so the total cost is $O(\sum_ik_i)$.
\end{proof}

\subsection{Verification of the small-cap rules in \texorpdfstring{Example~\ref{ex:smallcaps}}{Example 2}}
\label{app:smallcaps}

\begin{proof}[Verification of the $K=3,5,7$ rules in \cref{ex:smallcaps}]
Let $\bk=(K,\ldots,K)$ with $K=2r+1$, and let $\bar x_i\equiv(2u_i-K)/K$.

\noindent(\textbf{General $K$}). We first prove the claim on the questions with the largest $|\bar x_i|$. By \eqref{eq:B-g-minus-one}, $g_{K,u}\{D_K(v)\}=-1$ for $0\leq u\leq v\leq r$. As $z\mapsto g_{K,u}(z)$ is piecewise affine with breakpoints $D_K(0)<\cdots<D_K(r)$ and constant on $[D_K(r),\infty)$, we have $g_{K,u}(z)=-1$ for all $z\geq D_K(u)$ and $0\leq u\leq r$. By antisymmetry,
\begin{align}\label{eq:B-majority-branch}
g_{K,u}(z)=\sign(2u-K)\qquad\text{whenever }z\geq D_K(u),\quad 0\leq u\leq K.
\end{align}
By \cref{lem:tables}-(3) and the symmetry of $D_K$, $D_K(u)$ is decreasing in $|2u-K|$. So if $|\bar x_i|=\max_j|\bar x_j|$, then $z_i=\min_{j\ne i}D_K(u_j)\geq D_K(u_i)$, and \eqref{eq:B-majority-branch} shows that question $i$ is predicted by its majority vote.

\noindent(\textbf{Case $K=3$}). By $D_3=(1,5/3,5/3,1)$ and \eqref{eq:g},
\begin{align}\label{eq:B-g3}
\begin{array}{c|rrrr}
u&0&1&2&3\\\hline
g_{3,u}(1)&-1&-1/3&1/3&1\\
g_{3,u}(5/3)&-1&-1&1&1
\end{array}
\end{align}
If $\max_j|\bar x_j|=1$, then $z_i=1$ for every $i$ with $|\bar x_i|=1/3$, and \eqref{eq:B-g3} gives $g_{3,u_i}(z_i)=\bar x_i$ for every $i$. If $\max_j|\bar x_j|=1/3$, then $z_i=5/3$ and $g_{3,u_i}(z_i)=3\bar x_i$ for every $i$. In both cases,
\begin{align*}
g_{3,u_i}(z_i)=\frac{\bar x_i}{\max_j|\bar x_j|},\qquad i=1,\ldots,n,
\end{align*}
which is the plug-in rule in \cref{app:plugin}. Moreover, $\min_jD_3(u_j)=1+(2/3)\ind_{\{0<u_j<3\text{ for all }j\}}$, and
\begin{align*}
\PP_{\bmu}(0<u_j<3)=1-p_j^3-(1-p_j)^3=\frac34(1-\mu_j^2).
\end{align*}
So by \eqref{eq:fixedmultiplier} and the independence of the counts,
\begin{align}\label{eq:B-c3}
c_{(3,\ldots,3)}^\star(\bmu)=1+\frac23\Bigl(\frac34\Bigr)^nQ(\bmu)=1+\frac12\Bigl(\frac34\Bigr)^{n-1}Q(\bmu).
\end{align}

\noindent(\textbf{Case $K=5$}). The values $D_5=(1,7/5,11/5,11/5,7/5,1)$ correspond to $|\bar x_i|=1,3/5,1/5$, and \eqref{eq:g} gives
\begin{align}\label{eq:B-g5}
\begin{array}{c|rrrrrr}
u&0&1&2&3&4&5\\\hline
g_{5,u}(1)&-1&-3/5&-1/5&1/5&3/5&1\\
g_{5,u}(7/5)&-1&-1&-1/5&1/5&1&1\\
g_{5,u}(11/5)&-1&-1&-1&1&1&1
\end{array}
\end{align}
If $|\bar x_i|<\max_j|\bar x_j|$, then $z_i<D_5(u_i)$. As $z_i\in\{1,7/5,11/5\}$, \eqref{eq:B-g5} then gives
\begin{align*}
g_{5,u_i}(z_i)=\frac{2u_i-5}5=\bar x_i,
\end{align*}
which is the conditional mean of one of the five responses chosen uniformly at random.

\noindent(\textbf{Case $K=7$}). The values $D_7=(1,9/7,37/21,93/35,93/35,37/21,9/7,1)$ correspond to $|\bar x_i|=1,5/7,3/7,1/7$, and \eqref{eq:g} gives
\begin{align}\label{eq:B-g7}
\begin{array}{c|rrrrrrrr}
u&0&1&2&3&4&5&6&7\\\hline
g_{7,u}(1)&-1&-5/7&-3/7&-1/7&1/7&3/7&5/7&1\\
g_{7,u}(9/7)&-1&-1&-11/21&-1/5&1/5&11/21&1&1\\
g_{7,u}(37/21)&-1&-1&-1&-11/105&11/105&1&1&1\\
g_{7,u}(93/35)&-1&-1&-1&-1&1&1&1&1
\end{array}
\end{align}
For $n=2$ questions, reading off $g_{7,u_i}(z_i)$ from \eqref{eq:B-g7} with $z_1=D_7(u_2)$ and $z_2=D_7(u_1)$ yields the entries in \cref{fig:warmup}(b). For the question with the smaller vote margin, $|g_{7,u_i}(z_i)|=11/21$ on $(6\text{--}1,5\text{--}2)$, $1/5$ on $(6\text{--}1,4\text{--}3)$, and $11/105$ on $(5\text{--}2,4\text{--}3)$.

Suppose the majority-or-random rule from \cref{ex:smallcaps} also gives a common factor at $K=7$. As in Steps~2 and~4 of the proof of \cref{prop:structure}, this factor is a polynomial of degree at most six in each coordinate. Fix $\bu=(1,2,\ldots,2)$. For $i=1,2$, suppress $\bu_{-i}$ and write $\beta_j^{(i)}$ for the coefficients in \eqref{eq:B-beta}. By \eqref{eq:multiplication},
\begin{align*}
f_i(0)=f_i(1)=-1\ \Longrightarrow\ \beta_0^{(i)}=1,\quad\beta_1^{(i)}=4/3,\qquad f_2(2)=-3/7\ \Longrightarrow\ \beta_2^{(2)}=17/15.
\end{align*}
Elevating the degree in the first and second coordinates separately gives
\begin{align*}
\frac97=\frac{\beta_0^{(1)}+6\beta_1^{(1)}}7=\Gamma(\bu)=\frac{2\beta_1^{(2)}+5\beta_2^{(2)}}7=\frac{25}{21},
\end{align*}
a contradiction.

\noindent(\textbf{Evaluation at $\bmu=(0.8,0.4)$}). At $\bmu=(4/5,2/5)$, averaging \eqref{eq:B-g5} against \eqref{eq:A-mass} gives
\begin{align}\label{eq:B-example}
\bpsi_{(5,5)}^\star(\bmu)=\Bigl(\frac{11644489}{12500000},\frac{11644489}{25000000}\Bigr)=(0.93155912,\,0.46577956).
\end{align}
So at $\btheta=(1,-1)$, \eqref{eq:accuracy} gives the accuracy $1/2+(\psi_1-\psi_2)/4=0.61644489$. For comparison, separate five-response majorities have mean prediction $(0.98288,0.67384)$ and accuracy $0.57726$, while the baseline and the oracle have accuracies $0.6$ and $0.625$.
\end{proof}

\subsection{Proof of \texorpdfstring{Remark~\ref{rem:parity}}{Remark \getrefnumber{rem:parity}}}
\label{app:parity}

\begin{proof}[Proof of \cref{rem:parity}]
Let $n=2$, $\bk=(4,4)$ and $Q\equiv(1-\mu_1^2)(1-\mu_2^2)$.

\noindent(\textbf{Step 1}). In this step we show that $c_\pm$ are attained in $\cD(\bk)$. Clearly $c_\pm=1+Q(3/8\pm\mu_1\mu_2/8)\geq1$. For a polynomial $f$ in $\mu$ of degree at most four, let $[f]\equiv([f]_0,\ldots,[f]_4)$ denote its degree-four Bernstein coefficients in $p=(1+\mu)/2$. Direct calculation shows that
\begin{align}\label{eq:B-brackets}
\begin{aligned}
[\mu]&=(-1,-1/2,0,1/2,1),& [1-\mu^2]&=(0,1,4/3,1,0),\\
[\mu(1-\mu^2)]&=(0,-1,0,1,0),& [\mu^2(1-\mu^2)]&=(0,1,-4/3,1,0).
\end{aligned}
\end{align}
Consequently, $\mu_1c_\pm(\bmu)$ has the Bernstein array
\begin{align*}
f_{1,\pm}(u,v)=[\mu]_u+\frac38\,[\mu(1-\mu^2)]_u\,[1-\mu^2]_v\pm\frac18\,[\mu^2(1-\mu^2)]_u\,[\mu(1-\mu^2)]_v,\qquad 0\leq u,v\leq4,
\end{align*}
and by symmetry, $\mu_2c_\pm(\bmu)$ has the Bernstein array $f_{2,\pm}(u,v)\equiv f_{1,\pm}(v,u)$. Explicitly,
\begin{align}\label{eq:even-array}
f_{1,+}=\begin{pmatrix}
-1&-1&-1&-1&-1\\
-1/2&-1&-1&-3/4&-1/2\\
0&1/6&0&-1/6&0\\
1/2&3/4&1&1&1/2\\
1&1&1&1&1
\end{pmatrix},\qquad f_{1,-}(u,v)=f_{1,+}(u,4-v).
\end{align}
All entries of $f_{1,\pm}$ lie in $[-1,1]$, so by \cref{lem:count-representation}, the mean predictions $c_\pm(\bmu)\bmu$ are attained by procedures with caps $\bk$. As $c_\pm\geq1$ and $|\mu_ic_\pm(\bmu)|\leq1$, these procedures belong to $\cD(\bk)$ by \cref{prop:geometry}.

\noindent(\textbf{Step 2}). In this step we show that no $A\in\cD(\bk)$ has a factor $c\geq\max(c_+,c_-)$. Suppose, for contradiction, that $A\in\cD(\bk)$ has a factor $c$ with
\begin{align*}
c\geq\max(c_+,c_-)=1+Q\Bigl(\frac38+\frac{|\mu_1\mu_2|}8\Bigr).
\end{align*}
Let $\bs\in\{-1,1\}^2$ be a uniform random sign vector drawn by the auxiliary randomization. We run $A$ with every response $x$ to question $i$ replaced by $s_ix$, and output $(s_1\widehat y_1,s_2\widehat y_2)$. Conditional on $\bs$, the flipped responses to question $i$ have mean $s_i\mu_i$, so
\begin{align*}
\E_{\bmu}(s_i\widehat y_i\mid\bs)=s_i\cdot c(s_1\mu_1,s_2\mu_2)\,s_i\mu_i=c(s_1\mu_1,s_2\mu_2)\,\mu_i,\qquad i=1,2.
\end{align*}
Averaging over $\bs$, this procedure has caps $\bk$ and the factor
\begin{align}\label{eq:B-symmetrized}
\bar c(\bmu)\equiv\frac14\sum_{\bs\in\{-1,1\}^2}c(s_1\mu_1,s_2\mu_2)\geq\max\{c_+(\bmu),c_-(\bmu)\},
\end{align}
where the inequality uses that $\max(c_+,c_-)$ is even in each coordinate. As $1\leq c(s_1\mu_1,s_2\mu_2)\leq\nmu^{-1}$ for every $\bs$ and $\bmu\ne\bzero$, the procedure belongs to $\cD(\bk)$ by \cref{prop:geometry}. Clearly $\bar c$ is also even in each coordinate. By \cref{prop:structure}, $\bar c=1+QP$ with $\deg_{\mu_i}P\leq1$. As $\bar c$ and $Q$ are both even in each coordinate, so is $P$, and therefore $P\equiv\alpha$ for some constant $\alpha$. Now by \eqref{eq:B-brackets}, the $(1,2)$ Bernstein coefficient of $\mu_1\bar c(\bmu)=\mu_1(1+\alpha Q)$ equals
\begin{align*}
[\mu]_1+\alpha\,[\mu(1-\mu^2)]_1\,[1-\mu^2]_2=-\frac12-\frac43\,\alpha.
\end{align*}
By \cref{lem:count-representation}, this coefficient lies in $[-1,1]$, so
\begin{align}\label{eq:B-alpha}
-\frac12-\frac43\,\alpha\geq-1,\qquad\text{i.e.,}\qquad\alpha\leq\frac38.
\end{align}
On the other hand, at any $\bmu\in(-1,1)^2$ with $\mu_1\mu_2\ne0$, \eqref{eq:B-symmetrized} gives $\alpha\geq3/8+|\mu_1\mu_2|/8>3/8$. This contradicts \eqref{eq:B-alpha}.

\noindent(\textbf{Step 3}). Finally we prove the consequences. If a member of $\cD(\bk)$ minimized risk simultaneously for all $(\bmu,\btheta)$ with $\bmu^\top\btheta>0$, then by Step~1, its factor would be at least as large as both $c_+$ and $c_-$ everywhere, which is impossible by Step~2. Moreover, the argument in Step~2 shows that every factor in $\cD(\bk)$ that is even in each coordinate takes the form $1+\alpha Q$ with $\alpha\leq3/8$. This bound is attained by $(c_++c_-)/2=1+3Q/8$, i.e., by averaging the two procedures in Step~1.
\end{proof}

\section{Proofs for \texorpdfstring{Section~\ref{sec:budget}}{Section 4}}
\label{app:upper}

The proofs of \cref{thm:global,thm:cost} are given in \cref{app:budget-nonasymptotic}, together with their nonasymptotic bounds.

\subsection{Proof of \texorpdfstring{Proposition~\ref{prop:onset}}{Proposition 4.1}}
\label{app:onset}

\begin{proof}[Proof of \cref{prop:onset}]
\noindent(\textbf{Step 1}). We first consider $B\leq2n$. By \cref{prop:structure}, every $A\in\cD_B$ satisfies \eqref{eq:factorization} with $\deg P_A\leq B-2n-1<0$ unless $P_A\equiv0$. Hence $P_A\equiv0$, so $c_A\equiv1$ and
\begin{align}\label{eq:C-onset-trivial}
\bpsi_A(\bmu)=\bmu,\qquad A\in\cD_B,\ B\leq2n.
\end{align}

\noindent(\textbf{Step 2}). Fix the subset $S$ drawn by \cref{alg:onset}. By \cref{ass:query}, the pairs of responses outside $S$ are independent, so
\begin{align}\label{eq:C-onset-disagreement}
\PP_{\bmu}(K=3\mid S)=\prod_{j\notin S}\frac{1-\mu_j^2}{2},
\end{align}
where the empty product equals one. Given $S$ and $K$, \cref{alg:fixed} uses fresh responses on $S$. For $K=1$, it returns a single response per question. For $K=3$, its amplification factor is given by \eqref{eq:k3-mean} with the product restricted to $S$ and $n$ replaced by $r$. This also holds for $r=1$ since the majority of three responses has mean $(3\mu_i-\mu_i^3)/2$. Hence for $i\in S$,
\begin{align}\label{eq:C-onset-gain}
\E_{\bmu}(\widehat y_i\mid S)-\mu_i
=\mu_i\prod_{j\notin S}\frac{1-\mu_j^2}{2}
  \cdot\frac12\Bigl(\frac34\Bigr)^{r-1}\prod_{j\in S}(1-\mu_j^2)
=\frac{\mu_i}{2^n}\Bigl(\frac32\Bigr)^{r-1}Q(\bmu).
\end{align}
For $i\notin S$, $\E_{\bmu}(\widehat y_i\mid S)=\mu_i$. Averaging over $S$ and using $\PP(i\in S)=r/n$ yields \eqref{eq:firstgain}.

\noindent(\textbf{Step 3}). Finally, the procedure $A$ in \cref{alg:onset} makes $2(n-r)+Kr\leq 2n+r=B$ queries. By \eqref{eq:accuracy} and \eqref{eq:firstgain}, whenever $\bmu^\top\btheta>0$,
\begin{align*}
R_0(\bmu,\btheta)-R_A(\bmu,\btheta)
=\frac{\bmu^\top\btheta}{2n}\,\frac{r}{n2^n}\Bigl(\frac32\Bigr)^{r-1}Q(\bmu).
\end{align*}
This difference is nonnegative. If $\nmu<1$, then $Q(\bmu)>0$, so the difference is positive and strictly increasing in $r$.
\end{proof}

\subsection{Comparison polynomial and gap bound}
\label{app:gap-proof}

For the analysis of \cref{alg:fixed,alg:pilot}, we use a comparison factor that is easier to bound than $c_{\bk}^\star$. For positive odd caps $\bk$, let
\begin{align}\label{eq:comparison}
c_{\bk}^-(\bmu)\equiv\E_{\bmu}\min_{1\leq i\leq n}d_{k_i,\tilde u_i},\qquad \eta_{\bk}^-(\bmu)\equiv1-\nmu\,c_{\bk}^-(\bmu),\qquad \tilde u_i\simind\Bin\{k_i-1,(1+\mu_i)/2\},
\end{align}
where $d_K$ is defined in \eqref{eq:d}. For odd $K\geq3$ and $0\leq j\leq K-1$, we also write $x_j\equiv|2j/(K-1)-1|$ for the absolute mean of $K-1$ responses with $j$ positive ones. We shall repeatedly use Hoeffding's inequality: for the mean $\bar x$ of $N$ independent $\{-1,1\}$-valued variables with mean $\mu$ and any $z\geq0$,
\begin{align}\label{eq:hoeffding}
\PP_\mu(\bar x-\mu>z)\leq\ee^{-Nz^2/2},\qquad \PP_\mu(\bar x-\mu<-z)\leq\ee^{-Nz^2/2},\qquad \PP_\mu(|\bar x-\mu|>z)\leq2\ee^{-Nz^2/2}.
\end{align}

\begin{lemma}\label{lem:comparison}
The following hold:
\begin{enumerate}[label=(\arabic*),leftmargin=2.2em]
\item If $K\geq3$ is odd and $x_j>0$, then $0\leq x_j^{-1}-d_{K,j}\leq2(1-x_j)/(Kx_j^3)$.
\item For all positive odd $\bk$ and $\bmu\ne\bzero$,
\begin{align}\label{eq:order}
1\leq c_{\bk}^-(\bmu)\leq c_{\bk}^\star(\bmu)\leq\nmu^{-1},\qquad 0\leq\eta_{\bk}^\star(\bmu)\leq\eta_{\bk}^-(\bmu)\leq1-\nmu.
\end{align}
\item If all $k_i\geq3$ and $\nmu<1$, then $c_{\bk}^-(\bmu)>1$.
\end{enumerate}
\end{lemma}

\begin{proof}
\noindent(1). By the symmetry of $d_{K,\cdot}$ and $x_r=0$, where $r\equiv(K-1)/2$, we may assume $j<r$. Then $x\equiv x_j=(K-1-2j)/(K-1)\in(0,1]$, and since $x\leq1$,
\begin{align*}
K-2j=1+(K-1)x\geq Kx.
\end{align*}
The claim is immediate at $j=0$, so assume $j\geq1$. Let $q_j\equiv j/(K-j)$, $\bar d_j\equiv K/(K-2j)$ and $e_j\equiv\bar d_j-d_{K,j}$. By \eqref{eq:d}, $e_0=0$ and
\begin{align*}
e_j=q_je_{j-1}+q_j(\bar d_j-\bar d_{j-1}),\qquad 1\leq j\leq r,
\end{align*}
so $e_j\geq0$. As both $q_j$ and $\bar d_j-\bar d_{j-1}$ are increasing in $j$, iterating the above display yields
\begin{align*}
e_j\leq(\bar d_j-\bar d_{j-1})\sum_{l=1}^jq_j^l\leq\frac{q_j}{1-q_j}(\bar d_j-\bar d_{j-1})=\frac{2Kj}{(K-2j)^2(K-2j+2)}\leq\frac{1-x}{Kx^3},
\end{align*}
where $2j=(K-1)(1-x)$. Also,
\begin{align*}
0\leq x^{-1}-\bar d_j=\frac{1-x}{x\{1+(K-1)x\}}\leq\frac{1-x}{Kx^2}\leq\frac{1-x}{Kx^3}.
\end{align*}
The claim follows by adding the two displays.

\noindent(2). Let $\tilde u_i$ be obtained from $u_i\sim\Bin(k_i,p_i)$ by deleting one of the $k_i$ responses chosen uniformly at random, independently over $i$. Then $\tilde u_i\simind\Bin(k_i-1,p_i)$, and by \cref{lem:tables}-(1),
\begin{align*}
\E\bigl(d_{k_i,\tilde u_i}\mid\bu\bigr)=\frac{u_i}{k_i}\,d_{k_i,u_i-1}+\frac{k_i-u_i}{k_i}\,d_{k_i,u_i}=D_{k_i}(u_i).
\end{align*}
By the conditional Jensen inequality for the concave map $(y_1,\ldots,y_n)\mapsto\min_iy_i$,
\begin{align*}
c_{\bk}^-(\bmu)=\E_{\bmu}\E\Bigl(\min_id_{k_i,\tilde u_i}\Bigm|\bu\Bigr)\leq\E_{\bmu}\min_iD_{k_i}(u_i)=c_{\bk}^\star(\bmu).
\end{align*}
The remaining bounds in \eqref{eq:order} follow from $d_{K,j}\geq1$ in \cref{lem:tables}-(3) and from \cref{thm:fixedcaps}.

\noindent(3). If all $k_i\geq3$ and $\nmu<1$, then $\PP_{\bmu}(0<\tilde u_i<k_i-1\text{ for all }i)>0$. On this event, $\min_id_{k_i,\tilde u_i}>1$ by \cref{lem:tables}-(3). As $\min_id_{k_i,\tilde u_i}\geq1$ always, we have $c_{\bk}^-(\bmu)>1$.
\end{proof}

\begin{lemma}\label{lem:gap}
If all $k_i\geq3$ are odd and $\nmu\geq\kappa>0$, then $\eta_{\bk}^-(\bmu)$, and hence $\eta_{\bk}^\star(\bmu)$, satisfies \eqref{eq:gapbound}.
\end{lemma}

\begin{proof}
Let $\bar x_i\equiv2\tilde u_i/(k_i-1)-1$ and $N_i\equiv k_i-1$. By \cref{lem:comparison}-(2), it suffices to prove \eqref{eq:gapbound} for $\eta_{\bk}^-(\bmu)$.

\noindent(\textbf{Step 1}). In this step we prove that
\begin{align}\label{eq:capped}
d_{k_i,\tilde u_i}\geq\bigl(|\bar x_i|\vee\kappa/2\bigr)^{-1}-\frac{32}{\kappa^3k_i}.
\end{align}
If $|\bar x_i|\geq\kappa/2$, \cref{lem:comparison}-(1) gives
\begin{align*}
|\bar x_i|^{-1}-d_{k_i,\tilde u_i}\leq\frac2{k_i|\bar x_i|^3}\leq\frac{16}{\kappa^3k_i}.
\end{align*}
If $|\bar x_i|<\kappa/2$, let $x$ be the smallest value in the grid $\{|2j/(k_i-1)-1|:0\leq j\leq k_i-1\}$ with $x\geq\kappa/2$; such an $x$ exists because $1$ belongs to the grid and $\kappa/2<1$. As the grid spacing is $2/(k_i-1)$, we have $x-\kappa/2\leq2/(k_i-1)$. By \cref{lem:tables}-(3), $d_{k_i,j}$ is decreasing in $x_j$, so \cref{lem:comparison}-(1) yields
\begin{align*}
(\kappa/2)^{-1}-d_{k_i,\tilde u_i}\leq(\kappa/2)^{-1}-x^{-1}+\frac{2}{k_ix^3}\leq\frac{8}{\kappa^2(k_i-1)}+\frac{16}{\kappa^3k_i}\leq\frac{32}{\kappa^3k_i},
\end{align*}
where the last inequality uses $k_i-1\geq 2k_i/3>k_i/2$ (as $k_i\geq3$) and $\kappa\leq1$. Combining the two cases proves \eqref{eq:capped}.

\noindent(\textbf{Step 2}). Let $M\equiv\max_i|\bar x_i|\vee(\kappa/2)$. Taking the minimum over $i$ in \eqref{eq:capped}, we have $\min_id_{k_i,\tilde u_i}\geq M^{-1}-32/(\kappa^3k_{\min})$. Moreover, as $M\geq\kappa/2$ and $\nmu\geq\kappa>\kappa/2$, we have $(M-\nmu)_+=\max_i(|\bar x_i|-\nmu)_+$, and therefore
\begin{align*}
1-\frac{\nmu}M\leq\frac{(M-\nmu)_+}M\leq\frac2\kappa\sum_{i=1}^n\bigl(|\bar x_i|-\nmu\bigr)_+.
\end{align*}
Taking expectations and using $\nmu\leq1$, we arrive at
\begin{align}\label{eq:C-gap-sum}
\eta_{\bk}^-(\bmu)\leq\frac2\kappa\sum_{i=1}^n\E_{\bmu}\bigl(|\bar x_i|-\nmu\bigr)_++\frac{32}{\kappa^3k_{\min}}.
\end{align}

\noindent(\textbf{Step 3}). Finally we bound each summand in \eqref{eq:C-gap-sum}. As $|\bar x_i|-\nmu\leq|\bar x_i-\mu_i|-\Delta_i$, \eqref{eq:hoeffding} and $(\Delta_i+t)^2\geq\Delta_i^2+t^2$ give
\begin{align}\label{eq:C-gap-term}
\E_{\bmu}\bigl(|\bar x_i|-\nmu\bigr)_+\leq\int_0^\infty\PP_{\bmu}\bigl(|\bar x_i-\mu_i|>\Delta_i+t\bigr)\,\dd t\leq2\ee^{-N_i\Delta_i^2/2}\int_0^\infty\ee^{-N_it^2/2}\,\dd t=\sqrt{\frac{2\pi}{N_i}}\,\ee^{-N_i\Delta_i^2/2}.
\end{align}
Combining \eqref{eq:C-gap-sum} and \eqref{eq:C-gap-term} yields \eqref{eq:gapbound}.
\end{proof}

\subsection{A separated leading question}
\label{app:separated}

Let $k_i=K$ for all $i$ with $K$ odd, and suppose the largest absolute response mean is unique. By the symmetry of $D_K$, after relabelling and changing signs, we may assume $t\equiv\mu_1=\nmu$ and $\Delta\equiv t-\max_{j\geq2}|\mu_j|>0$. Let $u_i\simind\Bin\{K,(1+\mu_i)/2\}$, $\bar x_i\equiv2u_i/K-1$, and
\begin{align*}
E\equiv\Bigl\{\max_i|\bar x_i-\mu_i|\leq\Delta/4\Bigr\}.
\end{align*}
On $E$, we have
\begin{align*}
|\bar x_1|\geq t-\Delta/4>t-3\Delta/4\geq\max_{j\geq2}|\bar x_j|,
\end{align*}
so by the symmetry and monotonicity of $D_K$ in \cref{lem:tables}, $\min_iD_K(u_i)=D_K(u_1)$ on $E$. As $1\leq D_K\leq K$ and $\E_\mu[\sign(2u-K)]=\mu\,\E_\mu[D_K(u)]$ by \cref{lem:tables}, \eqref{eq:fixedmultiplier} and \eqref{eq:hoeffding} (with $\{2u_1<K\}=\{\bar x_1-t<-t\}$) give
\begin{align}
\eta_{(K,\ldots,K)}^\star(\bmu)&\leq1-t\E_{\bmu}D_K(u_1)+tK\PP_{\bmu}(E^{\mathrm c})\notag\\
&=2\PP_{\bmu}(2u_1<K)+tK\PP_{\bmu}(E^{\mathrm c})\notag\\
&\leq2\ee^{-Kt^2/2}+2nK\ee^{-K\Delta^2/32}.\label{eq:separated-bound}
\end{align}
Consequently, for fixed $n$ and $\bmu$, equal odd caps $K=\lfloor B/n\rfloor_{\mathrm{odd}}$ yield $\eta_{(K,\ldots,K)}^\star(\bmu)=O(\ee^{-c_{\bmu,n}B})$ for some $c_{\bmu,n}>0$.

\subsection{Local optimality under deterministic query caps}\label{app:balanced-proof}

\begin{proof}[Proof of \eqref{eq:balanced-limit}]
Fix $n>2$, let $\bmu\in\cL_B$, and let $K$ be the largest odd integer with $nK\leq B$. By relabelling, we may take the leading pair to be $(1,2)$, and let $\bmu_{12}\equiv(\mu_1,\mu_2)$. For independent $u_i\sim\Bin\{K,(1+\mu_i)/2\}$, let
\begin{align*}
\bar x_i\equiv2u_i/K-1,\qquad E_B\equiv\Bigl\{\max_i|\bar x_i-\mu_i|\leq\gamma/4\Bigr\}.
\end{align*}
For all large $B$, we have $|h|/(2\sqrt B)\leq\gamma/4$, so $\nmu=\|\bmu_{12}\|_\infty=\tau+|h|/(2\sqrt B)$, and on $E_B$,
\begin{align*}
\min_{i=1,2}|\bar x_i|\geq\tau-\gamma/2>\tau-3\gamma/4\geq\max_{j\geq3}|\bar x_j|.
\end{align*}
This means $\min_{1\leq i\leq n}D_K(u_i)=\min_{i=1,2}D_K(u_i)$ on $E_B$. So by \eqref{eq:fixedmultiplier}, \eqref{eq:hoeffding} and $1\leq D_K\leq K$,
\begin{align*}
0\leq c_{(K,K)}^\star(\bmu_{12})-c_{(K,\ldots,K)}^\star(\bmu)&\leq K\PP_{\bmu}(E_B^{\mathrm c})\leq2nK\ee^{-K\gamma^2/32},\\
0\leq\eta_{(K,\ldots,K)}^\star(\bmu)-\eta_{(K,K)}^\star(\bmu_{12})&\leq2nK\ee^{-K\gamma^2/32}=o(B^{-1/2}),
\end{align*}
uniformly over $\cL_B$. Now let $B_2\equiv2K$ and $h_2\equiv h\sqrt{B_2/B}$. As $B_2\leq2B/n<B$, we have $|h_2|\leq\bar h$,
\begin{align*}
|\mu_{1,2}|=\tau\pm\frac{h_2}{2\sqrt{B_2}},\qquad \frac{B_2}{B}\to\frac2n,
\end{align*}
so $\bmu_{12}$ satisfies \eqref{eq:local} for two questions at budget $B_2$. At budget $B_2$, the two-question rule in \cref{tab:budget} uses caps $(K,K)$. Hence the case $n=2$ of \cref{thm:cost}, together with the uniform continuity of $F_\tau(h)$ on compact sets, gives
\begin{align*}
\sqrt B\,\eta_{(K,\ldots,K)}^\star(\bmu)&=\sqrt{\frac B{B_2}}\,F_\tau\!\left(h\sqrt{\frac{B_2}B}\right)+o(1)\\
&=\sqrt{\frac n2}\,F_\tau\!\left(h\sqrt{\frac2n}\right)+o(1),
\end{align*}
uniformly over $\cL_B$. This proves \eqref{eq:balanced-limit}.
\end{proof}

\begin{proof}[Proof of \cref{cor:fixed-budget}]
The pointwise lower bound and the uniform upper bound for $A_B^\star$ in \eqref{eq:local-sandwich} give the first line of \eqref{eq:fixed-budget}. The upper bound in the second line follows from \eqref{eq:balanced-limit}, since $nK\leq B$. These arguments also apply when the remaining response means are zero.

For the reverse inequality, fix any $\bk$ with $\sum_i k_i\leq B$ and any $A\in\cD(\bk)$. Let $i,j$ index the two smallest caps. Their average is at most the average of all $n$ caps, so
\begin{align*}
k_i+k_j\leq m_B\equiv\lfloor 2B/n\rfloor.
\end{align*}
For $\bv=(v_1,v_2)\in[-1,1]^2$, write $\bmu(\bv)$ for the vector with entries $v_1,v_2$ at $i,j$ and zeros elsewhere. Define a two-question procedure $\widetilde A$ that runs $A$, forwards queries to $i$ and $j$ to the two questions, answers every other query with an independent fair random sign, and outputs the predictions of $A$ at $i$ and $j$. Because $A\in\cD(\bk)$, $\widetilde A$ uses at most $k_i+k_j\leq m_B$ queries. By \cref{ass:query}, the simulated history has the same law as the history of $A$ at $\bmu(\bv)$ for every $\bv$. Thus, by \eqref{eq:ray}, for $\bv\ne\bzero$,
\begin{align*}
\bpsi_{\widetilde A}(\bv)=c_A(\bmu(\bv))\bv,\qquad 1\leq c_A(\bmu(\bv))\leq\|\bv\|_\infty^{-1}.
\end{align*}
By \cref{prop:geometry}, $\widetilde A$ dominates the two-question baseline and $\eta_{\widetilde A}(\bv)=\eta_A(\bmu(\bv))$.

Take $\bv_B=(\tau+h/(2\sqrt B),\tau-h/(2\sqrt B))$ and $h_B=h\sqrt{m_B/B}$. For all sufficiently large $B$, $\bmu(\bv_B)\in\cL_B(\tau,h)$, and $\bv_B$ satisfies \eqref{eq:local} for two questions at budget $m_B$ with local parameter $h_B$. The lower bound in \cref{thm:cost} therefore gives
\begin{align*}
\sqrt B\,\eta_A(\bmu(\bv_B))&=\sqrt{\frac B{m_B}}\,\sqrt{m_B}\,\eta_{\widetilde A}(\bv_B)\\
&\geq\sqrt{\frac B{m_B}}\{F_\tau(h_B)-o(1)\}=\sqrt{\frac n2}\,F_\tau\!\left(h\sqrt{\frac2n}\right)-o(1).
\end{align*}
Here $m_B/B\to2/n$ and $|h_B|\leq\bar h$. The remainder is uniform in $\bk,A,\tau,h$ by \eqref{eq:local-sandwich} for two questions and the uniform continuity of $F_\tau(h)$ on $\cT\times[-\bar h,\bar h]$. Since $\bmu(\bv_B)\in\cL_B(\tau,h)$, taking the supremum over $\bmu\in\cL_B(\tau,h)$ and then the infima over $A\in\cD(\bk)$ and $\bk$ proves the lower bound, even when all other means are zero.
\end{proof}

\subsection{Conditional prediction and computation}\label{app:pilot-reuse}

Let $\bv=(v_1,\ldots,v_n)$ and $\bu=(u_1,\ldots,u_n)$ denote the positive-response counts in the first and second stages of \cref{alg:pilot}, respectively, and define $\boldsymbol r=(r_1,\ldots,r_n)$ and $\bs=(s_1,\ldots,s_n)$ by
\begin{align*}
r_i\equiv\min(v_i,L-v_i),\qquad s_i\equiv v_i+u_i,
\end{align*}
with $v_i=r_i=0$ when $L=0$. Because the empirical gaps $\widehat\Delta_i$ in \cref{alg:pilot} depend on the first stage only through the unsigned minority counts $\boldsymbol r$, the second-stage caps $\widehat\bk$ are determined by $\boldsymbol r$. Given $(\boldsymbol r,\bs)$, define the feasible first-stage counts and conditional weights
\begin{align}\label{eq:pilot-orientations}
\mathcal V_i\equiv\{a\in\{r_i,L-r_i\}:0\leq s_i-a\leq\widehat k_i\},\qquad q_i(a)\equiv\frac{\binom{\widehat k_i}{s_i-a}}{\displaystyle\sum_{b\in\mathcal V_i}\binom{\widehat k_i}{s_i-b}}.
\end{align}
Writing $f_{\bk,i}^\star(\bu)$ for the fixed-cap score \eqref{eq:unequal-rule} with caps $\bk$, define the Rao--Blackwellized prediction score
\begin{align}\label{eq:pooled-score}
\bar f_i(\boldsymbol r,\bs)\equiv\sum_{\boldsymbol a\in\prod_{j=1}^n\mathcal V_j}\left\{\prod_{j=1}^n q_j(a_j)\right\}f_{\widehat\bk,i}^\star(\bs-\boldsymbol a)\in[-1,1],
\end{align}
which reduces to $f_{\widehat\bk,i}^\star(\bs)$ when $L=0$. Replacing the second-stage score $f_{\widehat\bk,i}^\star(\bu)$ in \cref{alg:pilot} by $\bar f_i(\boldsymbol r,\bs)$, i.e., drawing $\widehat y_i\in\{-1,1\}$ independently with $\PP(\widehat y_i=1\mid\boldsymbol r,\bs)=\{1+\bar f_i(\boldsymbol r,\bs)\}/2$, preserves \eqref{eq:reuse-identity} without increasing the variance of any prediction score.

\begin{proposition}\label{prop:pilot-reuse}
For every admissible $B,L,\lambda$ and every $\bmu\in[-1,1]^n$, the score in \eqref{eq:pooled-score} satisfies
\begin{align*}
\bar f_i(\boldsymbol r,\bs)=\E_{\bmu}\bigl\{f_{\widehat\bk,i}^\star(\bu)\mid\boldsymbol r,\bs\bigr\}.
\end{align*}
Consequently, \eqref{eq:reuse-identity} holds, and
\begin{align*}
\operatorname{Var}_{\bmu}\bigl\{\bar f_i(\boldsymbol r,\bs)\bigr\}\leq\operatorname{Var}_{\bmu}\bigl\{f_{\widehat\bk,i}^\star(\bu)\bigr\}.
\end{align*}
Moreover, $\bar f_1(\boldsymbol r,\bs),\ldots,\bar f_n(\boldsymbol r,\bs)$ can be evaluated in $O(B+n^2)$ arithmetic operations.
\end{proposition}

\begin{proof}
Condition on a value of $(\boldsymbol r,\bs)$ with positive probability under $\PP_{\bmu}$. As the allocation depends only on the absolute first-stage means, $\widehat\bk$ is fixed under this conditioning. Let $N_i\equiv L+\widehat k_i$ and $p_i\equiv(1+\mu_i)/2$. For any feasible first-stage count vector $\boldsymbol a=(a_1,\ldots,a_n)\in\prod_{i=1}^n\mathcal V_i$, the first-stage counts $\bv=\boldsymbol a$ induce the same caps $\widehat\bk$, and the joint probability of $\bv=\boldsymbol a$ and the specified value of $(\boldsymbol r,\bs)$ is
\begin{align*}
\prod_{i=1}^n\binom L{a_i}\binom{\widehat k_i}{s_i-a_i}p_i^{s_i}(1-p_i)^{N_i-s_i}.
\end{align*}
Since $\binom L{a_i}=\binom L{r_i}$ for every $a_i\in\mathcal V_i$, the factors $\binom L{r_i}p_i^{s_i}(1-p_i)^{N_i-s_i}$ are common to all feasible $\boldsymbol a$ and cancel upon conditioning. This also holds at $p_i=0,1$ on events of positive probability, with $0^0\equiv1$. Hence
\begin{align}\label{eq:reuse-conditional-law}
\PP_{\bmu}(\bv=\boldsymbol a\mid\boldsymbol r,\bs)=\prod_{i=1}^nq_i(a_i).
\end{align}
When $L=0$, the conditional law reduces to a point mass at $\bzero$. Since $\bu=\bs-\bv$, \eqref{eq:pooled-score} and \eqref{eq:reuse-conditional-law} give
\begin{align*}
\bar f_i(\boldsymbol r,\bs)=\E_{\bmu}\bigl\{f_{\widehat\bk,i}^\star(\bu)\mid\boldsymbol r,\bs\bigr\}.
\end{align*}
The tower property then yields \eqref{eq:reuse-identity}, and the law of total variance gives the variance inequality. The complexity bound follows from the evaluation scheme below.
\end{proof}

\paragraph{Efficient computation.}
Under the conditional product law \eqref{eq:reuse-conditional-law}, let $V_1,\ldots,V_n$ be independent with laws $q_1,\ldots,q_n$, and set $U_i\equiv s_i-V_i$ and $Z_i\equiv D_{\widehat k_i}(U_i)$. Because $|\mathcal V_j|\leq2$, each $Z_j$ takes at most two values. Sort the distinct support points in
\begin{align*}
\bigcup_{j=1}^n\bigl\{D_{\widehat k_j}(s_j-a):a\in\mathcal V_j\bigr\}=\{z_1<\cdots<z_m\},\qquad m\leq2n,
\end{align*}
and set $z_{m+1}\equiv+\infty$. For $1\leq\ell\leq m+1$, define
\begin{align*}
\pi_{j\ell}\equiv\sum_{a\in\mathcal V_j}q_j(a)\ind_{\{D_{\widehat k_j}(s_j-a)\geq z_\ell\}},\qquad P_{i\ell}\equiv\prod_{j\ne i}\pi_{j\ell},\qquad \rho_{i\ell}\equiv P_{i\ell}-P_{i,\ell+1}\quad(1\leq\ell\leq m).
\end{align*}
Since $n\geq2$ and $\pi_{j,m+1}=0$, we have $P_{i,m+1}=0$, and independence gives $\rho_{i\ell}=\PP(\min_{j\ne i}Z_j=z_\ell\mid\boldsymbol r,\bs)$ (with $\rho_{i\ell}=0$ at values $z_\ell$ attained only by question $i$). By \cref{lem:clipping}, the fixed-cap score $f_{\widehat\bk,i}^\star(\bu)$ depends on the other questions only through $\min_{j\ne i}D_{\widehat k_j}(u_j)$, and therefore
\begin{align}\label{eq:reuse-efficient}
\bar f_i(\boldsymbol r,\bs)=\sum_{a\in\mathcal V_i}q_i(a)\sum_{\ell=1}^m\rho_{i\ell}\, g_{\widehat k_i,s_i-a}(z_\ell),
\end{align}
where $g_{\widehat k_i,s_i-a}(z_\ell)$ is evaluated from the closed form \eqref{eq:B-closed-equiv}.

We now verify the operation count. Tabulating the binomial coefficients and the values of $D_{\widehat k_i}$ takes $O(\sum_{i=1}^n\widehat k_i)$ operations, from which the weights $q_i(a)$ follow in $O(n)$ operations, and sorting the $m\leq2n$ values $z_\ell$ takes $O(n\log n)$ operations. For each $\ell$, all leave-one-out products $P_{i\ell}$ can be formed in $O(n)$ operations using prefix and suffix products over $j=1,\ldots,n$ (avoiding division by zero), giving $O(nm)=O(n^2)$ operations across all $\ell$. Finally, for each of the at most two counts $s_i-a$ of question $i$, scanning $z_1<\cdots<z_m$ in increasing order moves the threshold $v$ in \eqref{eq:B-closed-equiv} monotonically along the $D_{\widehat k_i}$ table, which takes $O(\widehat k_i+m)$ operations per count. Summing over $i=1,\ldots,n$ gives $O(\sum_{i=1}^n\widehat k_i+n^2)=O(B+n^2)$ arithmetic operations in total.

\section{Nonasymptotic bounds for total query budgets}
\label{app:budget-nonasymptotic}

\subsection{Proofs of \texorpdfstring{Theorems~\ref{thm:global} and \ref{thm:cost}}{Theorems \getrefnumber{thm:global} and \getrefnumber{thm:cost}}}
\label{app:quant-statements}

We first give a nonasymptotic version of \cref{thm:global,thm:cost}. Throughout this section, let $J\equiv\log(2n)$ and $v_B\equiv\log\log(B\vee3)$.

\begin{theorem}\label{thm:budget-quant}
Suppose that \cref{ass:query,ass:outcome} hold, and let $B\geq n$.
\begin{enumerate}[label=(\arabic*),leftmargin=2.2em]
\item There exists a universal constant $C>0$ such that, for every $\kappa\in(0,1)$,
\begin{align}\label{eq:globalupper}
\sup_{\bmu:\,\nmu\geq\kappa}\eta_{A_B^\star}(\bmu)\leq(1-\kappa)\wedge\left\{C\frac{\sqrt{1-\kappa^2}}{\kappa}\sqrt{\frac{nJ}{B}}\left(1+\sqrt{\frac J{v_B}}\right)\right\}.
\end{align}
Moreover, every $A\in\cD_B$ satisfies
\begin{align}\label{eq:globallower}
\sup_{\bmu:\,\nmu\geq\kappa}\eta_A(\bmu)\geq\frac{r_{B,n}(\kappa)}{80}.
\end{align}
\item For every $\bmu\in\cL_B$ with parameters $\tau,h$ in \eqref{eq:local},
\begin{align}\label{eq:quant-local}
\begin{aligned}
F_\tau(h)-\frac{C_1}{\log B}&\leq\inf_{A\in\cD_B}\sqrt B\,\eta_A(\bmu)\leq\sqrt B\,\eta_{A_B^\star}(\bmu)\\
&\leq F_\tau(h)+C_2\left(\frac1{v_B}+\frac{n^2v_B}{\sqrt B}\right),
\end{aligned}
\end{align}
where $C_1>0$ depends only on $\cT,\bar h$ and $C_2>0$ depends only on $\cT,\bar h$ and, when $n>2$, on $\gamma$. The lower bound holds whenever the first two equalities in \eqref{eq:local} hold and $\nmu=\tau+|h|/(2\sqrt B)$.
\end{enumerate}
\end{theorem}

The proof of \cref{thm:budget-quant} is given in \cref{app:global-lower,app:global-upper,app:local-upper,app:local-lower}.

\begin{proof}[Proof of \cref{thm:global,thm:cost}]
For $B<3n$, the claims on dominance and strict improvement follow from \cref{prop:onset} and \cref{tab:budget}. For $B\geq3n$, by \eqref{eq:unified-tuning} and \cref{alg:pilot},
\begin{align*}
nL_B+3n\leq\sqrt B\,\ind_{\{B\geq9n^2\}}+3n\leq B,\qquad nL_B+\sum_{i=1}^n\widehat k_i=nL_B+3n+2T\leq B.
\end{align*}
As all $\widehat k_i$ are odd and at least three, the claims follow from \cref{thm:fixedcaps} and \eqref{eq:reuse-identity}.

The lower bound in \eqref{eq:budget-minimax} follows from \eqref{eq:globallower} with $c=1/80$. For the upper bound in \eqref{eq:budget-minimax}, take \cref{alg:fixed} with equal odd caps $K=\lfloor B/n\rfloor_{\mathrm{odd}}$. If $B\geq3n$, combining \eqref{eq:D-equal} (using that $\sqrt{1-M^2}/M$ decreases in $M\geq\kappa$) with $\eta_{(K,\ldots,K)}^\star(\bmu)\leq1-\kappa$ gives $\sup_{\bmu:\,\nmu\geq\kappa}\eta_{(K,\ldots,K)}^\star(\bmu)\leq C_0\sqrt J\,r_{B,n}(\kappa)$ for a universal constant $C_0>0$. If $n\leq B<3n$, then $K=1$, so $\eta_{(1,\ldots,1)}^\star(\bmu)\leq1-\kappa$; since $1-\kappa\leq\kappa^{-1}\sqrt{3(1-\kappa^2)n/B}$, we have $1-\kappa\leq\sqrt3\,r_{B,n}(\kappa)\leq\sqrt{3J}\,r_{B,n}(\kappa)$. Thus equal odd caps attain the upper bound in \eqref{eq:budget-minimax}. Moreover, by \eqref{eq:globalupper} and $v_B\geq\log\log3>0$,
\begin{align*}
\sup_{\bmu:\,\nmu\geq\kappa}\eta_{A_B^\star}(\bmu)\leq(1-\kappa)\wedge\left\{C\sqrt J\left(1+\sqrt{J/v_B}\right)\frac{\sqrt{1-\kappa^2}}{\kappa}\sqrt{\frac nB}\right\}\leq C' J\,r_{B,n}(\kappa),
\end{align*}
which gives \eqref{eq:budget-policy}. Adjusting the universal constant establishes both \eqref{eq:budget-minimax} and \eqref{eq:budget-policy}. Finally, if $n^2\log\log B=o(\sqrt B)$, then $v_B^{-1}+n^2v_B/\sqrt B=o(1)$ as $B\to\infty$, so \eqref{eq:quant-local} yields \eqref{eq:local-sandwich}.
\end{proof}

\subsection{Global lower bound}
\label{app:global-lower}

\begin{proof}[Proof of \eqref{eq:globallower}]
Fix $A\in\cD_B$. Throughout the proof, we take $\mu_1=\kappa$ and write $M\equiv\nmu$ and $E\equiv\{\widehat y_1=-1\}$. By \eqref{eq:ray},
\begin{align}\label{eq:D-anchor}
\PP_{\bmu}(E)=\frac{1-\kappa c_A(\bmu)}2=\frac{M-\kappa+\kappa\eta_A(\bmu)}{2M}.
\end{align}

\noindent(\textbf{Step 1}). Let $a\equiv\operatorname{arctanh}\kappa$ and $\psi(u)\equiv\log(2\cosh u)$, so that a response with mean $\tanh u$ has probability mass function $\exp\{ux-\psi(u)\}$ for $x=\pm1$. Set
\begin{align*}
q\equiv1-\kappa^2,\qquad r\equiv r_{B,n}(\kappa),\qquad h\equiv\frac{\kappa r}{7q},\qquad b\equiv\frac{\tanh(a+h)-\kappa}{2\tanh(a+h)}.
\end{align*}
Then $h\leq\kappa/\{7(1+\kappa)\}\leq1/14$, $Bqh^2\leq n/49$ and, as $\tanh h=(\ee^{2h}-1)/(\ee^{2h}+1)\geq h/(1+h)$,
\begin{align*}
b=\frac{q\tanh h}{2(\kappa+\tanh h)}\geq\frac{qh}{2\{\kappa+(1+\kappa)h\}}\geq\frac r{16}.
\end{align*}

Suppose, for contradiction, that $\eta_A(\bmu)\leq b/5$ whenever $\mu_1=\kappa$ and the remaining natural parameters lie in $[a-h,a+2h]$. Let $I\equiv\{2,\ldots,n\}$. Write $\PP_0$ for the law when all natural parameters equal $a$ and $\PP_i$ for the law obtained by increasing the parameter of question~$i\in I$ to $a+h$. For $n\geq3$, let $m\equiv n-2$ and consider two further changes to $\PP_i$. Under $\PP_{ij}$, a second question $j\in I\setminus\{i\}$ also has parameter $a+h$. Under $\PP_{i,-}$, all questions in $I\setminus\{i\}$ have parameter $a-h/m$. As $a>h$, the largest mean is $\tanh(a+h)$ under each alternative. Thus, writing $p_0,p_i,p_{ij},p_{i,-}$ for the corresponding probabilities of $E$, we have by \eqref{eq:D-anchor}
\begin{align}\label{eq:D-prob}
p_0\leq b/10,\qquad b\leq p_i,p_{ij},p_{i,-}\leq11b/10.
\end{align}

\noindent(\textbf{Step 2}). Suppose $n\geq3$. Let $S_j\equiv\sum_{t=1}^N x_t\ind_{\{a_t=j\}}$. As in \cref{app:exact-oracle}, on $\cF_N$ we have
\begin{align*}
L_j\equiv\frac{\dd\PP_j}{\dd\PP_0}=\exp\{hS_j-N_j[\psi(a+h)-\psi(a)]\},\qquad \frac{\dd\PP_{ij}}{\dd\PP_0}=L_iL_j.
\end{align*}
For each $i\in I$, let $G_i\equiv(\prod_{j\in I\setminus\{i\}}L_j)^{1/m}$. Since $\psi''(a)=q$ and $|(\log\psi'')'|\leq2$, Taylor's theorem gives
\begin{align*}
-\log\left(G_i\frac{\dd\PP_{i,-}}{\dd\PP_i}\right)&=\sum_{j\in I\setminus\{i\}}N_j\left\{\frac{\psi(a+h)-\psi(a)}m+\psi(a-h/m)-\psi(a)\right\}\\
&\leq\frac{\ee^{2h}Bqh^2}2\left(\frac1m+\frac1{m^2}\right)\leq\frac1{14},
\end{align*}
where we used $\sum_j N_j\leq B$, $m\geq n/3$ and $\ee^{2h}\leq7/6$.

For distinct $i,j\in I$, let $T_{ij}\equiv\E_i(\ind_E\sqrt{L_j})$. Using the arithmetic--geometric mean inequality and $2\sqrt x\geq3-x^{-1}$ for $x>0$, we obtain from \eqref{eq:D-prob}
\begin{align*}
\frac2m\sum_{j\in I\setminus\{i\}}T_{ij}&\geq2\E_i(\ind_E\sqrt{G_i})\geq3p_i-\E_i(\ind_E G_i^{-1})\\
&\geq3p_i-\ee^{1/14}p_{i,-}\geq(3-11\ee^{1/14}/10)b>9b/5.
\end{align*}
On the other hand, applying Cauchy--Schwarz twice yields
\begin{align*}
T_{ij}+T_{ji}&=\E_0\bigl\{\ind_E\sqrt{L_iL_j}(\sqrt{L_i}+\sqrt{L_j})\bigr\}\\
&\leq\left[p_{ij}\{p_i+p_j+2\E_0(\ind_E\sqrt{L_iL_j})\}\right]^{1/2}\\
&\leq\left[p_{ij}\{p_i+p_j+2\sqrt{p_0p_{ij}}\}\right]^{1/2}\leq\frac{\sqrt{11(22+2\sqrt{11})}}{10}b<9b/5.
\end{align*}
Summing the first bound over $i$ and the second over the $(n-1)m/2$ unordered pairs gives a contradiction.

\noindent(\textbf{Step 3}). Suppose $n=2$. Let $\PP_+$ denote the law with natural parameters $(a,a+2h)$. By concavity of $\tanh$ on $[0,\infty)$ and \eqref{eq:D-anchor},
\begin{align*}
p_+\equiv\PP_+(E)\leq\frac{\tanh(a+2h)-\kappa}{2\tanh(a+2h)}+\frac b{10}\leq\frac{21b}{10}.
\end{align*}
Since $\psi''(u)\leq q$ for $u\geq a$, with $L_2\equiv\dd\PP_2/\dd\PP_0$ we have
\begin{align*}
L_2^2=\exp\{N_2[\psi(a+2h)-2\psi(a+h)+\psi(a)]\}\frac{\dd\PP_+}{\dd\PP_0}\leq\ee^{2/49}\frac{\dd\PP_+}{\dd\PP_0}.
\end{align*}
Hence Cauchy--Schwarz gives
\begin{align*}
b^2\leq p_2^2\leq p_0\E_0(\ind_E L_2^2)\leq\ee^{2/49}p_0p_+\leq\frac{21\ee^{2/49}}{100}b^2<b^2,
\end{align*}
again a contradiction. This proves \eqref{eq:globallower} since $b/5\geq r/80$.
\end{proof}

Since $\tanh$ is $1$-Lipschitz, every parameter vector used in the proof satisfies $\kappa-h\leq\mu_i\leq\kappa+2h$ for all $i$. Taking $\btheta=(1,\ldots,1)$ gives $\bmu^\top\btheta/(2n\nmu)\geq(\kappa-h)/\{2(\kappa+2h)\}\geq1/4$. Combining the preceding proof with \eqref{eq:deficit} and \eqref{eq:budget-minimax} yields
\begin{align}\label{eq:D-risk}
\frac{r_{B,n}(\kappa)}{320}\leq\inf_{A\in\cD_B}\sup_{\substack{(\bmu,\btheta):\,\nmu\geq\kappa\\\bmu^\top\btheta>0}}\{R_A(\bmu,\btheta)-R_{\orc}(\bmu,\btheta)\}\leq C\sqrt{\log(2n)}\,r_{B,n}(\kappa).
\end{align}

\subsection{Global upper bound}
\label{app:global-upper}

Throughout this subsection, let $M\equiv\nmu$, $q\equiv1-M^2$ and $\Delta_i\equiv M-|\mu_i|$. We may assume $0<M<1$, as $\eta_A(\bmu)=0$ at $M=1$ for every $A\in\cD_B$. For odd caps $k_i\geq3$, let
\begin{align*}
N_i\equiv k_i-1,\qquad \bar x_i\equiv2\tilde u_i/N_i-1,\qquad Y\equiv\Bigl(\max_{1\leq i\leq n}|\bar x_i|-M\Bigr)_+,
\end{align*}
where $\tilde u_i$ are as in \eqref{eq:comparison}. We first refine \cref{lem:gap} for $M$ close to one.

\begin{lemma}\label{lem:D-boundary}
For all odd caps $k_i\geq3$,
\begin{align}\label{eq:boundary-comparison}
\eta_{\bk}^\star(\bmu)\leq\eta_{\bk}^-(\bmu)\leq\frac{\E_{\bmu} Y}{M}+\frac{16(1-M)}{M^2 k_{\min}}.
\end{align}
Moreover, for $0\leq t\leq1-M$,
\begin{align}\label{eq:variance-tail}
\PP_{\bmu}(|\bar x_i|>M+t)\leq 2\exp\left\{-\frac{N_i}2\left(\Delta_i^2\vee\frac{t^2}q\right)\right\}.
\end{align}
\end{lemma}

\begin{proof}
\noindent(\textbf{Step 1}). For $K\geq3$ odd and $x\equiv x_j$ as in \cref{lem:comparison}, we first show that
\begin{align}\label{eq:boundary-d}
d_{K,j}\geq\frac1{x\vee M}-\frac{16(1-M)}{KM^3}.
\end{align}
If $KM^2\leq16$, the right-hand side is at most $1/M-(1-M)/M=1\leq d_{K,j}$. Suppose $KM^2>16$. For $x\geq M/2$, by \cref{lem:comparison}-(1),
\begin{align*}
\frac1x-d_{K,j}&\leq\frac{2(1-x)}{Kx^3}\leq\frac{16(1-M)}{KM^3}+\frac{2(M-x)_+}{Kx^3}\\
&\leq\frac{16(1-M)}{KM^3}+\left(\frac1x-\frac1M\right)_+,
\end{align*}
where the last inequality uses $Kx^2>4\geq2M$. For $x<M/2$, we have $2/(K-1)\leq4/K<M^2/4<M/2$, so the grid contains a point $x_l\in[M/2,M]$; by \cref{lem:tables}-(3), $d_{K,j}\geq d_{K,l}$, and applying the case $x\geq M/2$ at $x_l$ yields \eqref{eq:boundary-d}. Taking the minimum over $i$ and using \eqref{eq:comparison}, we get
\begin{align*}
\eta_{\bk}^-(\bmu)\leq1-\E_{\bmu}\frac M{M+Y}+\frac{16(1-M)}{M^2 k_{\min}}\leq\frac{\E_{\bmu}Y}M+\frac{16(1-M)}{M^2 k_{\min}}.
\end{align*}
Together with \eqref{eq:order}, this proves \eqref{eq:boundary-comparison}.

\noindent(\textbf{Step 2}). For $0\leq t<1-M$, let
\begin{align*}
\mathrm{kl}_M(t)\equiv\sum_{s=\pm1}\frac{1+s(M+t)}2\log\frac{1+s(M+t)}{1+sM}.
\end{align*}
As $\mathrm{kl}_M(0)=\mathrm{kl}_M'(0)=0$ and $\mathrm{kl}_M''(t)=\{1-(M+t)^2\}^{-1}\geq1/q$, we have $\mathrm{kl}_M(t)\geq t^2/(2q)$. Since $\pm\mu_i\leq M$, monotonicity of the binomial upper tail and Chernoff's inequality yield
\begin{align*}
\PP_{\bmu}(|\bar x_i|>M+t)\leq2\PP_M(\bar x_i>M+t)\leq2\ee^{-N_i\mathrm{kl}_M(t)}\leq2\ee^{-N_it^2/(2q)}.
\end{align*}
On the other hand, by \eqref{eq:hoeffding},
\begin{align*}
\PP_{\bmu}(|\bar x_i|>M+t)\leq\PP_{\bmu}(|\bar x_i-\mu_i|>\Delta_i+t)\leq2\ee^{-N_i\Delta_i^2/2}.
\end{align*}
Combining the two displays gives \eqref{eq:variance-tail}, which is immediate at $t=1-M$.
\end{proof}

\begin{lemma}\label{lem:quant-global}
Suppose $L\geq1$ and $T=\lfloor(B-nL-3n)/2\rfloor\geq1$ in \cref{alg:pilot}. Then
\begin{align}\label{eq:quant-global-general}
\eta_{A_{B,L,\lambda}^\star}(\bmu)\leq C\frac{\sqrt q}M\left\{\sqrt{\frac{nJ}T}\left(1+\frac{\sqrt{d_L}}\lambda\right)+\frac n{T\lambda^2}+n\ee^{-T\lambda^2/(4n)}\right\},
\end{align}
where $d_L\equiv1\wedge(J/L)$ and $C>0$ is a universal constant.
\end{lemma}

\begin{proof}
Let $\mathcal H_1$ denote the first-stage history and $\delta\equiv\max_i\bigl||\bar x_i^{(1)}|-|\mu_i|\bigr|$. Conditionally on $\mathcal H_1$, use the notation of \cref{lem:D-boundary} with $k_i=\widehat k_i$.

\noindent(\textbf{Step 1}). We first bound the conditional expectation of $Y$. As $t_i\geq Tw_i-1$ and $\widehat\Delta_i\leq\Delta_i+2\delta$, by \eqref{eq:alloc-weights},
\begin{align}\label{eq:D-count}
N_i=2+2t_i\geq2Tw_i\geq\frac{2T\lambda^2}{n\{\lambda^2+(\Delta_i+2\delta)^2\}}.
\end{align}
Let $d\equiv\sqrt{\lambda^2+4\delta^2}$. Since $\lambda^2+(\Delta_i+2\delta)^2\leq(\Delta_i+d)^2$ and $\Delta_i+u\leq2(\Delta_i\vee u)$, for any $u\geq0$ we have
\begin{align*}
\frac{\Delta_i^2\vee u^2}{\lambda^2+(\Delta_i+2\delta)^2}\geq\frac{(\Delta_i+u)^2}{4(\Delta_i+d)^2}\geq\frac14\left(1\wedge\frac{u^2}{d^2}\right).
\end{align*}
Thus \eqref{eq:variance-tail} and \eqref{eq:D-count} with $u=t/\sqrt q$ give
\begin{align*}
\PP_{\bmu}(Y>t\mid\mathcal H_1)\leq 2n\exp\left\{-\frac{T\lambda^2}{4n}\left(1\wedge\frac{t^2}{qd^2}\right)\right\}.
\end{align*}
For $b>0$ and $a\equiv\sqrt{J/b}$,
\begin{align}\label{eq:D-integral}
\int_0^\infty(1\wedge2n\ee^{-bt^2})\,\dd t\leq a+2n\int_a^\infty\frac ta\ee^{-bt^2}\,\dd t=a+\frac1{2ab}\leq2\sqrt{J/b}.
\end{align}
Splitting the integral of $\PP_{\bmu}(Y>t\mid\mathcal H_1)$ at $t^2=qd^2$ and using $Y\leq1-M$, we obtain
\begin{align*}
\E_{\bmu}(Y\mid\mathcal H_1)&\leq\int_0^\infty\left\{1\wedge2n\exp\left(-\frac{T\lambda^2t^2}{4nqd^2}\right)\right\}\,\dd t+2n(1-M)\ee^{-T\lambda^2/(4n)}\\
&\leq4\sqrt{\frac{qnJ}T}\sqrt{1+\frac{4\delta^2}{\lambda^2}}+2n(1-M)\ee^{-T\lambda^2/(4n)}.
\end{align*}

\noindent(\textbf{Step 2}). We next bound the second term in \eqref{eq:boundary-comparison}. As $\max_i\widehat\Delta_i\leq M+\delta$, \eqref{eq:alloc-weights} yields
\begin{align*}
\frac1{\widehat k_{\min}}\leq\frac1{2T\min_i w_i}\leq\frac n{2T}\left\{1+\frac{2(M^2+\delta^2)}{\lambda^2}\right\}.
\end{align*}
Moreover, as $\delta\leq1$, \eqref{eq:hoeffding} gives
\begin{align*}
\E_{\bmu}\delta^2\leq1\wedge\int_0^\infty(1\wedge2n\ee^{-Lt/2})\,\dd t=1\wedge\frac{2(J+1)}L\leq4d_L.
\end{align*}
Let $H\equiv M^{-1}\sqrt{qnJ/T}\{1+\sqrt{d_L}/\lambda\}$. Combining Step~1 and the last two displays with \eqref{eq:reuse-identity}, \eqref{eq:boundary-comparison} and Jensen's inequality gives
\begin{align*}
\eta_{A_{B,L,\lambda}^\star}(\bmu)&\leq C H+\frac{2n(1-M)}M\ee^{-T\lambda^2/(4n)}+\frac{Cn(1-M)}{TM^2}\left(1+\frac{d_L}{\lambda^2}+\frac{M^2}{\lambda^2}\right)\\
&\leq C'\left\{H+H^2+\frac{\sqrt q}M\left(\frac n{T\lambda^2}+n\ee^{-T\lambda^2/(4n)}\right)\right\},
\end{align*}
where the last inequality uses $1-M\leq q$ and $J\geq1$ to bound the $(1+d_L/\lambda^2)$ term by $H^2$, and uses $1-M\leq\sqrt q$ and $M\leq1$ for the remaining terms. As $\eta_{A_{B,L,\lambda}^\star}\leq1$ and $1\wedge H^2\leq H$, this proves \eqref{eq:quant-global-general}.
\end{proof}

\begin{proof}[Proof of \eqref{eq:globalupper}]
By \eqref{eq:ray}, $\eta_{A_B^\star}(\bmu)\leq1-M\leq1-\kappa$. As $\sqrt{1-M^2}/M$ decreases in $M$, it suffices to prove the second bound with $\kappa=M$.

\noindent(\textbf{Step 1}). Suppose $n\geq3$ and $B\geq9n^2$ (so $B\geq81$ and $v_B=\log\log B>1$). For any $1\leq L\leq\sqrt B/n$ and $\lambda^2=1\wedge(v_B/L)$, we have
\begin{align*}
2T&\geq B-\sqrt B-3n-2\geq B/2,\qquad \lambda^2\geq n/\sqrt B,\qquad \frac{d_L}{\lambda^2}\leq1\vee\frac{J}{v_B},\\
\frac n{T\lambda^2}+n\ee^{-T\lambda^2/(4n)}&\leq\frac4{\sqrt B}+n\ee^{-\sqrt B/16}\leq\frac C{\sqrt B},
\end{align*}
where the last inequality uses $n\leq\sqrt B/3$. Applying \cref{lem:quant-global} with $L=L_B$ and $\lambda=\lambda_B$ yields \eqref{eq:globalupper}.

\noindent(\textbf{Step 2}). We next bound the deficit under equal odd caps for any $B\geq3n$. Let $K\equiv\lfloor B/n\rfloor_{\mathrm{odd}}$ and $\bk\equiv(K,\ldots,K)$. By \eqref{eq:variance-tail} and \eqref{eq:D-integral},
\begin{align*}
\E_{\bmu}Y\leq\int_0^\infty\{1\wedge 2n\ee^{-(K-1)t^2/(2q)}\}\,\dd t\leq C\sqrt{qJ/K}.
\end{align*}
Hence, by \eqref{eq:boundary-comparison} and \eqref{eq:order},
\begin{align}\label{eq:D-equal}
\eta_{\bk}^\star(\bmu)\leq1\wedge C\left(\frac{\sqrt{qJ}}{M\sqrt K}+\frac{q}{M^2K}\right)\leq\frac{C'}M\sqrt{\frac{qnJ}B},
\end{align}
using $1\wedge x^2\leq x$ for $x=\sqrt{qJ/K}/M$ and $K\geq B/(3n)$. When $L_B=0$, all $w_i=1/n$, so the rounding in \cref{alg:pilot} gives
\begin{align*}
\widehat k_{\min}=3+2\lfloor T/n\rfloor=K,
\end{align*}
since $n(3+2r)\leq B$ if and only if $nr\leq T$ for integers $r\geq0$. As $\cD(\bk)\subseteq\cD(\widehat\bk)$, \cref{thm:fixedcaps} and \eqref{eq:D-equal} yield
\begin{align*}
\eta_{A_B^\star}(\bmu)=\eta_{\widehat\bk}^\star(\bmu)\leq\eta_{\bk}^\star(\bmu)\leq\frac{C'}M\sqrt{\frac{qnJ}B}.
\end{align*}
Finally, for $n\leq B<3n$, use $1-M\leq\sqrt q/M$ and $nJ/B\geq(\log4)/3$.
\end{proof}

\subsection{Local upper bound}
\label{app:local-upper}

Throughout this subsection, assume $\bmu\in\cL_B$ as in \eqref{eq:local}. The constants $c,C>0$ depend only on $\cT,\bar h$ and, when $n>2$, on $\gamma$. We retain the original priority order for breaking ties in \cref{alg:pilot} when relabelling the questions. By relabelling and changing signs, we may assume
\begin{align*}
M\equiv\nmu=\mu_1=\tau+\frac h{2\sqrt B},\qquad \mu_2=\tau-\frac h{2\sqrt B},\qquad 0\leq h\leq\bar h.
\end{align*}
Set $g\equiv\gamma/4$ when $n>2$ and $g\equiv\tau_-/4$ when $n=2$. We first consider $B$ sufficiently large that $\bar h/(2\sqrt B)\leq g\wedge(1-\tau_+)/2$; in particular, $\mu_1,\mu_2\in[3\tau_-/4,(1+\tau_+)/2]$.

\begin{lemma}\label{lem:pair}
For odd caps $k_i\geq3$ with $\sum_i k_i\leq B$, let
\begin{align*}
N_i\equiv k_i-1,\qquad m\equiv\min_i N_i,\qquad s_{\bk}^2\equiv B\sum_{i=1}^2\frac{1-\mu_i^2}{N_i}.
\end{align*}
Then, for $Z\sim N(0,1)$,
\begin{align}\label{eq:D-pair}
\left|\sqrt B\,\eta_{\bk}^-(\bmu)-\frac1\tau\E(s_{\bk}Z-h)_+\right|\leq C\sqrt B\left(\frac1m+nm\ee^{-cm}\right).
\end{align}
\end{lemma}

\begin{proof}
Let $\bar x_i\equiv2\tilde u_i/N_i-1$ with $\tilde u_i$ as in \eqref{eq:comparison}, and let
\begin{align*}
X\equiv\bar x_1\vee\bar x_2,\qquad S\equiv\sqrt B\{(\bar x_2-\mu_2)-(\bar x_1-\mu_1)\},\qquad D\equiv\min_i d_{k_i,\tilde u_i}.
\end{align*}

\noindent(\textbf{Step 1}). We first relate $\eta_{\bk}^-(\bmu)$ to $\E_{\bmu}(S-h)_+$. Let $E\equiv\{\max_i|\bar x_i-\mu_i|\leq g\}$. On $E$, we have $\bar x_1,\bar x_2\geq\mu_2-g\geq\tau_--2g\geq\tau_-/2$, and when $n>2$, $\max_{j\geq3}|\bar x_j|\leq\tau-3\gamma/4<\tau-\gamma/2\leq\min(\bar x_1,\bar x_2)$; hence $\max_i|\bar x_i|=X\geq\tau_-/2$. By \eqref{eq:capped} with $\kappa=\tau_-$ and \cref{lem:comparison}-(1),
\begin{align*}
\frac1X-\frac{32}{\tau_-^3m}\leq D\leq\frac1X,\qquad 1-\frac MX=\frac{X-M}M-\frac{(X-M)^2}{MX}.
\end{align*}
Moreover, $1\leq D\leq m+1$ by \cref{lem:tables}-(3), and because $M=\mu_1\geq\mu_2$ implies $(X-M)^2\leq(\bar x_1-\mu_1)^2+(\bar x_2-\mu_2)^2$, we have
\begin{align*}
\PP_{\bmu}(E^{\mathrm c})&\leq2n\ee^{-mg^2/2},\qquad \E_{\bmu}(X-M)^2\leq\sum_{i=1}^2\E_{\bmu}(\bar x_i-\mu_i)^2\leq2/m,\\
\sqrt B\,\E_{\bmu}(X-M)&=\sqrt B\,\E_{\bmu}(\bar x_2-\bar x_1)_+=\E_{\bmu}(S-h)_+.
\end{align*}
Consequently, using \eqref{eq:comparison} and $|M^{-1}-\tau^{-1}|\leq C/\sqrt B$,
\begin{align*}
\left|\eta_{\bk}^-(\bmu)-\frac{\E_{\bmu}(S-h)_+}{\tau\sqrt B}\right|&=\left|\E_{\bmu}\left(1-MD-\frac{X-M}\tau\right)\right|\\
&\leq C\left\{\frac1m+\E_{\bmu}(X-M)^2+\frac{\E_{\bmu}|X-M|}{\sqrt B}+m\PP_{\bmu}(E^{\mathrm c})\right\}\\
&\leq C'\left(\frac1m+nm\ee^{-cm}\right),
\end{align*}
where the last inequality uses $m\leq B$.

\noindent(\textbf{Step 2}). Write $S=\sum_l Y_l$ as a sum of the independent centred responses multiplied by $-\sqrt B/N_1$ or $\sqrt B/N_2$. As $\sum_l\E_{\bmu}Y_l^2=s_{\bk}^2$, $\max_l|Y_l|\leq2\sqrt B/m$ and $x\mapsto(x-h/s_{\bk})_+$ is $1$-Lipschitz, applying the Wasserstein Berry--Esseen inequality \citep[Theorem~3.1]{ChenGoldsteinShao2011} to $S/s_{\bk}$ gives
\begin{align*}
\left|\E_{\bmu}(S-h)_+-\E(s_{\bk}Z-h)_+\right|\leq\frac{3}{s_{\bk}^2}\sum_l\E_{\bmu}|Y_l|^3\leq\frac{6\sqrt B}m.
\end{align*}
Combining the two steps proves \eqref{eq:D-pair}.
\end{proof}

In particular, if $k_1/B,k_2/B\to1/2$ and $k_{\min}/\sqrt B\to\infty$, then $s_{\bk}^2-\sigma_\tau^2\to0$ and $\sqrt B\,\eta_{\bk}^-(\bmu)-F_\tau(h)\to0$ by \eqref{eq:D-pair}, as $n\leq B$.

\begin{lemma}\label{lem:D-allocation}
Suppose $n\geq3$, $L\lambda^2\geq1$ and $T=\lfloor(B-nL-3n)/2\rfloor\geq B/4$ in \cref{alg:pilot}. Then
\begin{align}\label{eq:D-local-general}
\sqrt B\,\eta_{A_{B,L,\lambda}^\star}(\bmu)\leq F_\tau(h)+C\left\{\frac{nL}B+n\lambda^2+\frac1{L\lambda^2}+\frac{n(1+n\lambda^2)}{\sqrt B\,\lambda^2}\right\}.
\end{align}
\end{lemma}

\begin{proof}
Let $Y_i\equiv|\bar x_i^{(1)}|$ and
\begin{align*}
a\equiv\sum_{j=3}^n\frac{\lambda^2}{\lambda^2+\widehat\Delta_j^2},\qquad b\equiv\frac{\widehat\Delta_1^2+\widehat\Delta_2^2}{\lambda^2},\qquad \beta\equiv\frac B{2T}.
\end{align*}

\noindent(\textbf{Step 1}). We first bound $\E_{\bmu}a$ and $\E_{\bmu}b$. For $j\geq3$, as $\mu_1-|\mu_j|\geq\gamma$, \eqref{eq:hoeffding} gives
\begin{align*}
\PP_{\bmu}(\widehat\Delta_j<\gamma/2)\leq\PP_{\bmu}(Y_1-Y_j<\gamma/2)\leq\sum_{i\in\{1,j\}}\PP_{\bmu}(|\bar x_i^{(1)}-\mu_i|>\gamma/4)\leq4\ee^{-L\gamma^2/32}.
\end{align*}
Whenever $\max_{j\geq3}Y_j\leq Y_1$, we have $\lambda^2 b=(Y_1-Y_2)^2\leq(\bar x_1^{(1)}-\bar x_2^{(1)})^2$, whereas $\lambda^2 b\leq2$ always and $\{\max_{j\geq3}Y_j>Y_1\}\subseteq\bigcup_{j\geq3}\{Y_1-Y_j<\gamma/2\}$. Consequently,
\begin{align}
\E_{\bmu}a&\leq n(4\lambda^2/\gamma^2+4\ee^{-L\gamma^2/32})\leq Cn\lambda^2,\label{eq:D-weights-a}\\
\E_{\bmu}b&\leq\frac{\E_{\bmu}(\bar x_1^{(1)}-\bar x_2^{(1)})^2+8n\ee^{-L\gamma^2/32}}{\lambda^2}\leq\frac{2/L+h^2/B+8n\ee^{-L\gamma^2/32}}{\lambda^2}\leq C\left(\frac1{L\lambda^2}+n\lambda^2\right),\label{eq:D-weights-b}
\end{align}
where we used $L\leq B$ and $\ee^{-L\gamma^2/32}\leq C/L^2\leq C\lambda^4$.

\noindent(\textbf{Step 2}). Conditionally on the first stage, use the notation of \cref{lem:pair} with $\bk=\widehat\bk$. By \eqref{eq:D-count}, $N_i\geq2Tw_i$, and by \eqref{eq:alloc-weights},
\begin{align*}
\frac1{w_i}=\left(1+\frac{\widehat\Delta_i^2}{\lambda^2}\right)\sum_{j=1}^n\frac{\lambda^2}{\lambda^2+\widehat\Delta_j^2}\leq\left(1+\frac{\widehat\Delta_i^2}{\lambda^2}\right)(2+a).
\end{align*}
As $\widehat\Delta_i\leq1$ and $\lambda\leq1$, we obtain
\begin{align*}
\frac1m\leq\frac{2+a}{T\lambda^2},\qquad B\left(\frac1{N_1}+\frac1{N_2}\right)\leq\beta(2+a)(2+b).
\end{align*}
As $T\geq B/4$ and $L\geq1$, we have $1\leq\beta\leq2$ and $\beta-1\leq2(nL+3n+1)/B\leq CnL/B$. Together with $\sqrt{(2+a)(2+b)}\leq2+(a+b)/2$, this gives
\begin{align*}
s_{\widehat\bk}&\leq\sqrt{1-\tau^2+C/\sqrt B}\,\sqrt\beta\,\{2+(a+b)/2\}\\
&\leq\sigma_\tau+C'\left(nL/B+B^{-1/2}+a+b\right).
\end{align*}

\noindent(\textbf{Step 3}). For $s\geq0$, let $f(s)\equiv\tau^{-1}\E(sZ-h)_+$. Because $h\geq0$, the function $f$ is nondecreasing on $[0,\infty)$ and satisfies
\begin{align*}
f(s)-f(\sigma_\tau)\leq\tau^{-1}\E Z_+\,(s-\sigma_\tau)_+,\qquad f(\sigma_\tau)=F_\tau(h).
\end{align*}
Hence, by \eqref{eq:reuse-identity}, \eqref{eq:order}, \eqref{eq:D-pair} and Step~2,
\begin{align*}
\sqrt B\,\eta_{A_{B,L,\lambda}^\star}(\bmu)&\leq\E_{\bmu}\left\{f(s_{\widehat\bk})+Cn\sqrt B/m\right\}\\
&\leq F_\tau(h)+C'\left\{\frac{nL}B+\frac1{\sqrt B}+\E_{\bmu}(a+b)+\frac{n(2+\E_{\bmu}a)}{\sqrt B\,\lambda^2}\right\},
\end{align*}
where we used $m\ee^{-cm}\leq C/m$. Substituting \eqref{eq:D-weights-a} and \eqref{eq:D-weights-b} proves \eqref{eq:D-local-general}.
\end{proof}

\begin{proof}[Proof of the upper bound in \eqref{eq:quant-local}]
Suppose $n\geq3$ and $B\geq9n^2$. To cover also the shorter first stage in \cref{app:short-pilot}, consider any $L$ satisfying
\begin{align}\label{eq:D-range}
\frac13\left(\frac{\sqrt B}n\wedge nv_B^2\right)\leq L\leq\frac{\sqrt B}n,\qquad \lambda^2=1\wedge(v_B/L).
\end{align}
Then $v_B>1$, $L\lambda^2=L\wedge v_B\geq1$ and $T\geq B/4$. Moreover,
\begin{align*}
\frac{nL}B&\leq\frac1{\sqrt B},& n\lambda^2&\leq\frac{nv_B}L\leq3\left(\frac{n^2v_B}{\sqrt B}+\frac1{v_B}\right),\\
\frac1{L\lambda^2}&\leq\frac{3n}{\sqrt B}+\frac3{nv_B^2}+\frac1{v_B},& \frac{n(1+n\lambda^2)}{\sqrt B\,\lambda^2}&\leq\frac{n+n^2}{\sqrt B}+\frac1{v_B}.
\end{align*}
As $L_B\geq\sqrt B/(3n)$, applying \cref{lem:D-allocation} with $(L_B,\lambda_B)$ yields the desired bound.

For $n\geq3$ and $B<9n^2$, we have $\sqrt B\,\eta_{A_B^\star}(\bmu)\leq\sqrt B\leq9n^2/\sqrt B$. For $n=2$ and $B\geq6$, \cref{alg:pilot} gives $N_1,N_2=B/2+O(1)$. As $\mu_1^2+\mu_2^2=2\tau^2+h^2/(2B)$,
\begin{align*}
s_{\widehat\bk}^2=4(1-\tau^2)+O(B^{-1}),\qquad \sqrt B\,\eta_{A_B^\star}(\bmu)\leq\sqrt B\,\eta_{\widehat\bk}^-(\bmu)=F_\tau(h)+O(B^{-1/2})
\end{align*}
by \eqref{eq:D-pair}. Increasing $C_2$ covers the remaining bounded values of $B$, since $v_B\geq\log\log3>0$.
\end{proof}

\subsection{Local lower bound}
\label{app:local-lower}

\begin{proof}[Proof of the lower bound in \eqref{eq:quant-local}]
Fix $A\in\cD_B$ and $\bmu$ satisfying the first two equalities in \eqref{eq:local} with $\nmu=\tau+|h|/(2\sqrt B)$. Throughout the proof, $c,C>0$ depend only on $\cT,\bar h$. Since $\eta_A\geq0$, $\sup_{\tau,h}F_\tau(h)<\infty$ and $\log B\geq\log2>0$, bounded values of $B$ can be accommodated by choosing $C_1$ sufficiently large, so it suffices to assume that $B$ is large enough for $\tau\pm h/(2\sqrt B)\in[\tau_-/2,(1+\tau_+)/2]$ and the condition in Step~5 to hold.

\noindent(\textbf{Step 1}). For any signed permutation matrix $P$, relabelling the questions and changing the corresponding response and prediction signs gives a procedure $A^P\in\cD_B$ with $\bpsi_{A^P}(P\bmu)=P\bpsi_A(\bmu)$ and hence $\eta_{A^P}(P\bmu)=\eta_A(\bmu)$. Thus we may assume
\begin{align*}
\mu_1=\tau+\beta/2,\qquad \mu_2=\tau-\beta/2,\qquad \beta\equiv h/\sqrt B,\quad 0\leq h\leq\bar h.
\end{align*}
Let $\bmu(z)\equiv(\tau+z/2,\tau-z/2,\mu_3,\ldots,\mu_n)$, $\E_z\equiv\E_{\bmu(z)}$ and $\E\equiv\E_\beta$. Set
\begin{align*}
V\equiv\frac{\widehat y_1-\widehat y_2}2,\qquad W\equiv1-\frac{\widehat y_1+\widehat y_2}2,\qquad w\equiv\E W.
\end{align*}
Then $|V|=V^2\leq W\leq2$. By \eqref{eq:ray}, for all real $z$ in a neighbourhood of zero,
\begin{align*}
\E_zV=\frac z2 c_A(\bmu(z)),\qquad 1-\E_z W=\tau c_A(\bmu(z)).
\end{align*}
As both expectations are polynomials in $z$ by \cref{prop:structure}, we have
\begin{align}\label{eq:D-contrast}
\tau\E_z V=\frac z2(1-\E_z W),\qquad z\in\mathbb C.
\end{align}
Moreover, as $\nmu=\tau+\beta/2$,
\begin{align}\label{eq:D-deficit-w}
\sqrt B\,\eta_A(\bmu)=\sqrt B\left\{1-\frac{\nmu}{\tau}(1-w)\right\}=\frac{\nmu}{\tau}\sqrt B\,w-\frac h{2\tau}.
\end{align}
We may assume $\sqrt B\,\eta_A(\bmu)\leq\sup_{\tau,h}F_\tau(h)$, as otherwise the claim follows immediately. Hence $w\leq C/\sqrt B$.

\noindent(\textbf{Step 2}). We next evaluate \eqref{eq:D-contrast} at $z=\beta+\ii\omega/\sqrt B$. As in the proof of \cref{lem:count-representation}, generate a sequence of i.i.d.\ responses for each question, with the sequences and the auxiliary randomization mutually independent. Let $\cF_0$ be generated by this randomization and the sequences for $j\geq3$, whose means are fixed as $z$ varies. For the likelihood calculation, after $A$ stops we append responses to question~1 until the total number of responses to questions 1 and 2 is $B$, leaving the predictions unchanged. Index these $B$ queries by $t$, let $\cF_t\equiv\sigma(\cF_0,(a_l,x_l)_{l\leq t})$ and set
\begin{align*}
s_t\equiv\ind_{\{a_t=1\}}-\ind_{\{a_t=2\}},\qquad \xi_t\equiv\frac{s_t(x_t-\mu_{a_t})}{2(1-\mu_{a_t}^2)},\qquad \Lambda_\omega\equiv\prod_{t=1}^B\left(1+\frac{\ii\omega\xi_t}{\sqrt B}\right).
\end{align*}
By \cref{ass:query} and the identity $x_t/(1+x_t\mu_{a_t})=(x_t-\mu_{a_t})/(1-\mu_{a_t}^2)$ (as $x_t^2=1$), for $Y\in\{V,W\}$ and real $z$ near $\beta$,
\begin{align*}
\E_zY=\E\left[Y\prod_{t=1}^B\frac{1+x_t(\tau+s_tz/2)}{1+x_t\mu_{a_t}}\right]=\E\left[Y\prod_{t=1}^B\{1+(z-\beta)\xi_t\}\right].
\end{align*}
Both sides are polynomials in $z$, so substituting $z=\beta+\ii\omega/\sqrt B$ into the above display and \eqref{eq:D-contrast} yields
\begin{align}\label{eq:D-contrast-tilt}
\sqrt B\,\E(V\Lambda_\omega)=\frac{h+\ii\omega}{2\tau}\{1-\E(W\Lambda_\omega)\},\qquad \omega\in\mathbb R.
\end{align}

\noindent(\textbf{Step 3}). We next approximate $\Lambda_\omega$ in \eqref{eq:D-contrast-tilt}. Let
\begin{align*}
\sigma\equiv\sigma_\tau,\qquad U\equiv\frac1{\sqrt B}\sum_{t=1}^B\xi_t,\qquad H\equiv\frac1B\sum_{t=1}^B\xi_t^2.
\end{align*}
As $a_t$ is $\cF_{t-1}$-measurable and $\mu_{a_t}=\tau+s_t\beta/2$, we have $|\xi_t|\leq C$ and
\begin{align*}
\E(\xi_t\mid\cF_{t-1})=0,\qquad v_t\equiv\E(\xi_t^2\mid\cF_{t-1})=\frac1{4(1-\mu_{a_t}^2)}=\sigma^{-2}+O(B^{-1/2}).
\end{align*}
By orthogonality of the martingale differences $\xi_t^2-v_t$ and iterated conditioning (using $\E\Lambda_\omega=1$), respectively, we have
\begin{align*}
\E(H-\sigma^{-2})^2&\leq\frac2{B^2}\sum_{t=1}^B\E(\xi_t^2-v_t)^2+\frac CB\leq\frac{C'}B,\\
\E|\Lambda_\omega-1|^2&=\E|\Lambda_\omega|^2-1=\E\prod_{t=1}^B(1+\omega^2\xi_t^2/B)-1\leq\ee^{C\omega^2}-1\leq C\omega^2\ee^{C\omega^2}.
\end{align*}
Choose $c>0$ small enough that $|\omega\xi_t/\sqrt B|\leq1/2$ whenever $|\omega|\leq c\sqrt B$. Then Taylor expansion of the principal logarithm gives
\begin{align*}
\sum_{t=1}^B\log(1+\ii\omega\xi_t/\sqrt B)=\ii\omega U+\omega^2H/2+R_\omega,\qquad |R_\omega|\leq C|\omega|^3/\sqrt B.
\end{align*}
As $|\ee^z-1|\leq |z|\ee^{|z|}$ and $H\leq C$, we have
\begin{align*}
\left|\ee^{-\omega^2/(2\sigma^2)}\Lambda_\omega-\ee^{\ii\omega U}\right|\leq C\ee^{C\omega^2}\left(\omega^2|H-\sigma^{-2}|+\frac{|\omega|^3}{\sqrt B}\right).
\end{align*}
Multiplying by $\sqrt B|V|$, taking expectations and using Cauchy--Schwarz and $\E V^2=\E|V|\leq w$, we obtain
\begin{align}\label{eq:quant-local-weighted}
\sqrt B\,\E\left[|V|\left|\ee^{-\omega^2/(2\sigma^2)}\Lambda_\omega-\ee^{\ii\omega U}\right|\right]\leq C\ee^{C\omega^2}\left(\omega^2\sqrt w+|\omega|^3w\right).
\end{align}

\noindent(\textbf{Step 4}). For $Z\sim N(0,1)$, let
\begin{align*}
\Psi_B(\omega)\equiv\sqrt B\,\E(V\ee^{\ii\omega U}),\qquad g(\omega)\equiv\frac1{2\tau}\E\{(h+\sigma Z)\ee^{\ii\omega Z/\sigma}\}=\frac{h+\ii\omega}{2\tau}\ee^{-\omega^2/(2\sigma^2)}.
\end{align*}
By \eqref{eq:D-contrast-tilt},
\begin{align*}
\Psi_B(\omega)-g(\omega)=\sqrt B\,\E\left[V\left\{\ee^{\ii\omega U}-\ee^{-\omega^2/(2\sigma^2)}\Lambda_\omega\right\}\right]-g(\omega)\{w+\E[W(\Lambda_\omega-1)]\}.
\end{align*}
Let $a\equiv h/\sigma^2$. As $|g(\omega)|\leq C$ and $W^2\leq2W$, we have
\begin{align*}
\left|\operatorname{Im}\{\ee^{\ii a\omega}g(\omega)\}\right|&=\frac{\ee^{-\omega^2/(2\sigma^2)}}{2\tau}\left|h\sin(a\omega)+\omega\cos(a\omega)\right|\leq C|\omega|,\\
|\E\{W(\Lambda_\omega-1)\}|&\leq(2w)^{1/2}\{\E|\Lambda_\omega-1|^2\}^{1/2}\leq C\sqrt w\,|\omega|\ee^{C\omega^2}.
\end{align*}
Combining these bounds with \eqref{eq:quant-local-weighted} and $w\leq C/\sqrt B$ yields
\begin{align}\label{eq:quant-local-fourier}
\frac{\left|\operatorname{Im}\left[\ee^{\ii a\omega}\{\Psi_B(\omega)-g(\omega)\}\right]\right|}{\omega}\leq C B^{-1/4}(1+\omega+\omega^2)\ee^{C\omega^2},\qquad 0<\omega\leq c\sqrt B.
\end{align}

\noindent(\textbf{Step 5}). Finally we use \eqref{eq:quant-local-fourier} to bound $w$ from below. Let $q$ be the probability density proportional to $\{\sin(x/2)/(x/2)\}^4$. Then $\int x^2q(x)\,\dd x<\infty$, and $\widehat q(\omega)\equiv\int\ee^{\ii\omega x}q(x)\,\dd x$ satisfies $|\widehat q|\leq1$ and $\widehat q(\omega)=0$ for $|\omega|>2$, as $\sin(x/2)/(x/2)$ is the characteristic function of the uniform distribution on $[-1/2,1/2]$. For $R\geq1$, let
\begin{align*}
q_R(x)\equiv Rq(Rx),\qquad \zeta_R(x)\equiv\int\sign(x+a-z)q_R(z)\,\dd z.
\end{align*}
As $q_R$ is even, Fourier inversion gives
\begin{align*}
\zeta_R(x)=2\int_0^{x+a}q_R(z)\,\dd z=\frac2\pi\int_0^{2R}\widehat q(\omega/R)\frac{\sin\{\omega(x+a)\}}{\omega}\,\dd\omega.
\end{align*}
As $|\sin\{\omega(x+a)\}|/\omega\leq|x+a|$ for $\omega>0$, Fubini's theorem, $|\widehat q|\leq1$ and \eqref{eq:quant-local-fourier} give, for $2R\leq c\sqrt B$,
\begin{align*}
\left|\sqrt B\,\E\{V\zeta_R(U)\}-\frac{\E\{(h+\sigma Z)\zeta_R(Z/\sigma)\}}{2\tau}\right|&\leq\frac2\pi\int_0^{2R}\frac{|\operatorname{Im}[\ee^{\ii a\omega}\{\Psi_B(\omega)-g(\omega)\}]|}{\omega}\,\dd\omega\\
&\leq C B^{-1/4}(1+R^3)\ee^{CR^2}.
\end{align*}
On the other hand, $X\equiv Z/\sigma+a$ has a bounded density and $h+\sigma Z=\sigma^2X$. Since $\sign(X-z)=\sign(X)$ whenever $|z|<|X|$, we have $0\leq X\{\sign(X)-\zeta_R(Z/\sigma)\}\leq2|X|\int\ind_{\{|X|\leq|z|\}}q_R(z)\,\dd z$, and therefore
\begin{align*}
0&\leq \E|h+\sigma Z|-\E\{(h+\sigma Z)\zeta_R(Z/\sigma)\}\\
&\leq2\sigma^2\int\E\{|X|\ind_{\{|X|\leq|z|\}}\}q_R(z)\,\dd z\leq C\int z^2q_R(z)\,\dd z\leq C'/R^2.
\end{align*}
As $|\zeta_R|\leq1$ and $\E|V|\leq w$, taking $R^2=c_1\log B$ with $0<Cc_1\leq1/8$ for the constant in the exponent above gives, for all sufficiently large $B$,
\begin{align*}
\sqrt B\,w&\geq\sqrt B\,\E\{V\zeta_R(U)\}\geq\frac{\E|h+\sigma Z|}{2\tau}-\frac C{R^2}-C B^{-1/4}(1+R^3)\ee^{CR^2}\\
&\geq\frac{\E|h+\sigma Z|}{2\tau}-\frac{C'}{\log B}.
\end{align*}
Finally, using \eqref{eq:D-deficit-w}, $\nmu\geq\tau$, the identity $|h+\sigma Z|-(h+\sigma Z)=2(-\sigma Z-h)_+$ and the symmetry of $Z$, we obtain
\begin{align*}
\sqrt B\,\eta_A(\bmu)\geq\sqrt B\,w-\frac h{2\tau}\geq\frac{\E|h+\sigma Z|-h}{2\tau}-\frac C{\log B}=F_\tau(h)-\frac C{\log B}.
\end{align*}
\end{proof}

\subsection{Other choices of \texorpdfstring{$(L_B,\lambda_B)$}{the tuning parameters}}
\label{app:tuning}

For fixed $n\geq3$ and $\kappa\in(0,1)$, the $B^{-1/2}$ rate in \cref{thm:global} and the local limit in \cref{thm:cost} hold for any choice of $(L_B,\lambda_B)$ in \cref{alg:pilot} satisfying
\begin{align}\label{eq:D-tuning}
nL_B=o(B),\qquad L_B\lambda_B^2\to\infty,\qquad \lambda_B\to0,\qquad \sqrt B\,\lambda_B^2\to\infty.
\end{align}
Indeed, let $A_B\equiv A_{B,L_B,\lambda_B}^\star$. For all sufficiently large $B$, we have $L_B\lambda_B^2\geq1$, $2T\sim B$ (hence $T\geq B/4$) and $d_{L_B}\leq J/L_B$. By \eqref{eq:quant-global-general}, for every fixed $\kappa\in(0,1)$,
\begin{align*}
\sqrt B\sup_{\bmu:\,\nmu\geq\kappa}\eta_{A_B}(\bmu)\leq C_{\kappa,n}\left\{1+\frac1{\sqrt{L_B\lambda_B^2}}+\frac1{\sqrt B\,\lambda_B^2}+\sqrt B\,\ee^{-c_n B\lambda_B^2}\right\}=O(1).
\end{align*}
Moreover, by \eqref{eq:D-local-general} and the lower bound in \eqref{eq:quant-local}, uniformly over $\cL_B$,
\begin{align*}
-\frac{C_1}{\log B}\leq \sqrt B\,\eta_{A_B}(\bmu)-F_\tau(h)\leq C\left\{\frac{nL_B}B+n\lambda_B^2+\frac1{L_B\lambda_B^2}+\frac{n(1+n\lambda_B^2)}{\sqrt B\,\lambda_B^2}\right\}=o(1).
\end{align*}
In particular, \eqref{eq:unified-tuning} satisfies \eqref{eq:D-tuning}, as $nL_B\sim\sqrt B$, $L_B\lambda_B^2=v_B$ for all large $B$, and $\sqrt B\,\lambda_B^2\sim nv_B$.

\subsection{A shorter first stage}
\label{app:short-pilot}

When $n\geq3$ is fixed, the first stage in \eqref{eq:unified-tuning} uses approximately $\sqrt B$ queries. The following result shows that $O\{n^2(\log\log B)^2\}$ queries suffice for the same nonasymptotic bounds.

\begin{proposition}\label{prop:short-pilot}
For $n\geq3$ and $B\geq9n^2$, replace $(L_B,\lambda_B)$ in \cref{tab:budget} by
\begin{align}\label{eq:short-pilot}
\widetilde L_B\equiv\left\lfloor\frac{\sqrt B}n\wedge nv_B^2\right\rfloor_{\mathrm{odd}},\qquad \widetilde\lambda_B^2\equiv1\wedge\frac{v_B}{\widetilde L_B}.
\end{align}
Then \cref{thm:global,thm:cost,thm:budget-quant} hold for the resulting procedure, and $n\widetilde L_B\leq\sqrt B\wedge n^2v_B^2$.
\end{proposition}

\begin{proof}
Let $s\equiv(\sqrt B/n)\wedge nv_B^2$. As $B\geq9n^2\geq81$, we have $v_B=\log\log B>1$ and $\sqrt B/n\geq3$, so $s\geq3$ and hence
\begin{align*}
s/3\leq\widetilde L_B\leq s,\qquad n\widetilde L_B+3n\leq\sqrt B+3n\leq B.
\end{align*}
Hence dominance and strict improvement follow from \cref{thm:fixedcaps} and \eqref{eq:reuse-identity}. Since $(\widetilde L_B,\widetilde\lambda_B)$ satisfies \eqref{eq:D-range}, Step~1 of the proof of \eqref{eq:globalupper} and the proof of the upper bound in \eqref{eq:quant-local} apply directly. The lower bounds hold for every $A\in\cD_B$.
\end{proof}

\end{document}